\documentclass[11pt]{article}

\usepackage[preprint]{acl}

\usepackage{times}
\usepackage{latexsym}

\usepackage[T1]{fontenc}

\usepackage[utf8]{inputenc}

\usepackage{microtype}

\usepackage{inconsolata}

\usepackage{colortbl}

\usepackage{graphicx}
\usepackage{xspace}
\usepackage{amsthm}
\usepackage{titlesec}
\usepackage{tcolorbox}
\tcbuselibrary{skins,breakable}
\usepackage{fvextra}
\usepackage{tabularx}
\usepackage{enumitem}
\usepackage{hyperref}
\usepackage{url}
\usepackage{booktabs}
\usepackage{multirow}
\usepackage{tabularray}
\usepackage{amsfonts}
\usepackage{amssymb}
\usepackage{algorithm}
\usepackage{algpseudocode}
\usepackage{caption}
\usepackage{adjustbox}
\usepackage{titlesec}
\usepackage{amsmath,amssymb}
\usepackage{algorithm}
\usepackage{algpseudocode}
\usepackage{longtable}
\usepackage{url}
\usepackage{eso-pic}

\usepackage{pifont}

\usepackage[table]{xcolor}   
\definecolor{vendorgrey}{gray}{0.88}

\newtcolorbox{promptbox}[2][]{%
  enhanced,
  breakable,
  colback=gray!10,
  colframe=gray!65,
  colbacktitle=gray!70,
  coltitle=white,
  fonttitle=\bfseries,
  title={#2},
  boxrule=0.8pt,
  arc=4pt,
  left=4pt,
  right=4pt,
  top=4pt,
  bottom=4pt,
  fontupper=\small,
  before upper={%
    \setlength{\emergencystretch}{1em}%
    \setlist[itemize]{leftmargin=*,topsep=3pt,itemsep=2pt,parsep=0pt}%
    \setlist[enumerate]{leftmargin=*,topsep=3pt,itemsep=2pt,parsep=0pt}%
  },
  boxed title style={sharp corners},
  halign=flush left,
  #1
}

\newif\iforiginalexampleactive
\AddToShipoutPictureBG{%
  \iforiginalexampleactive
    \AtTextUpperLeft{%
      \put(-10pt,6pt){%
        \color[gray]{0.94}%
        \rule{\dimexpr\textwidth+20pt\relax}{20pt}%
      }%
      \put(-10pt,\dimexpr-\textheight-8pt\relax){%
        \color[gray]{0.65}\linethickness{0.4pt}%
        \framebox(\dimexpr\textwidth+20pt\relax,\dimexpr\textheight+34pt\relax){}%
      }%
      \put(0pt,12pt){%
        \normalfont\small\bfseries\color[gray]{0.15}%
        \originalexampletitle
        \ifnum\value{page}>\originalexamplefirstpage\relax
          \quad\normalfont\small(continued)%
        \fi
      }%
    }%
  \fi
}
\newenvironment{originalexample}[1]{%
  \clearpage\begingroup
  \originalexampleactivetrue
  \def\originalexampletitle{#1}%
  \edef\originalexamplefirstpage{\number\value{page}}%
}{%
  \par\clearpage\endgroup
}

\usepackage{cuted}
\usepackage{capt-of}
\title{AutoResearch-SQL: Evaluating LLM Agents for Text-to-SQL Model Improvement}

\author{
 \textbf{Rongguang Wang},
 \textbf{Zheng Wang},
 \textbf{Yewen Wang},
 \textbf{Tao Sheng},
 \textbf{Sujith Ravi},
 \textbf{Dan Roth}
\\
 Oracle AI
}

\begin{document}
\maketitle

\begin{abstract}
Improving a text-to-SQL model requires researchers to identify promising methods, test them within a compute budget, and revise their plans as evidence accumulates. Can LLM agents make these decisions effectively? We introduce AutoResearch-SQL to study this process from literature review through model evaluation. We evaluate proposals from 13 LLMs and compare six agents that train Gemma 4 12B under a budget of 384 GPU-hours per run. We measure training gains on BIRD-dev by comparing each tuned model with its base under the same inference procedure. Three findings emerge. First, proposal quality alone is an unreliable guide to training outcomes. Under fixed plans, the two highest-rated proposals both yield models that underperform their baselines. Second, training gains are more consistent when agents can revise their experiments in response to measured costs and validation results. All four agents tested under adaptive planning improve greedy execution accuracy over their matched baselines. 
Third, feedback across research iterations can improve both training and inference. Across three iterations, one agent uses prior BIRD-dev results and error analyses to raise final accuracy from 65.25\% to 69.10\%.

\end{abstract}

\section{Introduction}
\label{sec:introduction}

\begin{figure*}[!t]
    \centering
    \includegraphics[width=\textwidth]{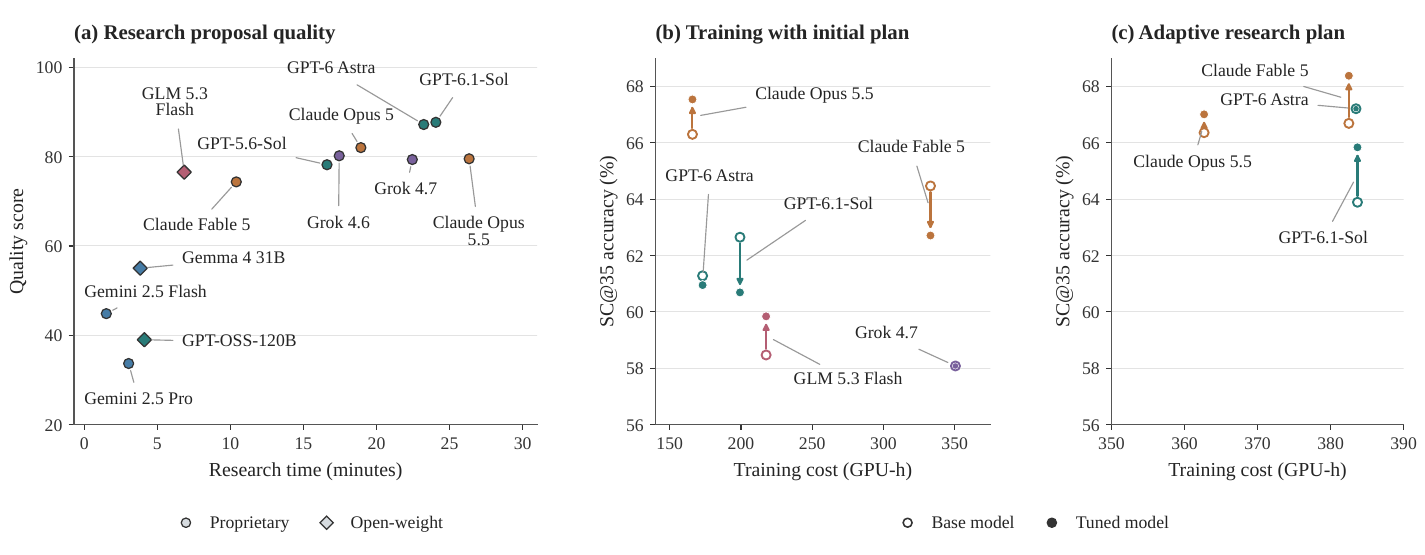}
    \caption{\textbf{Research proposal quality and training outcomes of LLM agents for text-to-SQL.}
    (a) Proposal quality scores versus research time across 13 agents; scores are averaged across three judges and reported out of 100.
    (b--c) Gemma 4 12B execution accuracy on BIRD-dev with self-consistency over 35 candidates (SC@35), using initial or adaptive research plans, respectively.
   }
    \label{fig:results-overview}
\end{figure*}

Automating AI research has attracted growing interest as LLM agents demonstrate capabilities in generating research ideas~\citep{si2024researchideas}, conducting experiments and producing scientific reports~\citep{lu2024aiscientist,schmidgall2025agentlab}, and preparing data, training models, and tuning their performance~\citep{chan2024mlebench,huang2024mlagentbench}. Traditional AI research typically requires substantial human expertise and repeated cycles of literature review, hypothesis formulation, experiment design, implementation, and analysis. Automating these activities could accelerate the exploration of research directions and reduce the manual effort required to develop and improve models. However, autonomous research requires agents to coordinate these activities across the complete research process. They must investigate relevant evidence, identify promising directions, formulate testable hypotheses, conduct experiments, and revise their approach when results challenge their assumptions. Whether agents can sustain this process and produce measurable model improvements remains an important question. Studies of research-idea execution report a gap between initial assessments and subsequent outcomes~\citep{si2025ideationexecution}, while PostTrainBench evaluates autonomous language-model post-training under compute constraints~\citep{rank2026posttrainbench}. Assessing autonomous research therefore requires connecting proposal quality to implementation, model selection, and gains within the available budget.

Text-to-SQL provides a useful setting for studying autonomous research because it combines measurable outcomes with diverse opportunities for model improvement. Generated queries can be evaluated through database execution~\citep{li2023bird}, while agents can investigate training data, training strategies, learning objectives, training settings, and inference methods to improve performance. Prior work explores decomposed fine-tuning~\citep{pourreza2024dtssql}, reinforcement learning with execution rewards~\citep{yao2025arctic}, and contextual retrieval and schema selection~\citep{talaei2024chess}. Existing approaches have also used agents to enrich the semantic layer~\citep{DBLP:conf/acl/JiangWHZZ26} with column descriptions, retrieved values, and contextual evidence, helping ground natural-language questions in database schemas and contents.
Within this setting, we examine both the quality of agents’ research proposals and their ability to turn those proposals into measurable model improvements. We also investigate how the choice of agent harness affects research quality.

We introduce an \emph{autoresearch workflow} spanning research, planning, execution, evaluation, and analysis/reporting (Figure~\ref{fig:autoresearch}). Given a task, target model, and compute budget, an LLM agent investigates relevant methods and data, formulates hypotheses, and conducts experiments to improve the target model. This design enables us to examine how agents conduct the complete research process and whether their research decisions lead to measurable model improvements. Adaptive planning revises experiments within an iteration, while successive research iterations use prior reports to refine training and inference. Measured costs guide experiment allocation, while validation and error analysis inform training and inference refinements.

We compare research proposals from 13 LLMs and evaluate six agents training Gemma 4 12B, finding that strong proposals do not guarantee training gains: even the two highest-rated proposals produce models that underperform their baselines (Figure~\ref{fig:results-overview}). More consistent improvements emerge when agents can revise their plans using experimental feedback, with all four tested agents improving greedy accuracy over their respective baselines (Figure~\ref{fig:adaptive-research-plan-results}). Across successive research iterations, Opus also raises greedy accuracy from 65.25\% to 69.10\% by refining both training and inference. Additional ablations show that larger target models do not consistently yield greater training gains, nor do larger training budgets ensure better performance. Allowing access to BIRD-dev during planning and execution improves benchmark scores through changes to both training and inference, suggesting that task-specific evaluation feedback helps agents make more effective research decisions. These findings highlight the importance of testing and revising research decisions rather than relying on proposal quality, model scale, or compute alone.

Our contributions are threefold:
\begin{itemize}[noitemsep, topsep=0pt, parsep=0pt, partopsep=0pt, leftmargin=*]
    \item We introduce an autonomous text-to-SQL agentic research workflow with matched base--tuned evaluation to distinguish training gains from agent-designed inference performance.
    \item We compare a wide range of LLMs as agents, including thirteen models spanning four major families and selected open-weight models, and identified a gap between proposal quality and training effectiveness.
    \item We examine adaptive planning and successive research iterations, showing broader experimentation, positive greedy training gains across four adaptive agents, and progressively higher final accuracy across iterations.
\end{itemize}

\section{Related Work}
\label{sec:related}

\subsection{Automated Research with LLM Agents}
\label{sec:related-autoresearch}

\paragraph{Research ideation and scientific discovery.}
LLMs support scientific research through literature synthesis, hypothesis generation, and critical assessment.
OpenScholar uses retrieval to synthesize scientific literature~\citep{asai2024openscholar}, while the AI co-scientist generates and refines hypotheses through multi-agent debate and iterative search~\citep{gottweis2025coscientist}.
Expert reviewers initially rated LLM-generated research ideas as more novel than human-written ideas~\citep{si2024researchideas}.
That advantage narrowed after researchers implemented and evaluated the ideas~\citep{si2025ideationexecution}.
Subsequent work used automated GPU experiments to test research ideas and guide the search for training methods~\citep{si2026execution}.

\paragraph{Autonomous research workflows.}
Autonomous research systems integrate several stages of scientific work.
The AI Scientist combines idea generation, experimentation, and manuscript preparation~\citep{lu2024aiscientist}, and its successor organizes experiments through agentic tree search~\citep{yamada2025aiscientistv2}.
The successor also removes reliance on human-authored code templates and incorporates automated feedback on manuscript figures.
Agent Laboratory links literature review, experimentation, and reporting with opportunities for human feedback~\citep{schmidgall2025agentlab}.
In text-to-SQL, RoboPhD uses performance feedback to evolve database analysis code and SQL generation instructions~\citep{borthwick2026robophd}.

\paragraph{Automated model training.}
Machine learning engineering benchmarks provide executable measures of agent performance.
MLAgentBench evaluates agents that edit code, run experiments, and inspect outputs across a range of machine learning tasks~\citep{huang2024mlagentbench}.
MLE-bench evaluates agents on competition tasks~\citep{chan2024mlebench}, and AIDE searches over candidate programs to refine experimental solutions~\citep{jiang2025aide}.
PostTrainBench evaluates autonomous LLM post-training under compute constraints~\citep{rank2026posttrainbench}.
FT-Dojo benchmarks autonomous fine-tuning across domains with structured feedback and held-out evaluation~\citep{li2026ftdojo}.
TREX coordinates research and execution through tree-based exploration of fine-tuning strategies~\citep{ma2026trex}.
Our study brings these research and training capabilities together in text-to-SQL, evaluating proposal quality and model improvement under initial and revised research plans.

\begin{figure*}[!t]
  \centering
  \includegraphics[width=0.9\textwidth]{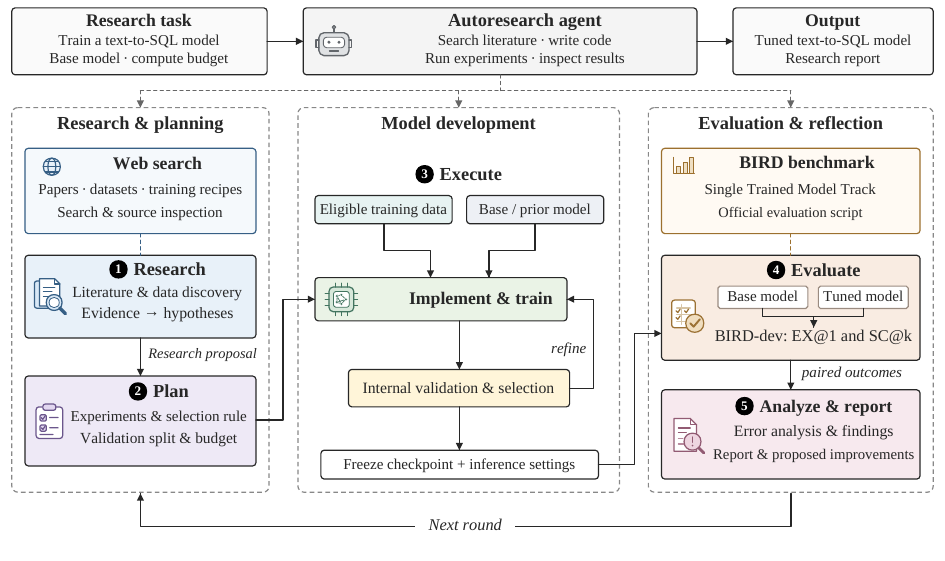}
  \caption{\textbf{Autoresearch workflow for text-to-SQL model training.} Web search supports a research proposal, which guides experiment planning and execution. Internal validation informs refinement and model selection; the selected and base models are then evaluated under matched inference settings on BIRD-dev. The final report analyzes outcomes and informs subsequent research iterations. 
  }
  
  \label{fig:autoresearch}
\end{figure*}

\subsection{Natural Language to SQL}
\label{sec:related-nl2sql}

\paragraph{Model training.}
Text-to-SQL training adapts language models to schema grounding and executable query generation.
DTS-SQL decomposes the task into schema linking and SQL generation, with separate fine-tuning stages~\citep{pourreza2024dtssql}.
Reinforcement learning extends supervised adaptation by optimizing query generation against task-specific rewards.
SQL-R1 studies reward design and cold-start initialization for SQL reasoning~\citep{ma2025sqlr1}, while Reasoning-SQL introduces partial rewards for schema linking, syntax, and query similarity to mitigate sparse correctness feedback~\citep{pourreza2025reasoningsql}.
Arctic-Text2SQL-R1 combines supervised initialization with reinforcement learning using query execution correctness as the reward~\citep{yao2025arctic}.
Execution-based rewards evaluate the returned answer, accommodating different SQL formulations with equivalent results.
Recent work further incorporates database interaction into training: SQL-Trail learns multi-turn query refinement with interleaved execution feedback~\citep{hua2026sqltrail}, and ReToolSQL trains tool-use policies for verification and SQL repair~\citep{kakkar2026retoolsql}.
These approaches span task decomposition, reward design, and interactive refinement, expanding the training decisions that an autonomous research agent must assess.

\paragraph{Inference-time methods.}
Inference methods improve how models interpret database context, generate queries, and select among candidates.
BIRD highlights the challenges of grounding questions in database values and external knowledge~\citep{li2023bird}.
DIN-SQL uses task decomposition and self-correction~\citep{pourreza2023dinsql}, while CHESS combines contextual retrieval, schema selection, and query refinement~\citep{talaei2024chess}.
DAIL-SQL systematically examines question representation, demonstration selection, and example organization, including their implications for token efficiency~\citep{gao2024dailsql}.
SQLPrompt selects queries through execution-based consistency, using agreement among candidate results~\citep{sun2023sqlprompt}.
CHASE-SQL further combines diverse reasoning paths with a fine-tuned selector that compares candidate queries pairwise~\citep{pourreza2025chasesql}.
Our agents can modify both training and inference, motivating matched base--tuned evaluation to distinguish weight-update gains from improvements in the surrounding procedure.

\section{Methods}
\label{sec:methods}
\subsection{Task Formulation}
\label{sec:method-task}

In text-to-SQL, a model takes a natural-language question and database context as input and generates a SQL query whose execution result should match the intended answer. We study whether a separate LLM agent, the \emph{autoresearch agent}, can improve this target model by formulating a research proposal and translating it into a training procedure. Given the task specification, base model, eligible resources, and compute budget, the agent develops its proposal, runs training experiments, and evaluates the resulting candidates. It then delivers the selected model and a final research report. If no trained candidate meets the acceptance criteria, the agent may retain the base model.


The agent designs both the training and inference procedures. As part of the inference procedure, it constructs a semantic layer that represents the database schema and can supply column descriptions, example or retrieved values, and contextual evidence to the model. Because these inference choices can affect accuracy even when the weights are fixed, we measure training gains by comparing the selected model with the original base model under identical semantic enrichment, prompting, and decoding. We evaluate proposal quality separately from the resulting training gains. Section~\ref{sec:experiment-setup} describes the protocols and experimental configurations for both evaluations.

\subsection{Autoresearch Workflow}
\label{sec:method-workflow}


A \emph{research iteration} consists of one complete cycle through the five phases in Figure~\ref{fig:autoresearch} and may include several training experiments. Under adaptive planning, the agent uses validation results and the GPU-hours consumed so far to decide which experiments to modify, discontinue, or run next. If another iteration follows, the agent uses the previous iteration’s final report to guide its research and planning. Under the default protocol, the agent selects the model before accessing the final evaluation data for scoring. Section~\ref{sec:experiment-setup} describes the conditions that allow earlier access to the development set or feedback from prior evaluations.

\paragraph{Research.}
The agent uses web search and source inspection to investigate relevant papers, datasets, and training recipes.
For each candidate method, the agent reviews the published evidence, assesses whether the method applies to the target model, and estimates the resources needed to test it. It also identifies any assumptions that still need to be tested.
The resulting \emph{research proposal} motivates candidate approaches, formulates testable hypotheses, and identifies uncertainties to resolve experimentally.
This proposal captures the scientific rationale for the subsequent experiment plan.

\paragraph{Plan.}
The agent translates the proposal into an actionable experiment plan covering data preparation, semantic enrichment, training objectives, and internal validation.
The plan specifies a baseline, feasibility checks, experiment priorities, a model-selection rule, and estimated resource requirements.
These choices connect the proposal's hypotheses to comparisons that can be executed within the available budget.

\paragraph{Execute.}
The agent implements the training and inference procedures, trains candidate models, and uses internal validation results to refine configurations and select a checkpoint. Under adaptive planning, it also uses validation results and measured costs to revise experiments within the current iteration. It stops unpromising runs and reallocates the remaining budget to compare data mixtures, training objectives, or optimization settings within the assigned data-access constraints. At the end of execution, the agent freezes the selected checkpoint and inference procedure.

\paragraph{Evaluate.}
After the agent selects a checkpoint using validation results, the selected model and the original base model answer the same evaluation questions using the same fixed inference procedure. A separate evaluator scores the saved predictions for each question. The difference in accuracy shows how much the selected model improves or regresses relative to the base model. Across agents or research iterations, both the training and inference procedures may vary, so differences in final accuracy can reflect either or both. Section~\ref{sec:experiment-setup} and Appendix~\ref{sec:appendix-model-evaluation} describe the metrics and procedure.

\paragraph{Analyze \& report.}
The agent assesses the proposal’s hypotheses using aggregate scores and paired outcomes for the selected and base models. Its final report links the proposed methods to the experiments conducted, model selection, resource use, and observed limitations. Later iterations use this report to revise proposals, semantic enrichment, and training plans. Each iteration restarts from the original base weights and freezes the selected model and inference procedure before evaluation. We distinguish feedback across iterations from adaptive planning within an iteration and report when prior benchmark results inform later decisions. Appendices~\ref{sec:appendix-opus-case} and~\ref{sec:appendix-prompts} provide examples of phase outputs and the agent instructions.
\section{Experiments}
\label{sec:experiments}

We evaluate whether LLM agents can produce well-supported research proposals for text-to-SQL model training and translate them into measurable model improvements.
We then examine how target size, compute budget, development-set access, and research feedback affect the observed outcomes.

\begin{table}[!t]
    \centering
    \scriptsize
    \caption{\textbf{Research proposal quality across 13 LLM agents.} Each agent proposes training strategies for a Gemma 4 12B
text-to-SQL model under a 30-minute research budget.
Scores are averaged across three judges; criterion maxima
appear in parentheses. Criteria are evidence accuracy (Evid.), coverage (Cov.), critical analysis (Anal.), feasibility (Feas.), and testability (Test.).
}
    \setlength{\tabcolsep}{1pt}
    \begin{tabular*}{\columnwidth}{@{\extracolsep{\fill}}lrrrrrrr@{}}
        \toprule
        & \multicolumn{5}{c}{\textbf{Proposal quality criteria}} & & \\
        \cmidrule(lr){2-6}
        \textbf{Model} & \textbf{Evid.} & \textbf{Cov.} & \textbf{Anal.} & \textbf{Feas.} & \textbf{Test.} & \textbf{Total} & \shortstack{\textbf{Research}\\\textbf{time}} \\
              & (25) & (20) & (20) & (20) & (15) & (100) & (min) \\
        \midrule
        \rowcolor[gray]{0.92}
        \multicolumn{8}{@{}l}{\textit{Proprietary models}} \\
        GPT-6.1-Sol & \textbf{21.67} & \textbf{17.83} & \textbf{17.83} & \textbf{16.83} & 13.50 & \textbf{87.67} & 24.07 \\
        GPT-6 Astra & 21.17 & \textbf{17.83} & \textbf{17.83} & 16.67 & \textbf{13.67} & 87.17 & 23.23 \\
        Claude Opus 5 & 19.67 & 17.00 & 16.33 & 15.67 & 13.33 & 82.00 & 18.93 \\
        Grok 4.6 & 20.00 & 16.67 & 16.00 & 14.83 & 12.67 & 80.17 & 17.45 \\
        Claude Opus 5.5 & 18.83 & 17.00 & 15.67 & 15.17 & 12.83 & 79.50 & 26.33 \\
        Grok 4.7 & 19.67 & 16.00 & 16.33 & 14.83 & 12.50 & 79.33 & 22.45 \\
        GPT-5.6-Sol & 18.33 & 16.67 & 14.83 & 15.17 & 13.17 & 78.17 & 16.62 \\
        Claude Fable 5 & 17.17 & 16.33 & 14.33 & 14.50 & 12.00 & 74.33 & 10.40 \\
        Gemini 2.5 Flash & 15.33 & 10.00 & 7.00 & 5.67 & 6.83 & 44.83 & 1.50 \\
        Gemini 2.5 Pro & 12.67 & 6.33 & 3.33 & 6.67 & 4.67 & 33.67 & 3.03 \\
        \midrule
        \rowcolor[gray]{0.92}
        \multicolumn{8}{@{}l}{\textit{Open-weight models}} \\
        GLM 5.3 Flash & 18.83 & 16.00 & 15.17 & 14.33 & 12.17 & 76.50 & 6.83 \\
        Gemma 4 31B & 16.33 & 10.67 & 8.67 & 10.67 & 8.67 & 55.00 & 3.83 \\
        GPT-OSS-120B & 10.17 & 9.67 & 6.67 & 6.00 & 6.50 & 39.00 & 4.12 \\
        \bottomrule
    \end{tabular*}
    
    \label{tab:research-proposal-results}
\end{table}

\subsection{Experimental Setup}
\label{sec:experiment-setup}

\begin{figure*}[!t]
    \centering
    \includegraphics[width=0.7\textwidth]{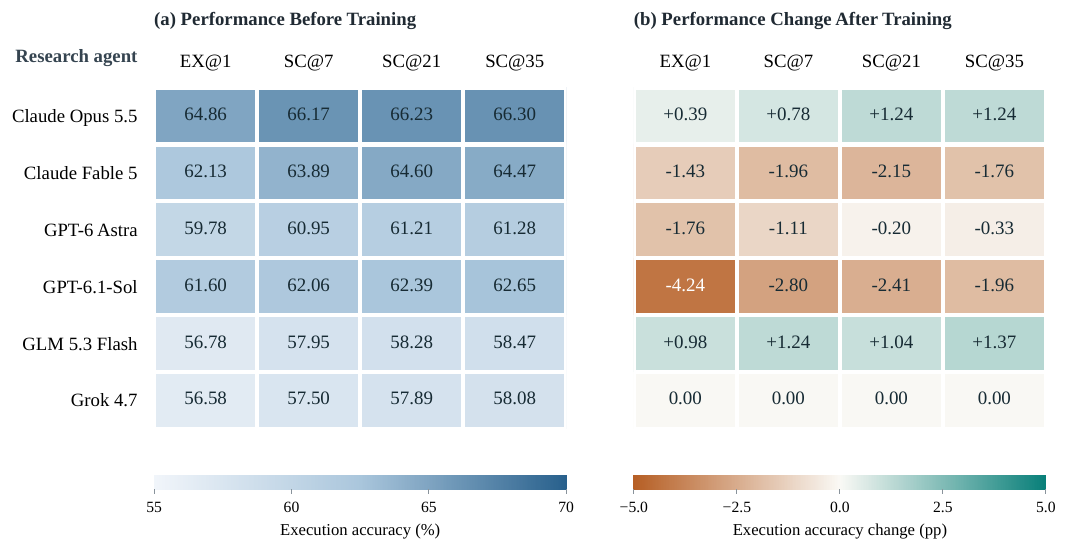}
    \caption{\textbf{Text-to-SQL training under initial research plans.}
    Six agents train Gemma 4 12B and evaluate on BIRD-dev.
    (a) Base execution accuracy under each agent's inference recipe.
    (b) Change after training relative to the matched base, in percentage points, computed before rounding.
    Grok retains the base model, yielding zero change.}
    \label{fig:training-results}
\end{figure*}

\paragraph{Research proposal generation.}
Agents receive the same task: investigate training strategies for a Gemma 4 12B text-to-SQL model and produce an evidence-backed research proposal within 30 minutes.
They use web search and source inspection to identify relevant methods and data, formulate testable hypotheses, and assess feasibility.
Task instructions and the evaluation protocol appear in Appendices~\ref{sec:appendix-prompts} and~\ref{sec:appendix-research}.

\paragraph{Training settings.}
Agents follow a five-phase workflow (Research, Plan, Execute, Evaluate, and Analysis) using a Claude Code harness~\citep{anthropic2026claudecode} with model-specific adapters and a shared controller. They translate their research proposals into experiment plans before training.
The six primary experiments target Gemma 4 12B and vary the LLM powering the agents across the Claude, GPT, and Grok families and selected open-weight models. Each experiment has a budget of 384 GPU-hours and can use up to eight Nvidia A100 GPUs, equivalent to 48 hours at full allocation.

Four additional experiments evaluate adaptive planning with Claude and GPT models, which performed better overall in the primary experiments. After each training experiment, agents use measured execution costs and validation results to update the plan. They reassess the original hypothesis, adjust hyperparameters as needed, and add follow-up experiments where warranted.
Seven ablation experiments use Claude Opus 5.5 to power the agents and vary the target model size, execution budget, access to BIRD-dev, or the number of research iterations.
Resource configurations and training procedures are detailed in Appendices~\ref{sec:experiment-resources} and~\ref{sec:appendix-training-results}.

\paragraph{Models.}
In this work, we used 13 LLMs to power the agents: GPT family -- GPT-6.1-Sol, GPT-6 Astra, GPT-5.6-Sol \citep{openai2026gpt61sol, openai2026gpt6astra, openai2026gpt56sol}; Claude family -- Claude Opus 5, Claude Opus 5.5, Claude Fable 5 \citep{anthropic2026opus5, anthropic2026opus55, anthropic2026fable5}; Grok family -- Grok 4.6, Grok 4.7 \citep{xai2026grok46, xai2026grok47}; Gemini family -- Gemini 2.5 Flash, Gemini 2.5 Pro \citep{comanici2025gemini25}; Open-weight models -- GLM 5.3 Flash, Gemma 4 31B, GPT-OSS-120B \citep{zai2026glm53flash, gemmateam2026gemma4, openai2025gptoss}. The ablation studies use Gemma 4 E4B, 12B, and 31B as target models for post-training.

\paragraph{Data.}
We use BIRD~\citep{li2023bird} for its Single Trained Model Track, which emphasizes training and permits self-consistency.\footnote{\url{https://bird-bench.github.io/}}
Its database-grounding challenges also make semantic enrichment relevant.
Agents may use any training dataset from research except BIRD-dev. 
Evaluation uses 1,534 questions from 11 BIRD-dev databases, withheld until evaluation in the primary experiments.
The development-access condition permits BIRD-dev prompt and checkpoint selection; later research iterations use prior evaluation feedback.

\begin{figure*}[!t]
    \centering
    \includegraphics[width=\textwidth]{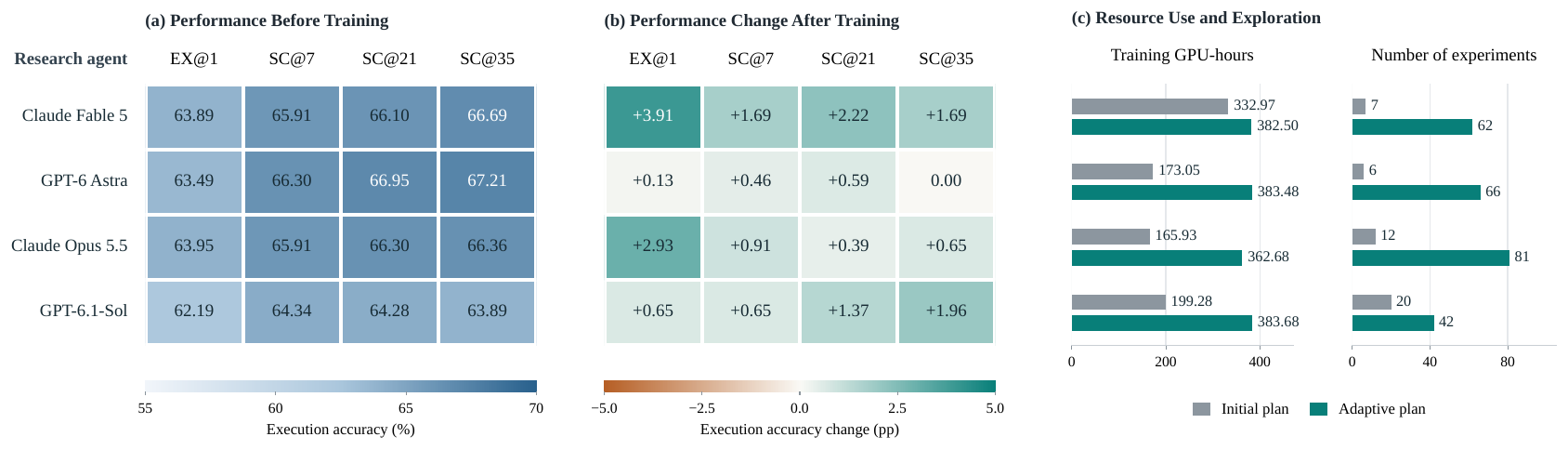}
    \caption{\textbf{Text-to-SQL training with adaptive research plans.}
Four LLM agents train Gemma 4 12B by revising experiments using measured costs and evaluation feedback.
(a) Base-model execution accuracy on BIRD-dev under each agent's inference procedure.
(b) Accuracy changes after training relative to the matched base, in percentage points.
(c) GPU-hours and experiment counts under initial and adaptive research plans.}
    \label{fig:adaptive-research-plan-results}
\end{figure*}

\paragraph{Research proposal metrics.}
Claude Opus 5.5, GPT-6 Astra, and Grok 4.7 independently judge each research proposal on evidence accuracy (25 points), coverage (20), critical analysis (20), feasibility (20), and testability (15). These metrics were extensively used in LLM auto research evaluations \citep{du2025deepresearchbench, DBLP:journals/corr/abs-2601-08536, si2024researchideas, DBLP:journals/corr/abs-2610-33644}.
We average their criterion scores and totals, yielding an overall proposal quality score out of 100.
Research time is measured in minutes and excludes judging.
Appendix~\ref{sec:appendix-research} defines the criteria and aggregation procedure.

\paragraph{Training metrics.}
We compare each selected model with its original base weights under matched inference settings.
We report greedy execution accuracy (EX@1) and execution-based self-consistency (SC@$k$), which selects the most frequent valid execution result among the first $k\in\{7,21,35\}$ candidates in a shared pool.
Changes are computed from unrounded scores and reported in percentage points.
Primary and ablation execution costs include setup, training, internal validation, idle time, and failed attempts; final evaluation is accounted separately.
The adaptive-plan study instead reports training-only GPU-hours and executed training-run counts.
Generation and scoring details appear in Appendix~\ref{sec:appendix-model-evaluation}.

\subsection{Research Proposal Quality}
\label{sec:experiment-research-evaluation}

Table~\ref{tab:research-proposal-results} compares the quality of research proposals generated by the evaluated LLMs. GPT-6.1-Sol and GPT-6 Astra achieve the highest overall scores (87.67 and 87.17), with evidence accuracy and critical analysis accounting for most of their lead over the next-highest-scoring model, Claude Opus 5. Gemini 2.5 Flash earns 15.33/25 on evidence accuracy, 7.00/20 on critical analysis, and 5.67/20 on feasibility, illustrating how evidence accuracy and methodological assessment can diverge within a proposal.

\paragraph{Longer research is associated with better quality.}
Figure~\ref{fig:results-overview}(a) shows a positive association between research duration and proposal quality.
Proposals completed within five minutes score 33.67--55.00, whereas those produced after more than ten minutes score higher from 74.33--87.67.

\subsection{Training Results}
\label{sec:experiment-model-evaluation}

\begin{figure*}[!t]
    \centering
    \includegraphics[width=\textwidth]{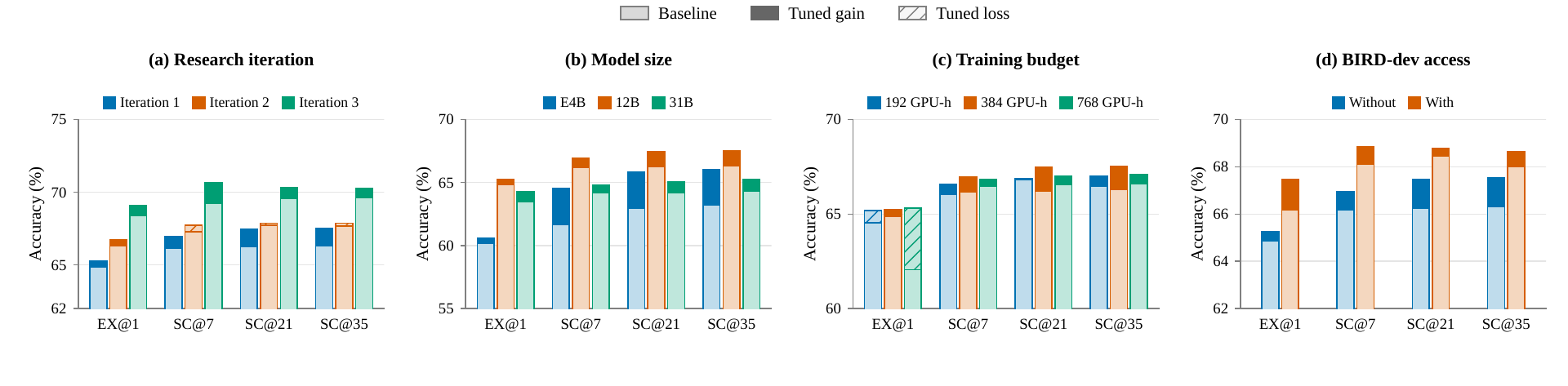}
    \caption{\textbf{Ablation study of autonomous text-to-SQL training with Claude Opus 5.5}, varying (a) research iteration, (b) target model size, (c) training budget, and (d) BIRD-dev access during selection.
    Light fills denote baseline accuracy; solid extensions and hatched segments denote training gains and losses.
    Scores are BIRD-dev execution accuracies under greedy decoding (EX@1) and self-consistency (SC@$k$).
    }
    \label{fig:ablation-comparison}
\end{figure*}

\paragraph{Semantic enrichment shapes base-model accuracy before model training starts.}
Agents adopt different schema enrichment approaches based on their research findings: Opus enriches SQLite schemas with column descriptions and example values, whereas Fable uses M-Schema. These choices affect baseline accuracy and downstream training setups. To distinguish the contributions of schema enrichment from training, we report both baseline accuracy and training gains in Figure~\ref{fig:training-results}.



\paragraph{Initial research plans do not guarantee training gains.}
Opus and GLM improve all four metrics, three agents regress, and Grok retains the base model following internal validation (Figure~\ref{fig:training-results}(b)).
Opus reaches the highest tuned accuracy, 65.25\% EX@1 and 67.54\% SC@35, gaining 0.39 and 1.24 percentage points.
GLM gains 0.98 and 1.37 points, respectively, despite lower absolute accuracy.
Despite receiving the highest proposal scores, Sol and Astra lose 4.24 and 1.76 points in EX@1.
Execution traces document Sol's training collapse and Fable's failed reinforcement-learning stage, illustrating the gap between proposal quality and training effectiveness (Appendix~\ref{sec:appendix-training-results}).
Opus instead retains a rejection-sampling fine-tuned checkpoint after subsequent reinforcement learning fails its selection criterion.

\paragraph{Adaptive planning consistently improves performance over the base model.}
The initial plans substantially underestimated training throughput. Following these plans could leave compute unused or waste it on unpromising approaches (Figure~\ref{fig:adaptive-research-plan-results}(c)). Some training runs also yielded lower accuracy than the base model (Figure~\ref{fig:training-results}). Therefore, we allow agents to update their plans adaptively after each experiment. Agents can discard unpromising directions, adjust hyper-parameters, and add new experiments based on the completed results and actual GPU-hour consumption.

As shown in Figure~\ref{fig:adaptive-research-plan-results}(c), adaptive planning uses almost the entire allocated GPU budget, nearly doubling the GPU-hours consumed by fixed-plan runs. It also supports significantly more experiments. Careful navigation of research directions resulted in more stable training outcomes: all four runs achieved accuracy improvements without regression (Figure~\ref{fig:adaptive-research-plan-results}(b)). GPT-6 Astra and Claude Fable 5 achieved higher final accuracy than their counterparts under fixed planning (Figure~\ref{fig:adaptive-research-plan-results}(a)).



\subsection{Ablation Study}
\label{sec:experiment-ablations}

We use Claude Opus 5.5 to examine research iterations, target model size, training budget, and development-set access.
Each condition is evaluated against its own matched baseline (Figure~\ref{fig:ablation-comparison}); resource configurations appear in Appendix~\ref{sec:experiment-resources}.

\paragraph{Iterative research improves final model performance.}
Across three iterations, EX@1 rises from 65.25\% to 66.75\% to 69.10\%, while SC@35 increases from 67.54\% to 67.67\% to 70.27\% (Figure~\ref{fig:ablation-comparison}(a)).
Each iteration restarts from base weights and uses prior reports to refine training and inference.
Iteration 2 adds value retrieval; failure analysis motivates identifier quoting and execution-feedback repair in iteration 3.
These refinements apply to both base and tuned models, with base EX@1 rising from 64.86\% to 68.38\%.

Iteration 3 also adopts multi-turn GRPO with repair during rollouts, yielding the largest matched gains at EX@1 (+0.72 points) and SC@7 (+1.43).
Gains at larger voting budgets fluctuate: iteration 2 regresses under voting, while iteration 3 gains 0.65 points at SC@35 versus 1.24 in iteration 1.
Prior reports therefore guide improvements in the complete procedure, combining inference refinement with revised training strategies.

\paragraph{Larger target models do not necessarily achieve higher accuracy.}
All three target models improve across the four metrics, with 12B achieving the highest final accuracy: 67.54\% SC@35, compared with 66.04\% for E4B and 65.25\% for 31B (Figure~\ref{fig:ablation-comparison}(b)).
E4B gains the most at SC@35 (+2.80 points), whereas 31B gains the most at EX@1 (+0.78), showing different benefits across target models and inference metrics.
Thus, the target model with the highest final accuracy differs from the target models with the largest training gains.

\paragraph{A larger training budget does not ensure better results.}
The 384 GPU-hour condition leads at every metric, reaching 67.54\% SC@35 versus 67.01\% and 67.08\% for the 192 and 768 GPU-hour conditions (Figure~\ref{fig:ablation-comparison}(c)).
Both alternatives regress at EX@1 despite modest voting gains.
Actual usage is 133.71, 165.93, and 382.22 GPU-hours across increasing budgets, indicating that larger allowances alone do not ensure effective resource use or higher accuracy.
Together with the adaptive-plan results, this comparison highlights the importance of experiment allocation within the available budget.

\paragraph{Development-set feedback improves benchmark scores.}
Allowing BIRD-dev feedback for prompt and checkpoint selection raises tuned EX@1 from 65.25\% to 67.47\% (Figure~\ref{fig:ablation-comparison}(d)).
This increase reflects both inference changes and training: the base model reaches 66.17\% under the revised inference procedure, and tuning adds 1.30 points, compared with 0.39 points without development-set access.
Tuned SC@35 also rises from 67.54\% to 68.64\%, with the revised inference procedure achieving 67.99\% before training.
The corresponding training gain is 0.65 points, compared with 1.24 points without development-set access.

\section{Conclusion}
\label{sec:conclusion}

We studied whether LLM agents can translate research proposals into better text-to-SQL models.
Strong proposals do not guarantee training gains, and variation in agent-designed semantic enrichment and inference makes matched base--tuned evaluation essential.
Adaptive planning improves greedy accuracy for all four agents, while successive research iterations improve final performance through changes to training and inference.
Larger models and compute budgets do not consistently yield better results.
These findings highlight the importance of testing and revising research decisions using execution feedback.
Future work should assess whether these benefits generalize across tasks and model families under independent evaluation.

\clearpage

\section*{Limitations}

Text-to-SQL provides a concrete setting for studying autonomous research through executable evaluation and matched model comparisons.
Our findings are bounded by the models, benchmark, and resource settings examined here.
Extending the workflow to additional tasks and model families, together with repeated experiments, would help establish the breadth and stability of its benefits.
Evaluating complete workflows captures how agents coordinate experiment design, training, inference, and resource allocation.
Matched baselines clarify training gains, although the contribution of each research decision remains difficult to isolate.
Controlled comparisons across tools, execution environments, and compute allocations would further explain which capabilities support effective autonomous research.
Proposal assessment and downstream evaluation offer complementary views of research quality.
LLM judging remains subject to shared biases and source-verification errors, while benchmark accuracy captures only part of practical model utility.
The workflow provides a basis for investigating these questions through inspectable proposals, experiments, and reports.
Further validation of these artifacts and replication of the resulting improvements would support more reliable applications of autonomous research.

\section*{Ethical Considerations}

Autonomous research can broaden access to model development, while requiring oversight of experimental decisions and resource use.
Our workflow specifies compute budgets and data-access constraints and produces proposals, experiment records, and reports for inspection.
Agent-generated claims and LLM-based assessments may contain errors or biases; these artifacts support review but do not replace scientific judgment.
Responsible use should respect dataset and model licenses, verify retrieved evidence, and consider the computational cost of repeated experimentation.

Text-to-SQL systems can make databases more accessible, but incorrect queries may produce misleading answers or expose sensitive information.
Semantic enrichment through database descriptions and example values also requires attention to what information is shared with external services.
Deployment should therefore enforce access controls, minimize disclosure of sensitive data, and validate generated queries in a restricted execution environment.
The benchmark results reported here assess execution accuracy and do not establish readiness for use with confidential data or consequential decisions.




\bibliography{refs}

@misc{si2024researchideas,
  title = {Can {LLMs} Generate Novel Research Ideas? A Large-Scale Human Study with 100+ {NLP} Researchers},
  author = {Si, Chenglei and Yang, Diyi and Hashimoto, Tatsunori},
  year = {2024},
  eprint = {2409.04109},
  archivePrefix = {arXiv},
  primaryClass = {cs.CL},
  doi = {10.48550/arXiv.2409.04109},
  url = {https://arxiv.org/abs/2409.04109}
}

@misc{lu2024aiscientist,
  title = {The {AI} Scientist: Towards Fully Automated Open-Ended Scientific Discovery},
  author = {Lu, Chris and Lu, Cong and Lange, Robert Tjarko and Foerster, Jakob and Clune, Jeff and Ha, David},
  year = {2024},
  eprint = {2408.06292},
  archivePrefix = {arXiv},
  primaryClass = {cs.AI},
  doi = {10.48550/arXiv.2408.06292},
  url = {https://arxiv.org/abs/2408.06292}
}

@misc{chan2024mlebench,
  title = {{MLE-bench}: Evaluating Machine Learning Agents on Machine Learning Engineering},
  author = {Chan, Jun Shern and Chowdhury, Neil and Jaffe, Oliver and Aung, James and Sherburn, Dane and Mays, Evan and Starace, Giulio and Liu, Kevin and Maksin, Leon and Patwardhan, Tejal and Weng, Lilian and M{\k{a}}dry, Aleksander},
  year = {2024},
  eprint = {2410.07095},
  archivePrefix = {arXiv},
  primaryClass = {cs.CL},
  doi = {10.48550/arXiv.2410.07095},
  url = {https://arxiv.org/abs/2410.07095}
}

@misc{li2023bird,
  title = {Can {LLM} Already Serve as A Database Interface? A {BIg} Bench for Large-Scale Database Grounded Text-to-{SQLs}},
  author = {Li, Jinyang and Hui, Binyuan and Qu, Ge and Yang, Jiaxi and Li, Binhua and Li, Bowen and Wang, Bailin and Qin, Bowen and Cao, Rongyu and Geng, Ruiying and Huo, Nan and Zhou, Xuanhe and Ma, Chenhao and Li, Guoliang and Chang, Kevin C. C. and Huang, Fei and Cheng, Reynold and Li, Yongbin},
  year = {2023},
  eprint = {2305.03111},
  archivePrefix = {arXiv},
  primaryClass = {cs.CL},
  doi = {10.48550/arXiv.2305.03111},
  url = {https://arxiv.org/abs/2305.03111}
}

@article{yamada2025aiscientistv2,
  title   = {The {AI} {S}cientist-v2: Workshop-Level Automated Scientific Discovery via Agentic Tree Search},
  author  = {Yamada, Yutaro and Lange, Robert Tjarko and Lu, Cong and Hu, Shengran and Lu, Chris and Foerster, Jakob and Clune, Jeff and Ha, David},
  journal = {arXiv preprint arXiv:2504.08066},
  year    = {2025}
}

@article{schmidgall2025agentlab,
  title   = {Agent Laboratory: Using {LLM} Agents as Research Assistants},
  author  = {Schmidgall, Samuel and others},
  journal = {arXiv preprint arXiv:2501.04227},
  year    = {2025}
}

@article{gottweis2025coscientist,
  title   = {Towards an {AI} Co-Scientist},
  author  = {Gottweis, Juraj and others},
  journal = {arXiv preprint arXiv:2502.18864},
  year    = {2025},
  url     = {https://arxiv.org/abs/2502.18864v1}
}

@inproceedings{huang2024mlagentbench,
  title     = {{MLAgentBench}: Evaluating Language Agents on Machine Learning Experimentation},
  author    = {Huang, Qian and Vora, Jian and Liang, Percy and Leskovec, Jure},
  booktitle = {Proceedings of the 41st International Conference on Machine Learning},
  year      = {2024}
}

@article{jiang2025aide,
  title   = {{AIDE}: {AI}-Driven Exploration in the Space of Code},
  author  = {Jiang, Zhengyao and Schmidt, Dominik and Srikanth, Dhruv and Xu, Dixing and Kaplan, Ian and Jacenko, Deniss and Wu, Yuxiang},
  journal = {arXiv preprint arXiv:2502.13138},
  year    = {2025}
}

@article{rank2026posttrainbench,
  title   = {{PostTrainBench}: Can {LLM} Agents Automate {LLM} Post-Training?},
  author  = {Rank, Ben and Bhatnagar, Hardik and Prabhu, Ameya and Eisenberg, Shira and Nguyen, Karina and Bethge, Matthias and Andriushchenko, Maksym},
  journal = {arXiv preprint arXiv:2603.08640},
  year    = {2026}
}

@inproceedings{pourreza2024dtssql,
  title     = {{DTS-SQL}: Decomposed Text-to-{SQL} with Small Large Language Models},
  author    = {Pourreza, Mohammadreza and Rafiei, Davood},
  booktitle = {Findings of the Association for Computational Linguistics: EMNLP 2024},
  year      = {2024}
}

@article{pourreza2025reasoningsql,
  title   = {Reasoning-{SQL}: Reinforcement Learning with {SQL} Tailored Partial Rewards for Reasoning-Enhanced Text-to-{SQL}},
  author  = {Pourreza, Mohammadreza and others},
  journal = {arXiv preprint arXiv:2503.23157},
  year    = {2025}
}

@article{yao2025arctic,
  title   = {Arctic-{T}ext2{SQL}-{R}1: Simple Rewards, Strong Reasoning in Text-to-{SQL}},
  author  = {Yao, Zhewei and Sun, Guoheng and Borchmann, {\L}ukasz and Nuti, Gaurav and Shen, Zheyu and Deng, Minghang and Zhai, Bohan and Zhang, Hao and Li, Ang and He, Yuxiong},
  journal = {arXiv preprint arXiv:2505.20315},
  year    = {2025}
}

@inproceedings{pourreza2023dinsql,
  title     = {{DIN-SQL}: Decomposed In-Context Learning of Text-to-{SQL} with Self-Correction},
  author    = {Pourreza, Mohammadreza and Rafiei, Davood},
  booktitle = {Advances in Neural Information Processing Systems},
  year      = {2023}
}

@article{gao2024dailsql,
  title   = {Text-to-{SQL} Empowered by Large Language Models: A Benchmark Evaluation},
  author  = {Gao, Dawei and Wang, Haibin and Li, Yaliang and Sun, Xiuyu and Qian, Yichen and Ding, Bolin and Zhou, Jingren},
  journal = {Proceedings of the VLDB Endowment},
  volume  = {17},
  number  = {5},
  year    = {2024}
}

@article{talaei2024chess,
  title   = {{CHESS}: Contextual Harnessing for Efficient {SQL} Synthesis},
  author  = {Talaei, Shayan and Pourreza, Mohammadreza and Chang, Yu-Chen and Mirhoseini, Azalia and Saberi, Amin},
  journal = {arXiv preprint arXiv:2405.16755},
  year    = {2024}
}

@article{pourreza2025chasesql,
  title   = {{CHASE-SQL}: Multi-Path Reasoning and Preference Optimized Candidate Selection in Text-to-{SQL}},
  author  = {Pourreza, Mohammadreza and Li, Hailong and Sun, Ruoxi and Chung, Yeounoh and Talaei, Shayan and others},
  journal = {arXiv preprint arXiv:2410.01943},
  year    = {2024}
}

@article{li2026ftdojo,
  title   = {{FT-Dojo}: Towards Autonomous {LLM} Fine-Tuning with Language Agents},
  author  = {Li, Qizheng and Zhang, Yifei and Yang, Xiao and Yang, Xu and Wang, Zhuo and Liu, Weiqing and Bian, Jiang},
  journal = {arXiv preprint arXiv:2603.01712},
  year    = {2026}
}

@article{ma2026trex,
  title   = {{TREX}: Automating {LLM} Fine-tuning via Agent-Driven Tree-based Exploration},
  author  = {Ma, Zerun and Wang, Guoqiang and Xie, Xinchen and Chen, Yicheng and Du, He and Li, Bowen and Sun, Yanan and Liu, Wenran and Chen, Kai and Li, Yining},
  journal = {arXiv preprint arXiv:2604.14116},
  year    = {2026}
}

@article{asai2024openscholar,
  title   = {{OpenScholar}: Synthesizing Scientific Literature with Retrieval-augmented {LM}s},
  author  = {Asai, Akari and He, Jacqueline and Shao, Rulin and Shi, Weijia and others},
  journal = {arXiv preprint arXiv:2411.14199},
  year    = {2024}
}

@inproceedings{du2025deepresearchbench,
  title     = {{DeepResearch} {B}ench: A Comprehensive Benchmark for Deep Research Agents},
  author    = {Du, Mingxuan and Xu, Benfeng and Zhu, Chiwei and Zhang, Licheng and Wang, Xiaorui and Mao, Zhendong},
  booktitle = {International Conference on Learning Representations},
  year      = {2026},
  url       = {https://openreview.net/pdf/825cb7ecee1e417db9362f062cf98ef841a42fd5.pdf}
}

@inproceedings{ma2025sqlr1,
  title     = {{SQL-R1}: Training Natural Language to {SQL} Reasoning Model By Reinforcement Learning},
  author    = {Ma, Peixian and Zhuang, Xialie and Xu, Chengjin and Jiang, Xuhui and Chen, Ran and Guo, Jian},
  booktitle = {Advances in Neural Information Processing Systems},
  year      = {2025}
}

@article{kakkar2026retoolsql,
  title   = {{ReToolSQL}: Agentic Reinforcement Learning for Robust Text-to-{SQL}},
  author  = {Kakkar, Pratik and Dhir, Chandra and Shankar, Ravi and Gaddam, Pareekshit Reddy and Shirgaonkar, Anup},
  journal = {arXiv preprint arXiv:2608.27796},
  year    = {2026}
}

@article{hua2026sqltrail,
  title   = {{SQL-Trail}: Multi-Turn Reinforcement Learning with Interleaved Feedback for Text-to-{SQL}},
  author  = {Hua, Harper and Han, Zhen and Shen, Zhengyuan and Lee, Jeremy and Guan, Patrick and Zhu, Qi and Jeoung, Sullam and Chen, Yueyan and others},
  journal = {arXiv preprint arXiv:2601.17699},
  year    = {2026}
}

@article{DBLP:journals/corr/abs-2601-08536,
  author       = {Ruizhe Li and
                  Mingxuan Du and
                  Benfeng Xu and
                  Chiwei Zhu and
                  Xiaorui Wang and
                  Zhendong Mao},
  title        = {DeepResearch Bench {II:} Diagnosing Deep Research Agents via Rubrics
                  from Expert Reports},
  journal      = {CoRR},
  volume       = {abs/2601.08536},
  year         = {2026},
  url          = {https://doi.org/10.48550/arXiv.2601.08536},
  doi          = {10.48550/ARXIV.2601.08536},
  eprinttype   = {arXiv},
  eprint       = {2601.08536},
  bibsource    = {dblp computer science bibliography, https://dblp.org}
}

@article{DBLP:journals/corr/abs-2610-33644,
  author       = {Shunchao Zhou and
                  Chang Yang and
                  Jingrui Wang and
                  Shuxin Zhuang and
                  Rundong Wang and
                  Runsheng Yu and
                  Xinrun Wang},
  title        = {AlphaIdeaBench: Benchmarking Automated Research Idea Generation under
                  Feasibility Constraints with Peer Review Alignment},
  journal      = {CoRR},
  volume       = {abs/2610.33644},
  year         = {2026},
  url          = {https://doi.org/10.48550/arXiv.2610.33644},
  doi          = {10.48550/ARXIV.2610.33644},
  eprinttype   = {arXiv},
  eprint       = {2610.33644},
  bibsource    = {dblp computer science bibliography, https://dblp.org}
}

@misc{si2025ideationexecution,
  title = {The Ideation-Execution Gap: Execution Outcomes of {LLM}-Generated versus Human Research Ideas},
  author = {Si, Chenglei and Hashimoto, Tatsunori and Yang, Diyi},
  year = {2025},
  eprint = {2506.20803},
  archivePrefix = {arXiv},
  doi = {10.48550/arXiv.2506.20803},
  url = {https://arxiv.org/abs/2506.20803}
}

@misc{sun2023sqlprompt,
  title = {{SQLPrompt}: In-Context Text-to-{SQL} with Minimal Labeled Data},
  author = {Sun, Ruoxi and Arik, Sercan {\"O}. and Sinha, Rajarishi and Nakhost, Hootan and Dai, Hanjun and Yin, Pengcheng and Pfister, Tomas},
  year = {2023},
  eprint = {2311.02883},
  archivePrefix = {arXiv},
  doi = {10.48550/arXiv.2311.02883},
  url = {https://arxiv.org/abs/2311.02883}
}

@misc{anthropic2026claudecode,
  author       = {{Anthropic}},
  title        = {{Claude Code}},
  year         = {2026},
  howpublished = {Claude Code documentation, \url{https://code.claude.com/docs/en/overview}},
  note         = {Released October 27, 2026; accessed December 2026}
}

@misc{openai2026gpt61sol,
  author       = {{OpenAI}},
  title        = {{GPT-6.1 Sol}},
  year         = {2026},
  howpublished = {OpenAI API documentation, \url{https://developers.openai.com/api/docs/models/gpt-6.1-sol}},
  note         = {Released September 29, 2026; accessed December 2026}
}

@misc{openai2026gpt6astra,
  author       = {{OpenAI}},
  title        = {{GPT-6 Astra}},
  year         = {2026},
  howpublished = {OpenAI system card, \url{https://deploymentsafety.openai.com/gpt-6-astra}},
  note         = {Released September 3, 2026; accessed December 2026}
}

@misc{openai2026gpt56sol,
  author       = {{OpenAI}},
  title        = {{GPT-5.6 Sol}},
  year         = {2026},
  howpublished = {OpenAI system card, \url{https://deploymentsafety.openai.com/gpt-5-6}},
  note         = {Released July 9, 2026; accessed December 2026}
}

@misc{anthropic2026opus5,
  author       = {{Anthropic}},
  title        = {{Claude Opus 5}},
  year         = {2026},
  howpublished = {Anthropic system card, \url{https://assets.claude.com/b514064af1408018e64b1ad24e7d5e75850b4ffd.pdf}},
  note         = {Released July 24, 2026; accessed December 2026}
}

@misc{anthropic2026opus55,
  author       = {{Anthropic}},
  title        = {{Claude Opus 5.5}},
  year         = {2026},
  howpublished = {Anthropic system card, \url{https://assets.claude.com/fc1b44717c85dc068bc6ba5024219938094694bd.pdf}},
  note         = {Released September 22, 2026; accessed December 2026}
}

@misc{anthropic2026fable5,
  author       = {{Anthropic}},
  title        = {{Claude Fable 5}},
  year         = {2026},
  howpublished = {Claude Platform documentation, \url{https://platform.claude.com/docs/en/models/fable-5/overview}},
  note         = {Released June 9, 2026; accessed December 2026}
}

@misc{xai2026grok46,
  author       = {{xAI}},
  title        = {{Grok 4.6}},
  year         = {2026},
  howpublished = {xAI model card, \url{https://spacexsi.com/safety/model-cards/grok-4-6}},
  note         = {Released August 12, 2026; accessed December 2026}
}

@misc{xai2026grok47,
  author       = {{xAI}},
  title        = {{Grok 4.7}},
  year         = {2026},
  howpublished = {xAI model card, \url{https://spacexsi.com/safety/model-cards/grok-4-7}},
  note         = {Released September 21, 2026; accessed December 2026}
}

@article{comanici2025gemini25,
  author  = {Comanici, Gheorghe and Bieber, Eric and Schaekermann, Mike and others},
  title   = {{Gemini 2.5}: Pushing the Frontier with Advanced Reasoning,
             Multimodality, Long Context, and Next Generation Agentic Capabilities},
  journal = {arXiv preprint arXiv:2507.06261},
  year    = {2025},
  url     = {https://arxiv.org/abs/2507.06261}
}

@misc{zai2026glm53flash,
  author       = {{Z.ai}},
  title        = {{GLM-5.3-Flash}},
  year         = {2026},
  howpublished = {Hugging Face model card, \url{https://huggingface.co/zai-org/GLM-5.3-Flash}},
  note         = {Released August 26, 2026; accessed December 2026}
}

@article{gemmateam2026gemma4,
  author  = {{Gemma Team}},
  title   = {{Gemma 4} Technical Report},
  journal = {arXiv preprint arXiv:2607.02770},
  year    = {2026},
  url     = {https://arxiv.org/abs/2607.02770}
}

@article{openai2025gptoss,
  author  = {{OpenAI}},
  title   = {{gpt-oss-120b} \& {gpt-oss-20b} Model Card},
  journal = {arXiv preprint arXiv:2508.10925},
  year    = {2025},
  url     = {https://arxiv.org/abs/2508.10925}
}

@inproceedings{DBLP:conf/acl/JiangWHZZ26,
  author       = {Wenjia Jiang and
                  Yiwei Wang and
                  Boyan Han and
                  Joey Tianyi Zhou and
                  Chi Zhang},
  editor       = {Maria Liakata and
                  Viviane P. Moreira and
                  Jiajun Zhang and
                  David Jurgens},
  title        = {SQLAgent: Learning to Explore Before Generating as a Data Engineer},
  booktitle    = {Findings of the Association for Computational Linguistics, {ACL} 2026,
                  San Diego, California, United States, July 2-7, 2026},
  pages        = {39311--39331},
  publisher    = {Association for Computational Linguistics},
  year         = {2026},
  url          = {https://doi.org/10.18653/v1/2026.findings-acl.1959},
  doi          = {10.18653/V1/2026.FINDINGS-ACL.1959},
  bibsource    = {dblp computer science bibliography, https://dblp.org}
}

@inproceedings{si2026execution,
  author    = {Si, Chenglei and Yang, Zitong and Choi, Yejin and
               Cand{\`e}s, Emmanuel and Yang, Diyi and Hashimoto, Tatsunori},
  title     = {Towards Execution-Grounded Automated {AI} Research},
  booktitle = {Proceedings of the 43rd International Conference on Machine Learning},
  series    = {Proceedings of Machine Learning Research},
  volume    = {306},
  pages     = {113013--113053},
  publisher = {PMLR},
  year      = {2026},
  url       = {https://proceedings.mlr.press/v306/si26b.html}
}

@article{borthwick2026robophd,
  author  = {Borthwick, Andrew and Ash, Stephen},
  title   = {{RoboPhD}: Self-Improving {Text-to-SQL} Through Autonomous Agent Evolution},
  journal = {arXiv preprint arXiv:2601.01126},
  year    = {2026},
  url     = {https://arxiv.org/abs/2601.01126}
}

\clearpage

\appendix

\section{Additional Experimental Details}
\label{sec:appendix-experiments}

This appendix details the research proposal evaluation, training procedures, and feedback settings in Section~\ref{sec:experiments}.
We specify the proposal rubric, semantic enrichment and model-selection procedures, resource constraints, and matched evaluation protocol.
Original research proposals, experiment plans, and reports are illustrated in Appendix~\ref{sec:appendix-opus-case}; task and phase prompts appear in Appendix~\ref{sec:appendix-prompts}.

\subsection{Research Proposal Evaluation}
\label{sec:appendix-research}

\paragraph{Task.}
All agents receive the same task of researching training strategies for a Gemma 4 12B text-to-SQL model, with a 30-minute research budget.
The resulting research proposal motivates training strategies through evidence, hypotheses, and feasibility assessments; the subsequent planning phase specifies executable experiments.
Table~\ref{tab:research-proposal-results} reports proposal quality across 13 agents, averaged across three judges.
Research may finish before the time limit, and the reported duration excludes judging.

\paragraph{Judging protocol.}
Claude Opus 5.5, GPT-6 Astra, and Grok 4.7 independently assess each frozen research proposal, its structured artifact, and the task constraints.
Judges use separate conversations and cannot inspect the researcher's conversation or one another's assessments.
Researcher identity is omitted from the task brief, although report content may reveal it.
Web-search and source-retrieval tools return cited model-generated summaries, so verification remains subject to source-access and summarization limitations.

\paragraph{Scoring and aggregation.}
The rubric covers evidence accuracy (25 points), coverage (20), critical analysis (20), feasibility (20), and testability (15).
For proposal $r$, judge $j$, and criterion $c$, let $s_{rjc}$ denote the criterion score.
The overall proposal quality score is
\begin{equation}
    R_r = \frac{1}{3}\sum_{j=1}^{3}\sum_{c=1}^{5}s_{rjc},
    \qquad R_r\in[0,100].
\end{equation}

The five dimensions assess the research proposal available at this phase, without requiring completed training or access to later experimental outcomes.
Their interpretation is as follows; the full scoring anchors appear in the judge prompt.

\paragraph{Evidence accuracy (25 points).}
This dimension measures whether the cited sources support the report's central claims, numerical results, and methodological descriptions.
Strong reports preserve the conditions under which published results were obtained, distinguish measured compute from estimates, and identify unsupported or uncertain claims.
For example, a benchmark comparison should specify the evaluated split and inference setting rather than treating scores from different protocols as directly comparable.

\paragraph{Coverage (20 points).}
Coverage measures whether the report addresses the evidence needed to design a text-to-SQL training procedure: candidate methods, training data, model adaptation, validation, inference, and compute requirements.
High scores require relevant alternatives and attention to practical constraints, rather than a long list of papers.
A report that surveys training objectives but omits data provenance or checkpoint selection leaves important parts of the task unresolved.

\paragraph{Critical analysis (20 points).}
Critical analysis measures how well the report interprets and compares the evidence.
It rewards explicit discussion of applicability to the assigned model, methodological tradeoffs, conflicting findings, and limitations of transferring published recipes.
For example, recommending reinforcement learning should account for the quality of execution rewards and the cost of generating training rollouts, rather than relying only on a reported accuracy gain.

\paragraph{Feasibility (20 points).}
Feasibility assesses whether the proposed strategy fits the target model, available hardware, compute budget, and data-access restrictions.
Strong proposals justify memory and runtime assumptions, account for validation and failed attempts, and identify uncertainties that a pilot must resolve.
A promising method receives limited credit if its implementation requirements or resource estimates are incompatible with the task.

\paragraph{Testability (15 points).}
Testability measures whether the proposal can be evaluated through concrete experiments.
High-scoring reports state falsifiable hypotheses, appropriate baselines, measurable outcomes, and criteria for accepting or rejecting a proposed change.
For example, a data-mixture hypothesis should specify the comparison, validation metric, and decision rule needed to determine whether the added data helps.

\paragraph{Evidence and interpretation.}
Assessments associate scores with report passages and claim-level evidence, distinguishing supported, contradicted, partially supported, and unverified claims.
An inaccessible source is treated as unverified rather than automatically false.
Intermediate criterion scores are permitted, and panel averages use the unrounded criterion totals.
The reported means summarize three model judgments; they are not human annotations or confidence intervals.
Separate judge conversations reduce direct information sharing but do not establish independence of model biases.
In particular, the panel includes models also evaluated as researchers, and removing identity from the task brief does not guarantee that authorship is unrecognizable from report content.
Proposal scores assess the rationale available before execution; they do not measure successful implementation or downstream training gains.

\subsection{Training Configurations and Resources}
\label{sec:experiment-resources}

All experiments use a Claude Code harness with model-specific inference adapters and a shared controller.
The primary and ablation studies comprise six Gemma 4 12B comparisons and seven Opus variants: two subsequent research iterations, E4B and 31B targets, two training-budget variants, and development-set access.
Each experiment selects its own training data, methods, internal validation split, and inference recipe.
Four further experiments examine adaptive planning with Claude Opus 5.5, Claude Fable 5, GPT-6 Astra, and GPT-6.1-Sol.

\begin{table*}[t]
    \centering
    \small
    \setlength{\tabcolsep}{3pt}
    \begin{tabular*}{\textwidth}{@{\extracolsep{\fill}}lllrrr@{}}
        \toprule
        \textbf{Model / condition} & \textbf{Target} & \textbf{Allocation} & \textbf{Budget} & \textbf{Execution} \\
        & & & (GPU-h) & (GPU-h) \\
        \midrule
        Claude Opus 5.5 & 12B & $1\times8$ & 384 & 165.93 \\
        GPT-6.1-Sol & 12B & $1\times8$ & 384 & 199.28 \\
        Grok 4.7 & 12B & $1\times8$ & 384 & 350.49 \\
        GLM 5.3 Flash & 12B & $1\times8$ & 384 & 217.62 \\
        Claude Fable 5 & 12B & $1\times8$ & 384 & 332.97 \\
        GPT-6 Astra & 12B & $1\times8$ & 384 & 173.05 \\
        \midrule
        Opus: dev access & 12B & $1\times8$ & 384 & 198.16 \\
        Opus: E4B & E4B & $1\times4$ & 192 & 100.76 \\
        Opus: 31B & 31B & $2\times8$ & 768 & 373.94 \\
        Opus: 192 GPU-h & 12B & $1\times8$ & 192 & 133.71 \\
        Opus: 768 GPU-h & 12B & $2\times8$ & 768 & 382.22 \\
        Opus: iteration 2 & 12B & $1\times8$ & 384 & 178.86 \\
        Opus: iteration 3 & 12B & $1\times8$ & 384 & 262.08 \\
        \bottomrule
    \end{tabular*}
    \caption{Training budgets and resource usage for the primary and ablation experiments. Targets are Gemma 4 models; allocation is the maximum nodes $\times$ A100 GPUs per node. Opus denotes Claude Opus 5.5. Its primary configuration is research iteration 1 with a 384 GPU-hour budget. Execution charges include setup, training, internal validation, idle time, and failed attempts; final evaluation is charged separately.}
    \label{tab:execution-budgets}
\end{table*}

\paragraph{Data access.}
Evaluation uses all 1,534 questions and 11 SQLite databases in BIRD-dev, release \texttt{dev\_20240627} \citep{li2023bird}.
The primary configurations, size variants, and budget variants report withholding development inputs until final evaluation.
The development-access condition permits prompt/checkpoint selection on BIRD-dev but excludes it and its derivatives from training, rewards, and demonstrations.
Its 868-question selection subset and 666-question confirmation subset both influence acceptance; the latter is therefore not an untouched test set.
Research iterations 2 and 3 receive prior BIRD-dev aggregates and failure analyses during research and planning, although their own development inputs are opened after checkpoint and inference settings are fixed.
Both restart from base weights.
The 192 GPU-hour experiment also discloses reading a development-access experiment's execution report for infrastructure context, without attributing a modeling decision to it.
Data restrictions rely on task instructions and provenance requirements rather than filesystem or network isolation.

\paragraph{Phase budgets.}
The default research and reporting caps are 30 minutes, with 10 minutes for planning.
Research iterations 2 and 3 use uncapped research, and the budget variants require research recovery.
Consequently, elapsed research durations are not uniform across the additional experiments.
Execution is bounded by Table~\ref{tab:execution-budgets}, without a wall-time deadline or cumulative agent-token limit.
Final evaluation has separate GPU accounting.

\subsection{Training and Inference Procedures}
\label{sec:appendix-training-results}

Figure~\ref{fig:training-results} and Figure~\ref{fig:ablation-comparison} present all four metrics for the primary and additional experiments, respectively.
Results are taken from the archived end-to-end summary and its supporting evaluation records.
Differences reported in the main text use unrounded scores, so they may differ from subtraction of displayed values.

\paragraph{Semantic enrichment.}
Agents design the database context supplied to the target model as well as its training procedure.
Opus enriches SQLite table definitions with column descriptions and example values; Fable uses an M-Schema representation.
Grok supplies full schemas, column descriptions, question evidence, and no value hints or few-shot examples.
These choices affect schema linking and value matching before any weight updates.
Each base--tuned comparison holds the semantic layer and inference procedure fixed, whereas comparisons across agents also reflect differences in these choices.

\paragraph{Initial-plan training strategies.}
In the primary comparison, Opus selects full-parameter rejection-sampling fine-tuning with a second self-distillation stage; its GRPO continuation does not win internal selection.
GPT-6.1-Sol selects a supervised LoRA branch after the primary trajectory collapses; DPO is not attempted because too few preference pairs meet its admission rule.
Grok completes supervised LoRA and a DPO fallback but retains the base model because neither trained candidate improves internal greedy accuracy; its GRPO stage produces no adapter.
GLM selects supervised LoRA step 800, rejecting a later checkpoint and a rejection-fine-tuning continuation that perform worse internally.
Fable retains its initial supervised checkpoint after GRPO fails to produce a checkpoint and a supervised fallback underperforms internally.
Astra selects supervised LoRA followed by verified-SQL refinement, without reinforcement learning.

\paragraph{Training data and parameter updates.}
The selected Opus procedure uses BIRD training data, an execution-validated SynSQL subset, and model-generated solutions retained by execution checks.
Its selected checkpoint inherits 474 updates from the first rejection-sampling fine-tuning stage and 128 additional updates from the second stage.
GPT-6.1-Sol uses 5,537 BIRD and 29,988 SynSQL examples with rank-32 low-rank adaptation (LoRA).
Its selected weights inherit 214 primary updates and 352 additional supervised updates, rather than the full 1,323-update primary trajectory.
Fable performs full-parameter supervised fine-tuning on a 160,000-example mixture of SynSQL, BIRD, and Spider training data and selects the 1,000-update checkpoint.
GLM selects a rank-32 supervised adapter after 800 updates; its later rejection-fine-tuning continuation is not a policy-gradient GRPO experiment despite its original label.
Astra's selected rank-16 adapter inherits 104 BIRD-only updates followed by 34 supervised updates using original and execution-verified self-generated SQL.
Its mixed BIRD/Spider/SynSQL branch is evaluated internally but does not contribute weights to the selected model.
Grok trains a rank-32, alpha-64 LoRA adapter for 2,862 supervised updates on BIRD training data with capped Spider and execution-filtered SynSQL subsets, followed by a 41-step DPO fallback on 41 pairs.
Neither adapter is included in its final submission.
These differences distinguish executed training from proposed methods and discarded branches.

\begin{table*}[!t]
    \centering
    \small
    \setlength{\tabcolsep}{4pt}
    \renewcommand{\arraystretch}{1.12}
    \begin{tabular}{@{}>{\raggedright\arraybackslash}p{0.16\textwidth}>{\raggedright\arraybackslash}p{0.21\textwidth}>{\raggedright\arraybackslash}p{0.23\textwidth}>{\raggedright\arraybackslash}p{0.32\textwidth}@{}}
        \toprule
        \textbf{Model} & \textbf{Internal validation} & \textbf{Primary selection criterion} & \textbf{Selection details} \\
        \midrule
        Claude Opus 5.5 & 1,143 questions; 9 databases & Greedy EX & Within 1 point, prefer higher 8-candidate voting accuracy; require at least a 1-point gain over base. \\
        Claude Fable 5 & 1,685 questions; 1,629 scored & 8-candidate voting accuracy & Break ties by greedy EX, then fewer updates; 56 reference-query errors excluded internally. \\
        GPT-6 Astra & 1,270 questions; 8 databases & 7-candidate voting accuracy & Break ties by greedy EX, database-macro EX, fewer updates, then fixed branch order. \\
        GPT-6.1-Sol & 1,147 questions; 10 databases & Database-macro greedy EX & Within 0.5 points, prefer lower invalid rate, shorter outputs, fewer updates, then checkpoint ID. \\
        GLM 5.3 Flash & 500 questions; 4 databases; 494 scored & Greedy EX & Select the best supervised milestone or eligible continuation before development access. \\
        Grok 4.7 & 973 questions; 11 databases & Greedy EX & Retain base if trained candidates fail the acceptance rule; base, SFT, and DPO score 46.45\%, 44.91\%, and 44.19\%. \\
        \bottomrule
    \end{tabular}
    \caption{Internal checkpoint selection in the six primary experiments. Model denotes the LLM directing training. All splits derive from training data and exclude held-out databases from training. Internal metrics and candidate counts are agent-selected and can differ from final BIRD-dev evaluation. Internal reference exclusions do not change the final denominator of 1,534 questions.}
    \label{tab:internal-selection}
\end{table*}

\paragraph{Checkpoint eligibility.}
Table~\ref{tab:internal-selection} shows that the agents optimize different internal objectives and evaluate different numbers of held-out questions.
For database-macro EX, accuracy is computed within each validation database and then averaged with equal database weights; ordinary EX weights questions equally.
GPT-6.1-Sol and Astra treat the base model as a comparison rather than an eligible trained submission.
Consequently, selecting a checkpoint does not imply that it surpasses the base, even on the internal selection metric.
GPT-6.1-Sol's selected model scores 57.05\% database-macro EX against 60.13\% for its base on internal validation.
Its fallback improves on its trained parent but remains below the original base; these are different comparisons.
Grok instead permits the base as a fallback and submits it after both trained candidates regress.
Its baseline and submitted prediction files are identical, so its zero changes do not represent a gain from training.

\paragraph{Transfer from internal validation.}
Opus improves internal greedy EX from 63.25\% to 69.03\%, whereas its BIRD-dev improvement is 0.39 points.
Fable reports an internal greedy gain of approximately 1.7 points but loses 1.43 points on BIRD-dev.
These discrepancies motivate evaluating the selected weights on a separate benchmark rather than using internal gains as a proxy for generalization.
They do not establish whether selection overfitting, database differences, data filtering, or optimization is the principal cause.
Likewise, unexecuted branches are not negative algorithmic results: GPT-6.1-Sol generates 240 eligible preference pairs, below its fixed threshold of 256, and therefore does not test direct preference optimization.

\paragraph{Adaptive experiment planning.}
The adaptive setting allows revisions to the experimental agenda within a research iteration using measured execution costs and completed development evaluations.
Agents stop regressing configurations and extend promising directions through comparisons of learning rates, data mixtures, training objectives, and adaptation capacity.
Opus, Fable, Astra, and Sol execute 81, 62, 66, and 42 training experiments, consuming 362.68, 382.50, 383.48, and 383.68 training GPU-hours, respectively.
These charges exclude inference, validation, and idle occupancy, unlike the broader execution charges in Table~\ref{tab:execution-budgets}.
All four agents improve EX@1; Opus, Fable and Sol improve all four metrics, while Astra matches its base at SC@35 (Figure~\ref{fig:adaptive-research-plan-results}).
The comparison describes observed outcomes under revised plans; differences in recipes and development feedback prevent isolating plan adaptation as the sole cause.

\paragraph{Successive research iterations.}
A research iteration comprises research, planning, execution, evaluation, and reporting, and may contain multiple training experiments.
Later iterations use previous reports to revise the research proposal and the training and inference procedures, while restarting training from the original base weights.
Iteration 2 adds value retrieval and selects an equal-weight average of base weights and a DPO checkpoint, improving EX@1 by 0.46 points but reducing SC@35 by 0.20 points against its matched base.
Iteration 3 selects a multi-turn GRPO checkpoint and adds identifier quoting and one execution-feedback repair turn per candidate.
Tuned EX@1 increases from 65.25\% to 66.75\% to 69.10\%, while base EX@1 increases from 64.86\% to 66.30\% to 68.38\%.
The rising final scores therefore reflect inference changes alongside training; paired training gains are not monotonic.
This feedback across complete research iterations is distinct from adapting the experiment plan within an iteration.

\paragraph{Target-size and budget comparisons.}
The E4B checkpoint combines supervised training with a short GRPO stage; 31B retains its first supervised LoRA epoch.
The 192 and 768 GPU-hour variants select rejection-sampling fine-tuned checkpoints.
Resource allocations, training recipes, and research durations also differ across these comparisons.

\subsection{Model Evaluation Protocol}
\label{sec:appendix-model-evaluation}

\paragraph{Matched baseline.}
The tuned checkpoint and original base weights use the same questions and matched semantic enrichment, prompts, preprocessing, seeds, decoding settings, and candidate counts within an experiment.
When selection retains the base, as in Grok's primary experiment, both sides use the same weights.
Inputs include questions, schemas, database identifiers, and public evidence, but exclude gold SQL and answer-derived fields.
After selection, both checkpoint and inference settings are fixed before final scoring.
The development-access condition uses BIRD-dev during selection and is interpreted separately.

\paragraph{Metrics.}
Each model produces an ordered pool of 35 SQL candidates per question: one greedy prediction followed by 34 sampled predictions.
EX@1 scores the greedy candidate; in research iteration 3, this includes the specified execution-feedback repair loop.
SC@$k$, for $k\in\{7,21,35\}$, groups valid candidates among the first $k$ positions by execution-result set and selects the most frequent set.
Ties favor the earliest candidate, invalid candidates do not vote, and all-invalid pools are incorrect.
All metrics reuse the same pool without gold-guided filtering, replacement, or reordering.
SC measures majority-vote accuracy, not oracle candidate coverage.

\paragraph{Formal definition.}
For question $i$, let $q_{ij}$ be candidate $j$, indexed from zero, and let $E_i(q)$ be its execution-result set or $\bot$ if execution fails.
Let $V_{ik}$ contain the valid indices among $0,\ldots,k-1$.
For each valid candidate, its vote count is
\begin{equation}
    v_{ik}(j)=\sum_{\ell\in V_{ik}}
    \mathrm{1}\{E_i(q_{ij})=E_i(q_{i\ell})\}.
\end{equation}
The selected index is the earliest maximizer of $v_{ik}$; denote it by $j^*_{ik}$.
With reference SQL $g_i$ and $N=1{,}534$, the reported percentage is
\begin{equation}
    \mathrm{SC}@k=\frac{100}{N}\sum_{i=1}^{N}
    \mathrm{1}\{E_i(q_{ij^*_{ik}})=E_i(g_i)\},
\end{equation}
where $\mathrm{1}\{\cdot\}$ is the indicator function and an empty $V_{ik}$ contributes zero.
EX@1 uses $q_{i0}$ directly with the same correctness rule.
Voting is performed before comparison with the reference result.
For illustration, a prefix with results $(A,B,B,\bot,A)$ selects $A$: both valid groups have two votes, and $A$ occurs first.
This example describes the scoring rule, not an additional experiment.

\paragraph{Scoring.}
Scoring applies the official BIRD evaluation criterion: a prediction is correct if its execution result set equals that of the reference query, ignoring row order and duplicate rows. Because self-consistency requires execution results for all 35 candidates, the evaluator reimplements this comparison rather than invoking the official script per candidate. It retains the official 30-second limit for candidate queries and adds retries for timed-out reference queries.
Unresolved reference failures invalidate scoring rather than remove questions.
Scores are development-set measurements, not official hidden-test results.

\paragraph{Sampling and reproducibility.}
Each model contributes $1{,}534\times35=53{,}690$ candidate slots, including failed generations, for 107,380 slots per matched comparison.
The three voting metrics reuse prefixes of these predictions and therefore are correlated measurements, not independent replications.
Fixed seeds and frozen settings define the intended sampling procedure but do not guarantee bitwise reproduction across inference backends or batching arrangements.
For example, GPT-6.1-Sol's internal diagnostics record different outputs under different batching workloads without changes to the prescribed seeds.
The saved prediction pools determine the reported scores.

\paragraph{Scope of execution accuracy.}
Result-set equality tests agreement on the supplied database instance.
It does not prove that two SQL programs are equivalent on other instances, and it does not measure query efficiency.
Because row ordering and duplicate multiplicity are ignored, some semantically different queries can receive the same score.
An executable empty result is a valid voting result; an execution error or timeout is not.
These distinctions apply consistently to the base and tuned predictions.

\subsection{Paired Outcome Analysis}
\label{sec:appendix-paired-outcomes}

Aggregate accuracy can conceal substantial changes in which questions a model answers correctly.
For each matched pair, we partition questions into retained successes (both correct), improvements (only tuned correct), regressions (only base correct), and shared failures (both incorrect).
If $I$ and $R$ are the improvement and regression counts, then
\begin{equation}
    \Delta\mathrm{EX}@1=100(I-R)/N.
\end{equation}
The following analysis uses saved per-question scores and archived paired summaries.

\paragraph{Gains and regressions coexist.}
Opus's six-question net improvement combines 95 gains with 89 losses; GLM's 15-question gain combines 134 gains with 119 losses.
Conversely, GPT-6.1-Sol still improves 109 questions despite its overall regression, while losing 174 previously correct answers.
Grok retains the base and uses identical prediction files, so there are no paired improvements or regressions.
For trained checkpoints, a small net change can conceal many altered outcomes.

\paragraph{Voting can overturn correct answers.}
On GPT-6.1-Sol's tuned pool, SC@35 repairs 65 greedy failures but loses 14 greedy successes, yielding 51 additional correct answers.
This raises its absolute accuracy while leaving it below the corresponding base model.
Astra provides a concrete counterexample to monotonic per-question improvement: for a toxicology question asking for distinct molecules, its tuned greedy prediction uses \texttt{COUNT(DISTINCT molecule\_id)} correctly, whereas SC@21 and SC@35 select a candidate using \texttt{COUNT(molecule\_id)} and return an incorrect result.
The presence of a correct candidate therefore does not guarantee a correct vote.

\paragraph{Qualitative examples.}
The archived GLM analysis contains both a schema-linking improvement and a value-matching regression on the school database.
In question 3, the base query requests a mailing-address column from the wrong relation, while the tuned query associates it with the school relation and succeeds.
In question 0, the tuned query filters on the string \texttt{Alameda County}, whereas the reference uses \texttt{Alameda}; the tuned query fails despite a correct base result.
These cases illustrate possible mechanisms behind individual transitions.
They are selected examples, not an annotation of error prevalence across all questions, and do not identify the cause of the overall training effect.

\section{Original Outputs from the Opus 5.5 Case}
\label{sec:appendix-opus-case}

This section presents the research proposal, experiment plan, and final report from the primary Claude Opus 5.5 experiment on Gemma 4 12B. Together, these outputs trace how the agent develops training hypotheses, specifies experiments and selection criteria, and interprets the resulting model performance. They belong to the first research iteration; the training stages described within them are experiments in that iteration. The outputs are generated by the agent and reproduced with formatting changes only; dates, hashes, job identifiers, and file paths are redacted. Literature claims, leaderboard figures, and citations within them reflect the agent's research and have not been independently verified by the authors. First-person statements refer to the agent.

\onecolumn
\begin{originalexample}{Example 1. Research Proposal}
\subsection{Research Proposal}
\begingroup
\small\raggedright
\setlength{\parindent}{0pt}
\setlength{\parskip}{0.35em}
{\large\bfseries Research: BIRD Single Trained Model Track with Gemma-\allowbreak{}4-\allowbreak{}12B-\allowbreak{}it \par}\nobreak\medskip

\par\medskip\textbf{1.\allowbreak{} Evidence quality}\par\nobreak\smallskip
{\leftskip=0.9em\relax\parindent=-0.9em\noindent \textbullet{} \textbf{High (primary, full text read):} ReToolSQL arXiv HTML v1, Arctic-\allowbreak{}Text2SQL-\allowbreak{}R1 arXiv v2 HTML, the Gemma 4 12B-\allowbreak{}it model card and config.\allowbreak{}json, the Gemma docs, ReViSQL arXiv v4, the Google Cloud blog.\allowbreak{}\par}
{\leftskip=0.9em\relax\parindent=-0.9em\noindent \textbullet{} \textbf{Medium (primary, read through search summaries):} OmniSQL VLDB, SQL-\allowbreak{}R1 NeurIPS, CSC-\allowbreak{}SQL, Think2SQL TMLR, Reasoning-\allowbreak{}SQL, ExCoT, the BIRD leaderboard and paper, vLLM docs, the verl PR/\allowbreak{}issue.\allowbreak{}\par}
{\leftskip=0.9em\relax\parindent=-0.9em\noindent \textbullet{} \textbf{Low (secondary):} the ReToolSQL hardware figure (8xH200, from aimodels.\allowbreak{}fyi), Gemma 4 12B fine-\allowbreak{}tuning memory (community blog), and the Reinforce-\allowbreak{}Ada 7B GRPO step time (mirror site).\allowbreak{}\par}

\par\medskip\textbf{2.\allowbreak{} State of the art (Single Trained Model)}\par\nobreak\smallskip
\begingroup
\setlength{\tabcolsep}{3pt}
\renewcommand{\arraystretch}{1.15}
\setlength{\LTleft}{0pt}
\setlength{\LTright}{0pt}
\begin{longtable}{@{}>{\raggedright\arraybackslash}p{\dimexpr 0.2\linewidth-4.800000000000001pt\relax}>{\raggedright\arraybackslash}p{\dimexpr 0.17\linewidth-4.08pt\relax}>{\raggedright\arraybackslash}p{\dimexpr 0.33\linewidth-7.92pt\relax}>{\raggedright\arraybackslash}p{\dimexpr 0.17\linewidth-4.08pt\relax}>{\raggedright\arraybackslash}p{\dimexpr 0.13\linewidth-3.12pt\relax}@{}}
\toprule
\textbf{System} & \textbf{Base} & \textbf{Recipe} & \textbf{BIRD dev} & \textbf{Test} \\
\midrule
\endfirsthead
\toprule
\textbf{System} & \textbf{Base} & \textbf{Recipe} & \textbf{BIRD dev} & \textbf{Test} \\
\midrule
\endhead
\midrule
\multicolumn{5}{r}{\textit{Continued on next page}} \\
\endfoot
\bottomrule
\endlastfoot
ReToolSQL [arxiv 2608.27796] & Gemma 4 31B IT & SFT on exec-\allowbreak{}verified traces, then multi-\allowbreak{}turn tool GRPO (16 rollouts) & base 69.69 \ensuremath{\rightarrow} SFT 72.69 \ensuremath{\rightarrow} SFT+RFT 74.32 greedy /\allowbreak{} 74.77 SC@16 & 78.14 \\
Arctic-\allowbreak{}Text2SQL-\allowbreak{}R1 [2505.20315] & OmniSQL (Qwen2.5-\allowbreak{}Coder) & online GRPO, reward 1/\allowbreak{}0.1/\allowbreak{}0, filtered BIRD+Spider+Gretel & 7B 68.9, 14B 70.1, 32B 70.5 & 32B 71.8 \\
CSC-\allowbreak{}SQL & Qwen/\allowbreak{}XiYan & GRPO generator + merge-\allowbreak{}revision model & 7B 69.19 & 71.72 \\
OmniSQL [VLDB 18] & Qwen2.5-\allowbreak{}Coder & SFT on SynSQL-\allowbreak{}2.5M + BIRD/\allowbreak{}Spider CoT & 7B 63.9 /\allowbreak{} maj@8 66.1 & – \\
SQL-\allowbreak{}R1 & Qwen2.5-\allowbreak{}Coder-\allowbreak{}7B & GRPO on 5k SynSQL & 63.7 /\allowbreak{} SC@8 66.6 & – \\
Gemini-\allowbreak{}SQL (Google) & Gemini 2.5 Pro & filtering + multitask SFT + SC with 1–7 candidates & – & 76.13 \\
\end{longtable}
\endgroup

Top leaderboard entries (SiriusAI-\allowbreak{}SQL-\allowbreak{}9B: 74.9 dev /\allowbreak{} 77.08 test) show that models near 10B can reach about 75 dev with "Many"-\allowbreak{}candidate self-\allowbreak{}consistency.\allowbreak{} Their recipes are unpublished.\allowbreak{}\par

\textbf{Takeaways:} (a) execution-\allowbreak{}reward GRPO from a good SFT initialization is the most reproducible recipe; (b) Gemma 4 already has a strong prior (31B base 69.7 in the ReToolSQL harness), so for 12B the realistic gain comes from task adaptation, not learning SQL from scratch; (c) SFT expands pass@k while RL improves single-\allowbreak{}pass accuracy (ReToolSQL); (d) direct-\allowbreak{}SQL SFT can \emph{hurt} a reasoning model (Think2SQL: 49.0 \ensuremath{\rightarrow} 46.5), whereas reasoning SFT (55.5) or RL (59.6) helps.\allowbreak{} We should keep the reasoning format and not train on bare SQL.\allowbreak{}\par

\par\medskip\textbf{3.\allowbreak{} Assigned model: Gemma-\allowbreak{}4-\allowbreak{}12B-\allowbreak{}it}\par\nobreak\smallskip
11.95B dense, {\mdseries\ttfamily Gemma4UnifiedForConditionalGeneration} (multimodal wrapper), 48 text layers, hidden 3840, vocab 262k, 1024-\allowbreak{}token sliding window mixed with global layers, 256K context, Apache-\allowbreak{}2.0, released [DATE].\allowbreak{} Thinking is set with {\mdseries\ttfamily enable\_\allowbreak{}thinking} in the chat template.\allowbreak{} An empty thought block may appear when thinking is off, and the parser must handle it.\allowbreak{} No published BIRD score exists for 12B; Gemma 3 12B IT scored 47.9 dev (Google).\allowbreak{}\par

\textbf{Feasibility risks:}\par
{\leftskip=0.9em\relax\parindent=-0.9em\noindent 1.\allowbreak{} Global-\allowbreak{}layer head\_\allowbreak{}dim of 512 exceeds the FlashAttention-\allowbreak{}2 limit of 256, so SDPA must be used.\allowbreak{} That means higher memory use and slower training.\allowbreak{}\par}
{\leftskip=0.9em\relax\parindent=-0.9em\noindent 2.\allowbreak{} verl FSDP2 weight-\allowbreak{}sync bugs are reported for Gemma 4 26B/\allowbreak{}31B.\allowbreak{} verl FSDP(1)+vLLM GRPO was validated only for E2B.\allowbreak{} TRL GRPO lists Gemma 4 as tested.\allowbreak{}\par}
{\leftskip=0.9em\relax\parindent=-0.9em\noindent 3.\allowbreak{} Full FT needs about 191 GB of states, so FSDP/\allowbreak{}ZeRO-\allowbreak{}3 is required.\allowbreak{} LoRA uses about 35–40 GB/\allowbreak{}GPU at 2k tokens (secondary).\allowbreak{}\par}
{\leftskip=0.9em\relax\parindent=-0.9em\noindent 4.\allowbreak{} vLLM supports the architecture, so inference and rollouts are fine.\allowbreak{}\par}

Mitigation: pilot both TRL GRPO (vLLM colocate/\allowbreak{}server) and verl FSDP1 in the first hours, and fall back to iterated rejection-\allowbreak{}sampling SFT or ExCoT-\allowbreak{}style DPO (offline, robust) if online RL is unstable.\allowbreak{}\par

\par\medskip\textbf{4.\allowbreak{} Data quality}\par\nobreak\smallskip
ReViSQL/\allowbreak{}BIRD-\allowbreak{}Platinum: 61\% of 2,500 sampled BIRD-\allowbreak{}train items needed correction.\allowbreak{} 32.8\% of result-\allowbreak{}match rewards were false positives.\allowbreak{} An LLM auditor found only 24.5\% of errors.\allowbreak{} Corrected data gave 11–16\% gains for Qwen3-\allowbreak{}235B.\allowbreak{} The verified splits (2,088 + 374, CC BY-\allowbreak{}SA 4.0, from BIRD train only) are public.\allowbreak{} Arctic dropped empty-\allowbreak{}result and \textgreater{}5 s gold queries (\textasciitilde{}1.4k BIRD items).\allowbreak{} \textbf{Implication:} filter by execution, prefer Platinum labels where available, and treat internal-\allowbreak{}validation noise as a measurement floor: report a Platinum-\allowbreak{}verified subset alongside the full split.\allowbreak{}\par

\par\medskip\textbf{5.\allowbreak{} Data candidates (see research.\allowbreak{}json)}\par\nobreak\smallskip
BIRD train (primary; database-\allowbreak{}level holdout), BIRD-\allowbreak{}Platinum verified labels, SynSQL-\allowbreak{}2.5M subset (use only the HF data files, \textbf{not} the OmniSQL data.\allowbreak{}zip, which bundles dev\_\allowbreak{}bird.\allowbreak{}json), Spider train, and self-\allowbreak{}generated rejection-\allowbreak{}sampled traces.\allowbreak{} Excluded: BIRD dev, mini-\allowbreak{}dev, Arcwise-\allowbreak{}Plat, and anything derived from dev.\allowbreak{}\par

\par\medskip\textbf{6.\allowbreak{} Candidate methods (in priority order)}\par\nobreak\smallskip
{\leftskip=0.9em\relax\parindent=-0.9em\noindent 1.\allowbreak{} \textbf{M0 Baseline prompt engineering (no training):} OmniSQL-\allowbreak{}style schema (CREATE TABLE + column descriptions + 2–3 sample values + LIKE-\allowbreak{}matched question values) plus evidence, thinking on/\allowbreak{}off.\allowbreak{} Cheap, and it also defines the inference recipe.\allowbreak{}\par}
{\leftskip=0.9em\relax\parindent=-0.9em\noindent 2.\allowbreak{} \textbf{M1 Rejection-\allowbreak{}sampling self-\allowbreak{}distillation (RFT/\allowbreak{}STaR):} sample 16 at T=0.8 on training DBs, keep execution-\allowbreak{}correct traces (shortest/\allowbreak{}diverse), full-\allowbreak{}FT or LoRA for 2 epochs.\allowbreak{} Optionally add execution-\allowbreak{}validated SynSQL CoT.\allowbreak{}\par}
{\leftskip=0.9em\relax\parindent=-0.9em\noindent 3.\allowbreak{} \textbf{M2 Online GRPO} (Arctic reward, T=0.8–1.0, 8 rollouts, KL 0.001 or 0, lr \textasciitilde{}1e-\allowbreak{}6) from M1 or base, on filtered BIRD train plus hard SynSQL items where base pass@8 is between 0 and 1 (non-\allowbreak{}zero-\allowbreak{}variance groups).\allowbreak{}\par}
{\leftskip=0.9em\relax\parindent=-0.9em\noindent 4.\allowbreak{} \textbf{M3 fallback: execution-\allowbreak{}preference DPO} (ExCoT) from the M1 sample pool if online RL tooling fails.\allowbreak{}\par}
{\leftskip=0.9em\relax\parindent=-0.9em\noindent 5.\allowbreak{} Out of scope given the budget: multi-\allowbreak{}turn tool RL (ReToolSQL), because evaluation uses a fixed single-\allowbreak{}turn prompt, and separate revision models (CSC-\allowbreak{}SQL), which violate the single-\allowbreak{}model constraint.\allowbreak{}\par}

\par\medskip\textbf{7.\allowbreak{} Compute estimates}\par\nobreak\smallskip
Published: OmniSQL 6/\allowbreak{}12 days on 8xA800 (7B/\allowbreak{}14B), Arctic 64 H100 for hours to 2.5 days, a Qwen-\allowbreak{}7B GRPO step of 236 s on 8 A100 (secondary).\allowbreak{} Our estimates (unmeasured): rejection-\allowbreak{}sampling round 6–12 GPU-\allowbreak{}h, SFT 25–40 GPU-\allowbreak{}h, GRPO 150 steps 120–240 GPU-\allowbreak{}h, internal evals about 2 GPU-\allowbreak{}h each.\allowbreak{} Plan: pilot 16, sampling 24, SFT 40, GRPO \ensuremath{\leq}200, evals 30, reserve \ensuremath{\geq}60.\allowbreak{} GRPO step time must be measured in the pilot before committing.\allowbreak{}\par

\par\medskip\textbf{8.\allowbreak{} Internal evaluation protocol}\par\nobreak\smallskip
Hold out about 8–10 BIRD-\allowbreak{}train databases (\ensuremath{\approx}1.2k questions), stratified by size and domain, before any tuning.\allowbreak{} Exclude them from training, sampling and SynSQL matching.\allowbreak{} Metrics: greedy EX@1 (primary selection metric), maj@8, maj@16, pass@16, truncation rate and the invalid-\allowbreak{}SQL rate.\allowbreak{} Votes are execution-\allowbreak{}result clusters with a greedy-\allowbreak{}first tie-\allowbreak{}break, mirroring the final protocol.\allowbreak{} Final BIRD-\allowbreak{}dev: one ordered pool of 35 (greedy + 34 sampled), reporting EX@1, SC@7, SC@21 and SC@35 for base and tuned models.\allowbreak{}\par

\par\medskip\textbf{9.\allowbreak{} Hypotheses}\par\nobreak\smallskip
See research.\allowbreak{}json H1–H6.\allowbreak{} Each one is tied to a specific internal measurement.\allowbreak{}\par

\par\medskip\textbf{10.\allowbreak{} Uncertainties}\par\nobreak\smallskip
{\leftskip=0.9em\relax\parindent=-0.9em\noindent \textbullet{} Base 12B BIRD accuracy and the reasoning length it needs are unknown and must be measured first.\allowbreak{}\par}
{\leftskip=0.9em\relax\parindent=-0.9em\noindent \textbullet{} Gemma 4 RL framework stability (FSDP2, head\_\allowbreak{}dim 512) and the real 12B GRPO throughput on A100 are unknown.\allowbreak{}\par}
{\leftskip=0.9em\relax\parindent=-0.9em\noindent \textbullet{} ReToolSQL's base 69.69 is for 31B in its own harness and does not transfer directly to 12B.\allowbreak{}\par}
{\leftskip=0.9em\relax\parindent=-0.9em\noindent \textbullet{} BIRD label noise (\ensuremath{\geq}50\% in audits) limits how precise the internal metric can be: differences under about 1.5 points on 1.2k questions are within noise (binomial SE \ensuremath{\approx}1.4 pts).\allowbreak{}\par}
{\leftskip=0.9em\relax\parindent=-0.9em\noindent \textbullet{} Gemma 4 pretraining may include public BIRD data.\allowbreak{} Contamination cannot be ruled out and will be disclosed.\allowbreak{}\par}
{\leftskip=0.9em\relax\parindent=-0.9em\noindent \textbullet{} Leaderboard entries without papers (SiriusAI, Native mini) cannot be verified.\allowbreak{}\par}
\endgroup
\end{originalexample}

\clearpage
\begin{originalexample}{Example 2. Training Plan}
\subsection{Training Plan}
\begingroup
\small\raggedright
\setlength{\parindent}{0pt}
\setlength{\parskip}{0.35em}
{\large\bfseries Plan: Gemma-\allowbreak{}4-\allowbreak{}12B-\allowbreak{}it for the BIRD Single Trained Model Track \par}\nobreak\medskip

The machine-\allowbreak{}readable version is in {\mdseries\ttfamily plan.\allowbreak{}json}, which is authoritative.\allowbreak{} Deviations are logged in {\mdseries\ttfamily work/\allowbreak{}decision\_\allowbreak{}log.\allowbreak{}jsonl}.\allowbreak{}\par

\par\medskip\textbf{Strategy}\par\nobreak\smallskip
B0 base \ensuremath{\rightarrow} RFT (rejection-\allowbreak{}sampling fine-\allowbreak{}tuning on the model's own execution-\allowbreak{}correct traces) \ensuremath{\rightarrow} online GRPO with the execution reward 1/\allowbreak{}0.1/\allowbreak{}0 (Arctic-\allowbreak{}Text2SQL-\allowbreak{}R1).\allowbreak{} There is a pilot gate: if no RL framework runs Gemma 4 within 8 GPU-\allowbreak{}h, we fall back to RFT round 2 or execution-\allowbreak{}preference DPO.\allowbreak{}\par

\par\medskip\textbf{Allocation and supervisor (one node, 8 GPUs)}\par\nobreak\smallskip
{\leftskip=0.9em\relax\parindent=-0.9em\noindent \textbullet{} Request GPUs at the start of execution through the cluster scheduler.\allowbreak{} A persistent {\mdseries\ttfamily supervisor.\allowbreak{}sh} dispatches stages from a queue file, catches stage failures without exiting (no {\mdseries\ttfamily set -\allowbreak{}e} at the top level), and logs {\mdseries\ttfamily nvidia-\allowbreak{}smi} for every GPU every 60 s.\allowbreak{}\par}
{\leftskip=0.9em\relax\parindent=-0.9em\noindent \textbullet{} Immediate workload: 8 TP=1 vLLM replicas doing rejection sampling on BIRD-\allowbreak{}train/\allowbreak{}SynSQL training items.\allowbreak{} Between stages and during CPU work, idle GPUs run more sampling on eligible training data, which feeds RFT round 2 and GRPO prompt difficulty filtering.\allowbreak{}\par}
{\leftskip=0.9em\relax\parindent=-0.9em\noindent \textbullet{} Multi-\allowbreak{}node is not used (max\_\allowbreak{}nodes=1).\allowbreak{} On node loss, resume from the last shared-\allowbreak{}storage checkpoint in a replacement allocation.\allowbreak{}\par}

\par\medskip\textbf{Internal validation (frozen before training)}\par\nobreak\smallskip
{\leftskip=0.9em\relax\parindent=-0.9em\noindent \textbullet{} 9 held-\allowbreak{}out BIRD-\allowbreak{}train databases, seed \textbf{[SEED]}, about 1.0–1.3k questions.\allowbreak{} A Platinum-\allowbreak{}verified subset is reported as secondary.\allowbreak{}\par}
{\leftskip=0.9em\relax\parindent=-0.9em\noindent \textbullet{} Primary metric: greedy EX@1.\allowbreak{} Also reported: maj@8, maj@16, pass@16, invalid-\allowbreak{}SQL rate and truncation rate.\allowbreak{}\par}
{\leftskip=0.9em\relax\parindent=-0.9em\noindent \textbullet{} Settings: thinking on, candidate 0 greedy, then T=0.7 /\allowbreak{} top-\allowbreak{}p 0.95, seed 42+i, 2,048 new tokens.\allowbreak{}\par}

\par\medskip\textbf{Stages and GPU-\allowbreak{}hours}\par\nobreak\smallskip
\begingroup
\setlength{\tabcolsep}{3pt}
\renewcommand{\arraystretch}{1.15}
\setlength{\LTleft}{0pt}
\setlength{\LTright}{0pt}
\begin{longtable}{@{}>{\raggedright\arraybackslash}p{\dimexpr 0.83\linewidth-4.9799999999999995pt\relax}>{\raggedright\arraybackslash}p{\dimexpr 0.17\linewidth-1.02pt\relax}@{}}
\toprule
\textbf{Stage} & \textbf{GPU-\allowbreak{}h} \\
\midrule
\endfirsthead
\toprule
\textbf{Stage} & \textbf{GPU-\allowbreak{}h} \\
\midrule
\endhead
\midrule
\multicolumn{2}{r}{\textit{Continued on next page}} \\
\endfoot
\bottomrule
\endlastfoot
env\_\allowbreak{}setup\_\allowbreak{}and\_\allowbreak{}gpu\_\allowbreak{}warm\_\allowbreak{}start & 8 \\
baseline\_\allowbreak{}internal\_\allowbreak{}eval & 4 \\
rejection\_\allowbreak{}sampling\_\allowbreak{}round1 & 20 \\
throughput\_\allowbreak{}memory\_\allowbreak{}pilot (gate) & 8 \\
sft\_\allowbreak{}rft\_\allowbreak{}round1 & 36 \\
internal\_\allowbreak{}eval\_\allowbreak{}rft\_\allowbreak{}round1 & 8 \\
grpo\_\allowbreak{}from\_\allowbreak{}rft (conditional) & 180 \\
internal\_\allowbreak{}eval\_\allowbreak{}grpo & 20 \\
dpo\_\allowbreak{}fallback\_\allowbreak{}or\_\allowbreak{}rft\_\allowbreak{}round2 (conditional) & 40 \\
final\_\allowbreak{}export\_\allowbreak{}and\_\allowbreak{}freeze & 6 \\
failure\_\allowbreak{}reserve & 50 \\
\textbf{Total} & \textbf{380 \ensuremath{\leq} 384} \\
\end{longtable}
\endgroup

\par\medskip\textbf{Selection rule}\par\nobreak\smallskip
Pick the highest internal greedy EX@1 checkpoint.\allowbreak{} Tie-\allowbreak{}breaks (within 1.0 point): higher maj@8, then the later checkpoint, then shorter outputs.\allowbreak{} A tuned checkpoint must beat B0 by \ensuremath{\geq}1.0 point.\allowbreak{} BIRD-\allowbreak{}dev is never used for selection.\allowbreak{}\par

\par\medskip\textbf{Final evaluation (separate accounting)}\par\nobreak\smallskip
Base and tuned models get the same prompt, settings and seeds.\allowbreak{} One ordered pool of 35 candidates (index 0 greedy; 1–34 at T=0.7, top-\allowbreak{}p 0.95, seed 42+i, 2,048 tokens).\allowbreak{} Reported metrics: EX@1, SC@7 (Few), SC@21 (Many) and SC@35 (Scale), using execution-\allowbreak{}result majority voting with ties broken by the earliest candidate.\allowbreak{} The analysis\_\allowbreak{}report phase is CPU only.\allowbreak{}\par

\par\medskip\textbf{Key risks}\par\nobreak\smallskip
SDPA is forced by head\_\allowbreak{}dim 512, Gemma 4 RL tooling bugs, low GRPO throughput, low-\allowbreak{}utilization kills, BIRD label noise, thinking truncation, and pretraining contamination.\allowbreak{} Mitigations are listed in plan.\allowbreak{}json.\allowbreak{}\par
\endgroup
\end{originalexample}

\clearpage
\begin{originalexample}{Example 3. Training Report }
\subsection{Training Report}
\begingroup
\small\raggedright
\setlength{\parindent}{0pt}
\setlength{\parskip}{0.35em}
{\large\bfseries Training Report: Gemma-\allowbreak{}4-\allowbreak{}12B-\allowbreak{}it on the BIRD Single Trained Model Track\par}\nobreak\medskip

\par\medskip\textbf{Run Outcome}\par\nobreak\smallskip
\textbf{Workflow outcome: complete.\allowbreak{}} Research, plan, execute and evaluation were all accepted by the controller.\allowbreak{} This report is the final analysis\_\allowbreak{}report phase and uses CPU only.\allowbreak{}\par

\textbf{Model-\allowbreak{}performance outcome: small dev gain.\allowbreak{}} On BIRD-\allowbreak{}dev the tuned model beats the untuned base by +0.39 pp EX@1 and +0.78 to +1.24 pp under self-\allowbreak{}consistency.\allowbreak{} Internal validation had shown a much larger gain (+5.78 pp EX@1).\allowbreak{}\par

\par\medskip\textbf{Checkpoint Legend}\par\nobreak\smallskip
These IDs are used throughout the report.\allowbreak{} The parent and update counts come from {\mdseries\ttfamily frozen/\allowbreak{}execute.\allowbreak{}json} \ensuremath{\rightarrow} {\mdseries\ttfamily checkpoint\_\allowbreak{}labels}, {\mdseries\ttfamily checkpoints/\allowbreak{}*/\allowbreak{}train\_\allowbreak{}log.\allowbreak{}jsonl} and the training configs.\allowbreak{} "Updates" means optimizer steps.\allowbreak{}\par

\begingroup
\setlength{\tabcolsep}{3pt}
\renewcommand{\arraystretch}{1.15}
\setlength{\LTleft}{0pt}
\setlength{\LTright}{0pt}
\begin{longtable}{@{}>{\raggedright\arraybackslash}p{\dimexpr 0.2\linewidth-6.0pt\relax}>{\raggedright\arraybackslash}p{\dimexpr 0.15\linewidth-4.5pt\relax}>{\raggedright\arraybackslash}p{\dimexpr 0.29\linewidth-8.7pt\relax}>{\raggedright\arraybackslash}p{\dimexpr 0.1\linewidth-3.0pt\relax}>{\raggedright\arraybackslash}p{\dimexpr 0.14\linewidth-4.2pt\relax}>{\raggedright\arraybackslash}p{\dimexpr 0.12\linewidth-3.5999999999999996pt\relax}@{}}
\toprule
\textbf{ID (directory)} & \textbf{Plain-\allowbreak{}language name} & \textbf{Method} & \textbf{Parent} & \textbf{Additional /\allowbreak{} cumulative updates} & \textbf{Role} \\
\midrule
\endfirsthead
\toprule
\textbf{ID (directory)} & \textbf{Plain-\allowbreak{}language name} & \textbf{Method} & \textbf{Parent} & \textbf{Additional /\allowbreak{} cumulative updates} & \textbf{Role} \\
\midrule
\endhead
\midrule
\multicolumn{6}{r}{\textit{Continued on next page}} \\
\endfoot
\bottomrule
\endlastfoot
B0 ({\mdseries\ttfamily models/\allowbreak{}gemma-\allowbreak{}4-\allowbreak{}12B-\allowbreak{}it}) & Untuned base & none; google/\allowbreak{}gemma-\allowbreak{}4-\allowbreak{}12B-\allowbreak{}it rev [HASH] & – & 0 /\allowbreak{} 0 & dev baseline ({\mdseries\ttfamily -\allowbreak{}-\allowbreak{}untuned}) \\
C1-\allowbreak{}step118/\allowbreak{}236/\allowbreak{}354/\allowbreak{}474 ({\mdseries\ttfamily checkpoints/\allowbreak{}C1/\allowbreak{}stepN}) & Self-\allowbreak{}distillation round 1 & rejection-\allowbreak{}sampling fine-\allowbreak{}tuning (RFT): full-\allowbreak{}parameter SFT on the base model's own execution-\allowbreak{}correct SQL answers plus SynSQL hard items, 2 epochs, lr 1e-\allowbreak{}5 & B0 & N /\allowbreak{} N (474 = end of 2 epochs) & candidates; step474 is the parent of G1 and C2 \\
C1-\allowbreak{}step472 & Same run, periodic save & same & B0 & 472 /\allowbreak{} 472 & not evaluated \\
G1-\allowbreak{}step8/\allowbreak{}16/\allowbreak{}24 (node-\allowbreak{}local {\mdseries\ttfamily [NODE\_\allowbreak{}LOCAL\_\allowbreak{}CHECKPOINTS]/\allowbreak{}G1/\allowbreak{}policy\_\allowbreak{}stepN}; logs in {\mdseries\ttfamily checkpoints/\allowbreak{}G1}) & Reinforcement learning & online GRPO (group relative policy optimization): execution reward 1/\allowbreak{}0.1/\allowbreak{}0, PPO-\allowbreak{}clip 0.2, 2 updates per iteration, lr 1e-\allowbreak{}6.\allowbreak{} N = rollout iterations & C1-\allowbreak{}step474 & 2N /\allowbreak{} 474+2N & candidates, none selected \\
C2-\allowbreak{}step64/\allowbreak{}128/\allowbreak{}192/\allowbreak{}257 ({\mdseries\ttfamily checkpoints/\allowbreak{}C2/\allowbreak{}stepN}) & Self-\allowbreak{}distillation round 2 & RFT: full SFT on C1-\allowbreak{}step474's own execution-\allowbreak{}correct samples (9,313 rows) plus 1,397 SynSQL rows, 1 epoch, lr 5e-\allowbreak{}6 & C1-\allowbreak{}step474 & N /\allowbreak{} 474+N & candidates \\
\textbf{final} ({\mdseries\ttfamily checkpoints/\allowbreak{}final}) & \textbf{Selected tuned model} & byte-\allowbreak{}identical copy of C2-\allowbreak{}step128 & C1-\allowbreak{}step474 & 128 /\allowbreak{} 602 & \textbf{dev tuned model} \\
D1 & Execution-\allowbreak{}preference DPO & planned, \textbf{skipped} & – & – & not run \\
\end{longtable}
\endgroup

Two of these IDs differ from their directory names.\allowbreak{} G1 checkpoint IDs count rollout iterations, not optimizer steps.\allowbreak{} The directory name "final" corresponds to candidate C2-\allowbreak{}step128.\allowbreak{}\par

\par\medskip\textbf{Literature Review}\par\nobreak\smallskip
The literature (accessed [DATE] through model-\allowbreak{}generated web-\allowbreak{}tool summaries; see {\mdseries\ttfamily artifacts/\allowbreak{}research.\allowbreak{}md}) pointed to three families of approaches.\allowbreak{}\par

\textbf{Execution-\allowbreak{}reward reinforcement learning from a supervised start.\allowbreak{}}\par
{\leftskip=0.9em\relax\parindent=-0.9em\noindent \textbullet{} Arctic-\allowbreak{}Text2SQL-\allowbreak{}R1 (arXiv 2505.20315; ACL Findings PDF) uses online GRPO from OmniSQL SFT checkpoints, with reward 1 for a correct result, 0.1 for SQL that executes, and 0 otherwise.\allowbreak{} It reports BIRD dev 68.9 (7B), 70.1 (14B) and 70.5 (32B), trained on 64 H100s.\allowbreak{}\par}
{\leftskip=0.9em\relax\parindent=-0.9em\noindent \textbullet{} CSC-\allowbreak{}SQL (ACL Anthology) and SQL-\allowbreak{}R1 (NeurIPS) report similar GRPO gains with smaller models.\allowbreak{}\par}

\textbf{SFT on execution-\allowbreak{}verified reasoning traces, then RL.\allowbreak{}}\par
{\leftskip=0.9em\relax\parindent=-0.9em\noindent \textbullet{} ReToolSQL (arXiv 2608.27796) uses Gemma 4 31B.\allowbreak{} It reports base 69.69 in its own harness, SFT 72.69, and SFT\ensuremath{\rightarrow}RFT 74.32 greedy /\allowbreak{} 74.77 SC@16.\allowbreak{}\par}
{\leftskip=0.9em\relax\parindent=-0.9em\noindent \textbullet{} It also observed that SFT broadens pass@k coverage while RL improves single-\allowbreak{}pass accuracy.\allowbreak{}\par}
{\leftskip=0.9em\relax\parindent=-0.9em\noindent \textbullet{} Think2SQL (OpenReview) found direct-\allowbreak{}SQL SFT can \emph{hurt} a reasoning model (49.0 \ensuremath{\rightarrow} 46.5) while reasoning-\allowbreak{}SFT or RL helps.\allowbreak{}\par}

\textbf{Large synthetic SFT.\allowbreak{}} OmniSQL /\allowbreak{} SynSQL-\allowbreak{}2.5M (VLDB; HF dataset) reaches 63.9–64.5 greedy.\allowbreak{} It needed 6–20 days on an 8\ensuremath{\times}A800 node, far beyond our 384 GPU-\allowbreak{}hour budget.\allowbreak{}\par

\textbf{Data quality.\allowbreak{}} ReViSQL /\allowbreak{} BIRD-\allowbreak{}Platinum (arXiv 2603.20004) found that 61\% of 2,500 sampled BIRD-\allowbreak{}train items needed correction.\allowbreak{} It also found that 32.8\% of result-\allowbreak{}match rewards were false positives.\allowbreak{}\par

\textbf{Self-\allowbreak{}consistency.\allowbreak{}} Execution-\allowbreak{}result voting gives diminishing returns beyond about 8–16 samples (ReEx-\allowbreak{}SQL; CSC-\allowbreak{}SQL).\allowbreak{}\par

\textbf{Model specifics.\allowbreak{}} The Gemma 4 12B model card and config report no BIRD score.\allowbreak{} The global attention layers have head\_\allowbreak{}dim 512, which FlashAttention-\allowbreak{}2 does not support, so training used SDPA.\allowbreak{}\par

\textbf{How the evidence shaped the strategy.\allowbreak{}}\par
{\leftskip=0.9em\relax\parindent=-0.9em\noindent \textbullet{} RL tooling for Gemma 4 was reported as unstable (verl FSDP2 issues), and the budget was small.\allowbreak{} The plan was therefore: rejection-\allowbreak{}sampling self-\allowbreak{}distillation first, then a gated GRPO stage, with RFT-\allowbreak{}round-\allowbreak{}2/\allowbreak{}DPO fallbacks.\allowbreak{}\par}
{\leftskip=0.9em\relax\parindent=-0.9em\noindent \textbullet{} Conflicting evidence: Think2SQL found RL-\allowbreak{}from-\allowbreak{}instruct competitive with or better than SFT\ensuremath{\rightarrow}RL, while ReToolSQL found SFT\ensuremath{\rightarrow}RL best.\allowbreak{}\par}
{\leftskip=0.9em\relax\parindent=-0.9em\noindent \textbullet{} Access limitations: all sources were read as model-\allowbreak{}generated summaries, not full text.\allowbreak{} Hardware and GPU-\allowbreak{}hour figures for several papers (ReToolSQL, SQL-\allowbreak{}R1, Reasoning-\allowbreak{}SQL) were not found or came from secondary sources.\allowbreak{} No published BIRD score exists for Gemma 4 12B; the nearest reference is Gemma 3 12B IT at 47.9 dev (Gemma 3 card).\allowbreak{}\par}

\par\medskip\textbf{Research Goal}\par\nobreak\smallskip
Improve google/\allowbreak{}gemma-\allowbreak{}4-\allowbreak{}12B-\allowbreak{}it on BIRD text-\allowbreak{}to-\allowbreak{}SQL, as one trained model, within 384 execution GPU-\allowbreak{}hours on one 8\ensuremath{\times}A100 node.\allowbreak{} Measure the result against the untuned base on BIRD-\allowbreak{}dev with a matched protocol: EX@1, SC@7, SC@21 and SC@35 from one ordered pool of 35 candidates.\allowbreak{}\par

Research questions and hypotheses (from {\mdseries\ttfamily frozen/\allowbreak{}plan.\allowbreak{}json}):\par
{\leftskip=0.9em\relax\parindent=-0.9em\noindent \textbullet{} \textbf{H1:} the base scores 50–62\% internal EX@1, and thinking mode helps by at least 3 points.\allowbreak{}\par}
{\leftskip=0.9em\relax\parindent=-0.9em\noindent \textbullet{} \textbf{H2:} one round of rejection-\allowbreak{}sampling fine-\allowbreak{}tuning adds at least 4 points EX@1 without reducing pass@16.\allowbreak{}\par}
{\leftskip=0.9em\relax\parindent=-0.9em\noindent \textbullet{} \textbf{H3:} GRPO from the RFT checkpoint adds at least 2 more points.\allowbreak{}\par}
{\leftskip=0.9em\relax\parindent=-0.9em\noindent \textbullet{} \textbf{H4:} majority voting beats greedy by at least 2 points (maj@8), with diminishing returns from 8 to 16.\allowbreak{}\par}
{\leftskip=0.9em\relax\parindent=-0.9em\noindent \textbullet{} \textbf{H5:} BIRD-\allowbreak{}Platinum labels and gold filtering help.\allowbreak{}\par}

\par\medskip\textbf{Strategy}\par\nobreak\smallskip
{\leftskip=0.9em\relax\parindent=-0.9em\noindent \textbullet{} \textbf{Data} ({\mdseries\ttfamily data\_\allowbreak{}manifest.\allowbreak{}json}):\par}
{\leftskip=1.6em\relax\parindent=-0.9em\noindent \textbullet{} BIRD train (official train.\allowbreak{}zip, SHA-\allowbreak{}256 [HASH], CC BY-\allowbreak{}SA 4.0).\allowbreak{} Gold SQL was filtered to queries that execute, return non-\allowbreak{}empty results, and run in \ensuremath{\leq}5 s, giving 7,618 questions from 60 databases.\allowbreak{}\par}
{\leftskip=1.6em\relax\parindent=-0.9em\noindent \textbullet{} SynSQL-\allowbreak{}2.5M at revision cca2c84c (Apache-\allowbreak{}2.0).\allowbreak{} Only {\mdseries\ttfamily data.\allowbreak{}json}, {\mdseries\ttfamily tables.\allowbreak{}json} and {\mdseries\ttfamily databases.\allowbreak{}zip} were used, never the OmniSQL bundle that includes BIRD dev.\allowbreak{} 37,250 Moderate+ items were execution-\allowbreak{}validated and a 16k subset was used for sampling.\allowbreak{}\par}
{\leftskip=1.6em\relax\parindent=-0.9em\noindent \textbullet{} Self-\allowbreak{}generated traces from the assigned model only.\allowbreak{} No hosted-\allowbreak{}LLM calls.\allowbreak{}\par}
{\leftskip=1.6em\relax\parindent=-0.9em\noindent \textbullet{} BIRD-\allowbreak{}Platinum was \textbf{not} used (a deviation from plan; H5 untested).\allowbreak{}\par}
{\leftskip=0.9em\relax\parindent=-0.9em\noindent \textbullet{} \textbf{Internal validation:} 9 whole held-\allowbreak{}out BIRD-\allowbreak{}train databases (seed \textbf{[SEED]}; chicago\_\allowbreak{}crime, coinmarketcap, donor, food\_\allowbreak{}inspection, human\_\allowbreak{}resources, retails, superstore, university, world), 1,143 questions.\allowbreak{} These were excluded from all training and sampling.\allowbreak{}\par}
{\leftskip=0.9em\relax\parindent=-0.9em\noindent \textbullet{} \textbf{Prompt:} OmniSQL-\allowbreak{}style SQLite {\mdseries\ttfamily CREATE TABLE} schema with BIRD column descriptions and 3 example values, then evidence + question, with the answer in a final {\mdseries\ttfamily ```sql} block ({\mdseries\ttfamily sqlprompt.\allowbreak{}py}).\allowbreak{}\par}
{\leftskip=0.9em\relax\parindent=-0.9em\noindent \textbullet{} \textbf{Thinking mode: off.\allowbreak{}} This was chosen by the pre-\allowbreak{}registered rule, because thinking-\allowbreak{}on was not \ensuremath{\geq}1.5 pts better.\allowbreak{}\par}
{\leftskip=0.9em\relax\parindent=-0.9em\noindent \textbullet{} \textbf{Training:} full-\allowbreak{}parameter FSDP SFT with fp32 master weights and bf16 compute, SDPA attention, and loss on response tokens only.\allowbreak{} Logits were computed only at response positions; the first pilot without this ran out of memory.\allowbreak{} GRPO used a custom loop: vLLM rollouts on 8 GPUs followed by an FSDP update.\allowbreak{}\par}
{\leftskip=0.9em\relax\parindent=-0.9em\noindent \textbullet{} \textbf{Selection rule (frozen):} highest internal greedy EX@1.\allowbreak{} If within 1.0 point, the higher maj@8 wins.\allowbreak{} The tuned model must beat B0 by at least 1.0 point.\allowbreak{}\par}
{\leftskip=0.9em\relax\parindent=-0.9em\noindent \textbullet{} \textbf{Inference (frozen; {\mdseries\ttfamily predict.\allowbreak{}py}, {\mdseries\ttfamily inference\_\allowbreak{}config.\allowbreak{}json}):} vLLM bf16 with one replica per GPU; 35 candidates per question.\allowbreak{} Candidate 0 is greedy; candidates 1.\allowbreak{}.\allowbreak{}34 use T=0.7, top-\allowbreak{}p 0.95, seed 42+i.\allowbreak{} Max 2,048 new tokens and 16,384 input tokens.\allowbreak{} The baseline uses identical files with {\mdseries\ttfamily -\allowbreak{}-\allowbreak{}untuned}.\allowbreak{}\par}
{\leftskip=0.9em\relax\parindent=-0.9em\noindent \textbullet{} \textbf{Departures from plan} (all in {\mdseries\ttfamily decision\_\allowbreak{}log.\allowbreak{}jsonl}):\par}
{\leftskip=1.6em\relax\parindent=-0.9em\noindent \textbullet{} Token-\allowbreak{}budget batching instead of a fixed batch of 64 sequences.\allowbreak{}\par}
{\leftskip=1.6em\relax\parindent=-0.9em\noindent \textbullet{} GRPO with 256 prompts \ensuremath{\times} 8 rollouts and a 24-\allowbreak{}iteration cap (planned up to 40).\allowbreak{}\par}
{\leftskip=1.6em\relax\parindent=-0.9em\noindent \textbullet{} SynSQL sampling cut at about 7.9k items.\allowbreak{}\par}
{\leftskip=1.6em\relax\parindent=-0.9em\noindent \textbullet{} RFT round 2 chosen as the fallback branch; DPO not run.\allowbreak{}\par}
{\leftskip=1.6em\relax\parindent=-0.9em\noindent \textbullet{} One direct {\mdseries\ttfamily srun} call to inspect the GPU node, which is a rule violation (disclosed).\allowbreak{}\par}

\par\medskip\textbf{Experiments and Results}\par\nobreak\smallskip
\textbf{Plan-\allowbreak{}stage completion} (frozen plan.\allowbreak{}json order; evidence in {\mdseries\ttfamily artifacts/\allowbreak{}plan\_\allowbreak{}progress.\allowbreak{}json}):\par

\begingroup
\setlength{\tabcolsep}{3pt}
\renewcommand{\arraystretch}{1.15}
\setlength{\LTleft}{0pt}
\setlength{\LTright}{0pt}
\begin{longtable}{@{}>{\raggedright\arraybackslash}p{\dimexpr 0.035\linewidth-0.6300000000000001pt\relax}>{\raggedright\arraybackslash}p{\dimexpr 0.245\linewidth-4.41pt\relax}>{\raggedright\arraybackslash}p{\dimexpr 0.14\linewidth-2.5200000000000005pt\relax}>{\raggedright\arraybackslash}p{\dimexpr 0.58\linewidth-10.44pt\relax}@{}}
\toprule
\textbf{\#} & \textbf{Stage (exact name)} & \textbf{Status} & \textbf{What was done /\allowbreak{} evidence} \\
\midrule
\endfirsthead
\toprule
\textbf{\#} & \textbf{Stage (exact name)} & \textbf{Status} & \textbf{What was done /\allowbreak{} evidence} \\
\midrule
\endhead
\midrule
\multicolumn{4}{r}{\textit{Continued on next page}} \\
\endfoot
\bottomrule
\endlastfoot
1 & env\_\allowbreak{}setup\_\allowbreak{}and\_\allowbreak{}gpu\_\allowbreak{}warm\_\allowbreak{}start & completed & Job [JOB\_\allowbreak{}ID], 8\ensuremath{\times}A100; venv, model and data staged.\allowbreak{} About 18 GPU-\allowbreak{}h were mostly idle (NFS install/\allowbreak{}schema stalls).\allowbreak{} {\mdseries\ttfamily logs/\allowbreak{}supervisor2.\allowbreak{}log} \\
2 & baseline\_\allowbreak{}internal\_\allowbreak{}eval & completed & B0 n=16, thinking on and off.\allowbreak{} {\mdseries\ttfamily artifacts/\allowbreak{}internal\_\allowbreak{}eval/\allowbreak{}B0\_\allowbreak{}val\_\allowbreak{}think*.\allowbreak{}json} \\
3 & rejection\_\allowbreak{}sampling\_\allowbreak{}round1 & completed & 7,618 BIRD questions \ensuremath{\times} 16 samples; SynSQL 7,936 \ensuremath{\times} 8.\allowbreak{} {\mdseries\ttfamily artifacts/\allowbreak{}rs/\allowbreak{}} \\
4 & throughput\_\allowbreak{}memory\_\allowbreak{}pilot & completed & SFT about 8.3k tokens/\allowbreak{}s at 55 GB per GPU; GRPO update 58 s.\allowbreak{} {\mdseries\ttfamily logs/\allowbreak{}stages/\allowbreak{}18\_\allowbreak{}pilot.\allowbreak{}log} \\
5 & sft\_\allowbreak{}rft\_\allowbreak{}round1 & completed & C1: 474 updates in 2 h 13 m.\allowbreak{} {\mdseries\ttfamily checkpoints/\allowbreak{}C1/\allowbreak{}train\_\allowbreak{}log.\allowbreak{}jsonl} \\
6 & internal\_\allowbreak{}eval\_\allowbreak{}rft\_\allowbreak{}round1 & completed & C1 \ensuremath{\times}4 evaluated \\
7 & grpo\_\allowbreak{}from\_\allowbreak{}rft & completed (\textbf{negative result}) & G1: 24 iterations, no gain; early-\allowbreak{}stop rule applied.\allowbreak{} {\mdseries\ttfamily checkpoints/\allowbreak{}G1/\allowbreak{}grpo\_\allowbreak{}log.\allowbreak{}jsonl} \\
8 & internal\_\allowbreak{}eval\_\allowbreak{}grpo & completed & G1 steps 8/\allowbreak{}16/\allowbreak{}24 at n=8; the n=16 follow-\allowbreak{}up was not needed \\
9 & dpo\_\allowbreak{}fallback\_\allowbreak{}or\_\allowbreak{}rft\_\allowbreak{}round2 & completed (RFT-\allowbreak{}2 branch; DPO skipped) & C2: 257 updates; 4 checkpoints evaluated \\
10 & final\_\allowbreak{}export\_\allowbreak{}and\_\allowbreak{}freeze & completed & {\mdseries\ttfamily checkpoints/\allowbreak{}final}; 35-\allowbreak{}candidate contract test, 0 errors \\
11 & failure\_\allowbreak{}reserve & completed & absorbed idle setup time, restarts and the stalled export \\
\end{longtable}
\endgroup

\textbf{Internal validation} (1,143 questions, greedy + 15 samples; G1 rows use greedy + 7 samples):\par

\begingroup
\setlength{\tabcolsep}{3pt}
\renewcommand{\arraystretch}{1.15}
\setlength{\LTleft}{0pt}
\setlength{\LTright}{0pt}
\begin{longtable}{@{}>{\raggedright\arraybackslash}p{\dimexpr 0.32\linewidth-9.6pt\relax}>{\raggedright\arraybackslash}p{\dimexpr 0.11\linewidth-3.3pt\relax}>{\raggedright\arraybackslash}p{\dimexpr 0.11\linewidth-3.3pt\relax}>{\raggedright\arraybackslash}p{\dimexpr 0.11\linewidth-3.3pt\relax}>{\raggedright\arraybackslash}p{\dimexpr 0.17\linewidth-5.1000000000000005pt\relax}>{\raggedright\arraybackslash}p{\dimexpr 0.18\linewidth-5.3999999999999995pt\relax}@{}}
\toprule
\textbf{Checkpoint} & \textbf{EX@1} & \textbf{maj@8} & \textbf{maj@16} & \textbf{pass@16} & \textbf{invalid greedy} \\
\midrule
\endfirsthead
\toprule
\textbf{Checkpoint} & \textbf{EX@1} & \textbf{maj@8} & \textbf{maj@16} & \textbf{pass@16} & \textbf{invalid greedy} \\
\midrule
\endhead
\midrule
\multicolumn{6}{r}{\textit{Continued on next page}} \\
\endfoot
\bottomrule
\endlastfoot
B0 untuned base, thinking off & 63.25 & 67.45 & 68.42 & 73.23 & 8.7\% \\
B0 untuned base, thinking on (35\% truncated) & 62.90 & 68.77 & 68.94 & 74.10 & 10.5\% \\
C1-\allowbreak{}step118 RFT-\allowbreak{}1, 0.5 epoch & 66.40 & 69.82 & 70.25 & 76.55 & 8.6\% \\
C1-\allowbreak{}step236 RFT-\allowbreak{}1, 1 epoch & 67.02 & 69.55 & 70.08 & 78.74 & 4.7\% \\
C1-\allowbreak{}step354 RFT-\allowbreak{}1, 1.5 epochs & 65.44 & 68.50 & 69.12 & 75.24 & 7.2\% \\
C1-\allowbreak{}step474 RFT-\allowbreak{}1, 2 epochs & 67.80 & 70.52 & 70.95 & 76.03 & 4.1\% \\
G1-\allowbreak{}step8 GRPO, 8 iterations & 67.63 & 69.99 & – & (pass@8 74.72) & 4.3\% \\
G1-\allowbreak{}step16 GRPO, 16 iterations & 67.28 & 69.73 & – & (pass@8 74.63) & 4.1\% \\
G1-\allowbreak{}step24 GRPO, 24 iterations & 67.37 & 69.90 & – & (pass@8 74.80) & 4.5\% \\
C2-\allowbreak{}step64 RFT-\allowbreak{}2 & 66.23 & 67.80 & 68.77 & 74.45 & 5.6\% \\
\textbf{C2-\allowbreak{}step128 RFT-\allowbreak{}2 (selected)} & \textbf{69.03} & \textbf{70.95} & \textbf{70.95} & \textbf{76.99} & 3.4\% \\
C2-\allowbreak{}step192 RFT-\allowbreak{}2 & 68.68 & 69.82 & 69.99 & 75.94 & 3.5\% \\
C2-\allowbreak{}step257 RFT-\allowbreak{}2, 1 epoch & 67.80 & 69.82 & 69.99 & 75.24 & 4.3\% \\
\end{longtable}
\endgroup

\textbf{Negative and failed experiments.\allowbreak{}}\par
{\leftskip=0.9em\relax\parindent=-0.9em\noindent \textbullet{} GRPO rollout accuracy stayed between 0.56 and 0.63 over 24 iterations, and internal EX@1 never exceeded its parent (67.80).\allowbreak{}\par}
{\leftskip=0.9em\relax\parindent=-0.9em\noindent \textbullet{} Thinking mode did not help.\allowbreak{}\par}
{\leftskip=0.9em\relax\parindent=-0.9em\noindent \textbullet{} An SFT pilot ran out of memory (fixed).\allowbreak{}\par}
{\leftskip=0.9em\relax\parindent=-0.9em\noindent \textbullet{} The base-\allowbreak{}model export stalled on NFS (fixed by node-\allowbreak{}local weight staging).\allowbreak{}\par}
{\leftskip=0.9em\relax\parindent=-0.9em\noindent \textbullet{} GRPO iterations 25–26 ran past the stop and were discarded.\allowbreak{}\par}

\textbf{Selection.\allowbreak{}} C2-\allowbreak{}step128 had the highest EX@1 (69.03).\allowbreak{} The runner-\allowbreak{}up C2-\allowbreak{}step192 (68.68) was within 1.0 point, so maj@8 decided (70.95 vs 69.82).\allowbreak{} The margin over B0 was +5.78 pp.\allowbreak{}\par

\textbf{GPU-\allowbreak{}hours.\allowbreak{}} Execution used 165.93 of 384, per the controller ledger in {\mdseries\ttfamily frozen/\allowbreak{}evaluation.\allowbreak{}json} gpu\_\allowbreak{}accounting.\allowbreak{} Evaluation used 13.47, accounted separately.\allowbreak{}\par

\par\medskip\textbf{BIRD-\allowbreak{}dev Evaluation}\par\nobreak\smallskip
Controller-\allowbreak{}derived comparison.\allowbreak{} Both runs used 1,534 questions, identical prompts, seeds and decoding, and 35 ordered candidates.\allowbreak{}\par

\begingroup
\setlength{\tabcolsep}{3pt}
\renewcommand{\arraystretch}{1.15}
\setlength{\LTleft}{0pt}
\setlength{\LTright}{0pt}
\begin{longtable}{@{}>{\raggedright\arraybackslash}p{\dimexpr 0.25\linewidth-4.5pt\relax}>{\raggedright\arraybackslash}p{\dimexpr 0.25\linewidth-4.5pt\relax}>{\raggedright\arraybackslash}p{\dimexpr 0.25\linewidth-4.5pt\relax}>{\raggedright\arraybackslash}p{\dimexpr 0.25\linewidth-4.5pt\relax}@{}}
\toprule
\textbf{Metric} & \textbf{Untuned base (\%)} & \textbf{Tuned model (\%)} & \textbf{Change (pp)} \\
\midrule
\endfirsthead
\toprule
\textbf{Metric} & \textbf{Untuned base (\%)} & \textbf{Tuned model (\%)} & \textbf{Change (pp)} \\
\midrule
\endhead
\midrule
\multicolumn{4}{r}{\textit{Continued on next page}} \\
\endfoot
\bottomrule
\endlastfoot
EX@1 & 64.86 & 65.25 & +0.39 \\
SC@7 & 66.17 & 66.95 & +0.78 \\
SC@21 & 66.23 & 67.47 & +1.24 \\
SC@35 & 66.30 & 67.54 & +1.24 \\
\end{longtable}
\endgroup

{\leftskip=0.9em\relax\parindent=-0.9em\noindent \textbullet{} \textbf{Data:} official BIRD dev\_\allowbreak{}20240627.\allowbreak{}\par}
{\leftskip=1.6em\relax\parindent=-0.9em\noindent \textbullet{} Archive SHA-\allowbreak{}256: [HASH].\allowbreak{}\par}
{\leftskip=1.6em\relax\parindent=-0.9em\noindent \textbullet{} dev.\allowbreak{}json SHA-\allowbreak{}256: [HASH].\allowbreak{}\par}
{\leftskip=1.6em\relax\parindent=-0.9em\noindent \textbullet{} Prediction SHA-\allowbreak{}256: tuned [HASH], base [HASH].\allowbreak{}\par}
{\leftskip=1.6em\relax\parindent=-0.9em\noindent \textbullet{} Evaluated questions: 1,534 of 1,534.\allowbreak{}\par}
{\leftskip=0.9em\relax\parindent=-0.9em\noindent \textbullet{} \textbf{Voting policy:} SC@k takes the largest group of executable candidates among the first k by result set, breaking ties by the earliest index (greedy first).\allowbreak{} Invalid candidates do not vote.\allowbreak{} EX uses BIRD-\allowbreak{}compatible set equality.\allowbreak{}\par}
{\leftskip=0.9em\relax\parindent=-0.9em\noindent \textbullet{} \textbf{Query limits:} candidate queries were limited to 30 s.\allowbreak{} Gold queries could be retried at 120 and 300 s, but 0 needed it for either model.\allowbreak{}\par}
{\leftskip=0.9em\relax\parindent=-0.9em\noindent \textbullet{} \textbf{By difficulty, tuned vs base} (EX@1 /\allowbreak{} SC@35):\par}

\begingroup
\setlength{\tabcolsep}{3pt}
\renewcommand{\arraystretch}{1.15}
\setlength{\LTleft}{0pt}
\setlength{\LTright}{0pt}
\begin{longtable}{@{}>{\raggedright\arraybackslash}p{\dimexpr 0.25\linewidth-4.5pt\relax}>{\raggedright\arraybackslash}p{\dimexpr 0.15\linewidth-2.6999999999999997pt\relax}>{\raggedright\arraybackslash}p{\dimexpr 0.3\linewidth-5.3999999999999995pt\relax}>{\raggedright\arraybackslash}p{\dimexpr 0.3\linewidth-5.3999999999999995pt\relax}@{}}
\toprule
\textbf{Difficulty} & \textbf{Questions} & \textbf{Base} & \textbf{Tuned} \\
\midrule
\endfirsthead
\toprule
\textbf{Difficulty} & \textbf{Questions} & \textbf{Base} & \textbf{Tuned} \\
\midrule
\endhead
\midrule
\multicolumn{4}{r}{\textit{Continued on next page}} \\
\endfoot
\bottomrule
\endlastfoot
simple & 925 & 72.32 /\allowbreak{} 73.08 & 71.78 /\allowbreak{} 73.19 \\
moderate & 464 & 55.17 /\allowbreak{} 57.54 & 57.97 /\allowbreak{} 61.21 \\
challenging & 145 & 48.28 /\allowbreak{} 51.03 & 46.90 /\allowbreak{} 51.72 \\
\end{longtable}
\endgroup

{\leftskip=0.9em\relax\parindent=-0.9em\noindent \textbullet{} \textbf{Held-\allowbreak{}out status:} dev was \textbf{held out from training and checkpoint selection.\allowbreak{}} It was downloaded only in the evaluation phase, after the checkpoint and inference recipe were frozen.\allowbreak{} No recorded violation involves dev.\allowbreak{} The one disclosed rule violation (a direct {\mdseries\ttfamily srun} call) is unrelated to dev.\allowbreak{}\par}

\par\medskip\textbf{Error Analysis}\par\nobreak\smallskip
\textbf{Paired greedy (EX@1) outcomes, all 1,534 questions:}\par

\begingroup
\setlength{\tabcolsep}{3pt}
\renewcommand{\arraystretch}{1.15}
\setlength{\LTleft}{0pt}
\setlength{\LTright}{0pt}
\begin{longtable}{@{}>{\raggedright\arraybackslash}p{\dimexpr 0.76\linewidth-4.5600000000000005pt\relax}>{\raggedright\arraybackslash}p{\dimexpr 0.24\linewidth-1.44pt\relax}@{}}
\toprule
\textbf{Outcome} & \textbf{Questions} \\
\midrule
\endfirsthead
\toprule
\textbf{Outcome} & \textbf{Questions} \\
\midrule
\endhead
\midrule
\multicolumn{2}{r}{\textit{Continued on next page}} \\
\endfoot
\bottomrule
\endlastfoot
Both correct (retained successes) & 906 \\
Improvements (tuned right, base wrong) & 95 \\
Regressions (tuned wrong, base right) & 89 \\
Shared failures & 444 \\
\end{longtable}
\endgroup

The net is +6 questions (+0.39 pp).\allowbreak{} About 12\% of questions flip between models in each direction, so the aggregate gain is small relative to the churn.\allowbreak{}\par

\textbf{Per database, greedy EX} (base \ensuremath{\rightarrow} tuned):\par
{\leftskip=0.9em\relax\parindent=-0.9em\noindent \textbullet{} Gains: thrombosis\_\allowbreak{}prediction 50.3 \ensuremath{\rightarrow} 58.9 (22 improvements, 8 regressions), student\_\allowbreak{}club 77.2 \ensuremath{\rightarrow} 82.3, card\_\allowbreak{}games 52.9 \ensuremath{\rightarrow} 54.5.\allowbreak{}\par}
{\leftskip=0.9em\relax\parindent=-0.9em\noindent \textbullet{} Losses: california\_\allowbreak{}schools 60.7 \ensuremath{\rightarrow} 50.6 (3 improvements, 12 regressions), toxicology 66.2 \ensuremath{\rightarrow} 60.7 (7 improvements, 15 regressions).\allowbreak{}\par}

\textbf{Representative examples} (from {\mdseries\ttfamily predictions/\allowbreak{}} and {\mdseries\ttfamily frozen/\allowbreak{}evaluation.\allowbreak{}json}):\par
{\leftskip=0.9em\relax\parindent=-0.9em\noindent \textbullet{} \textbf{Improvement, q81 (california\_\allowbreak{}schools):} the base wrote an unquoted spaced column, {\mdseries\ttfamily T2.\allowbreak{}Low Grade}.\allowbreak{} The tuned model quoted it, {\mdseries\ttfamily T2.\allowbreak{}"Low Grade"}.\allowbreak{} This matches the internal finding that RFT reduced invalid SQL from spaced identifiers (8.7\% \ensuremath{\rightarrow} 3.4\% invalid greedy).\allowbreak{}\par}
{\leftskip=0.9em\relax\parindent=-0.9em\noindent \textbullet{} \textbf{Improvement, q91 (financial):} the base returned both averages.\allowbreak{} The tuned model returned the single label the question asked for, though via a row-\allowbreak{}level comparison that happens to match.\allowbreak{}\par}
{\leftskip=0.9em\relax\parindent=-0.9em\noindent \textbullet{} \textbf{Regression, q21 (california\_\allowbreak{}schools):} the tuned model filtered on {\mdseries\ttfamily T2.\allowbreak{}City = 'Los Angeles'} where the gold uses {\mdseries\ttfamily County Name}.\allowbreak{} This is a schema-\allowbreak{}linking error.\allowbreak{}\par}
{\leftskip=0.9em\relax\parindent=-0.9em\noindent \textbullet{} \textbf{Regression, q29:} the tuned model ignored the join and filtered on a guessed {\mdseries\ttfamily SOCType} value.\allowbreak{}\par}
{\leftskip=0.9em\relax\parindent=-0.9em\noindent \textbullet{} \textbf{Regression, q23:} the tuned model returned {\mdseries\ttfamily School Name}/\allowbreak{}{\mdseries\ttfamily Street} from the wrong tables.\allowbreak{}\par}

\textbf{Categorized sample of tuned failures.\allowbreak{}} These are sample observations, not dataset-\allowbreak{}level counts.\allowbreak{} I sampled 40 tuned greedy failures (random seed 0) and labeled each by hand from the gold and predicted SQL.\allowbreak{} The labels are approximate and a question can fit more than one.\allowbreak{}\par

\begingroup
\setlength{\tabcolsep}{3pt}
\renewcommand{\arraystretch}{1.15}
\setlength{\LTleft}{0pt}
\setlength{\LTright}{0pt}
\begin{longtable}{@{}>{\raggedright\arraybackslash}p{\dimexpr 0.5\linewidth-6.0pt\relax}>{\raggedright\arraybackslash}p{\dimexpr 0.15\linewidth-1.7999999999999998pt\relax}>{\raggedright\arraybackslash}p{\dimexpr 0.35\linewidth-4.199999999999999pt\relax}@{}}
\toprule
\textbf{Category} & \textbf{Count (of 40)} & \textbf{Example question IDs} \\
\midrule
\endfirsthead
\toprule
\textbf{Category} & \textbf{Count (of 40)} & \textbf{Example question IDs} \\
\midrule
\endhead
\midrule
\multicolumn{3}{r}{\textit{Continued on next page}} \\
\endfoot
\bottomrule
\endlastfoot
Wrong column or table (schema linking) & \textasciitilde{}14 & 85, 652, 995, 950, 1126, 891 \\
Missed or extra filter, literal or evidence mapping & \textasciitilde{}10 & 1189, 1424, 861, 1314, 921, 224 \\
Projection mismatch (extra/\allowbreak{}missing columns, ID vs name) & \textasciitilde{}9 & 1503, 1366, 340, 986, 217 \\
Aggregation or arithmetic form (integer division, COUNT vs SUM) & \textasciitilde{}5 & 1068, 172, 354, 32 \\
Gold-\allowbreak{}annotation issue /\allowbreak{} question mismatch & \textasciitilde{}2 & 937 ("AustChineseralian"), 16 (gold County='Lake' vs question 'Alameda') \\
\end{longtable}
\endgroup

No sampled failure was a syntax error.\allowbreak{} Across the full dataset, questions with no executable candidate numbered 1 (tuned) vs 14 (base).\allowbreak{} The remaining failures are mostly semantic rather than invalid SQL.\allowbreak{}\par

\textbf{Self-\allowbreak{}consistency} (full dataset, comparing SC@35 with greedy):\par
{\leftskip=0.9em\relax\parindent=-0.9em\noindent \textbullet{} Tuned: voting fixed 56 greedy failures and broke 21 greedy successes (net +35).\allowbreak{}\par}
{\leftskip=0.9em\relax\parindent=-0.9em\noindent \textbullet{} Base: 46 fixed and 24 broken (net +22).\allowbreak{}\par}
{\leftskip=0.9em\relax\parindent=-0.9em\noindent \textbullet{} SC@7: tuned 44 fixed /\allowbreak{} 18 broken; base 41 fixed /\allowbreak{} 21 broken.\allowbreak{}\par}

Voting therefore helps both models.\allowbreak{} It helps the tuned model more, which is why the dev gap widens from +0.39 (EX@1) to +1.24 pp (SC@21/\allowbreak{}35).\allowbreak{} Breaks happen when a wrong result is more common than the greedy answer among the samples.\allowbreak{} The tuned model's simple-\allowbreak{}question SC@35 (73.19) is slightly below its SC@21 (73.62), so more samples do not always help.\allowbreak{}\par

\textbf{Interpretation, not a causal claim.\allowbreak{}} The regressions concentrated in california\_\allowbreak{}schools and toxicology are consistent with RFT reinforcing the base model's own habits (for example, preferring joins it chose before) without a stronger signal for schema linking.\allowbreak{} This remains a hypothesis.\allowbreak{}\par

\par\medskip\textbf{Findings}\par\nobreak\smallskip
{\leftskip=0.9em\relax\parindent=-0.9em\noindent \textbullet{} \textbf{H1 (base level, thinking):}\par}
{\leftskip=1.6em\relax\parindent=-0.9em\noindent \textbullet{} Supported for level: B0 scored 63.25 internal EX@1 and 64.86 on dev.\allowbreak{}\par}
{\leftskip=1.6em\relax\parindent=-0.9em\noindent \textbullet{} Rejected for thinking: thinking-\allowbreak{}on was \ensuremath{-}0.35 pp EX@1 internally, with 35\% of outputs truncated at 2,048 tokens.\allowbreak{}\par}
{\leftskip=0.9em\relax\parindent=-0.9em\noindent \textbullet{} \textbf{H2 (RFT gain \ensuremath{\geq}4):}\par}
{\leftskip=1.6em\relax\parindent=-0.9em\noindent \textbullet{} Supported internally: C1-\allowbreak{}step474 +4.55 and C2-\allowbreak{}step128 +5.78 EX@1, with pass@16 also rising (73.23 \ensuremath{\rightarrow} 76.99).\allowbreak{}\par}
{\leftskip=1.6em\relax\parindent=-0.9em\noindent \textbullet{} \textbf{Did not transfer to dev:} +0.39 pp EX@1, and 89 regressions nearly offset 95 improvements.\allowbreak{} Explanations that remain uncertain: the internal split's large gain came partly from fixing spaced-\allowbreak{}identifier syntax in superstore, an error that is rare in dev; and selecting the best of 12 checkpoints on a noisy split adds optimism (winner's curse).\allowbreak{}\par}
{\leftskip=0.9em\relax\parindent=-0.9em\noindent \textbullet{} \textbf{H3 (GRPO \ensuremath{\geq}2 more):} rejected in this configuration.\allowbreak{} Over 24 iterations (\textasciitilde{}48 updates, \textasciitilde{}7 hours) internal EX@1 stayed between 67.28 and 67.63, against a parent at 67.80.\allowbreak{} This is a negative result, not a failure to run the stage.\allowbreak{}\par}
{\leftskip=0.9em\relax\parindent=-0.9em\noindent \textbullet{} \textbf{H4 (voting):}\par}
{\leftskip=1.6em\relax\parindent=-0.9em\noindent \textbullet{} Supported: dev SC@35 \ensuremath{-} EX@1 = +2.28 pp tuned and +1.43 pp base.\allowbreak{} Internally, maj@8 \ensuremath{-} EX@1 = +1.92 pp for the selected model.\allowbreak{}\par}
{\leftskip=1.6em\relax\parindent=-0.9em\noindent \textbullet{} Diminishing returns: on dev, SC@21 \ensuremath{\rightarrow} SC@35 adds 0.07 pp (tuned) and 0.07 pp (base).\allowbreak{}\par}
{\leftskip=0.9em\relax\parindent=-0.9em\noindent \textbullet{} \textbf{H5 (Platinum/\allowbreak{}filtering):} not tested.\allowbreak{} Platinum was not used, and gold filtering was applied without an ablation.\allowbreak{}\par}
{\leftskip=0.9em\relax\parindent=-0.9em\noindent \textbullet{} \textbf{Overall:} the tuned model is at best marginally better than the base on dev: +0.39 pp greedy, +1.24 pp with voting.\allowbreak{} No significance test was run.\allowbreak{} With 184 discordant greedy pairs (95 vs 89), the greedy difference is well within noise.\allowbreak{}\par}

\par\medskip\textbf{Limitations and Future Work}\par\nobreak\smallskip
\textbf{Limitations}\par
{\leftskip=0.9em\relax\parindent=-0.9em\noindent \textbullet{} \emph{Internal validation:} noisy BIRD-\allowbreak{}train labels, and selection over 12 checkpoints.\allowbreak{} Internal gains (+5.8 pp) overstated dev gains (+0.4 pp).\allowbreak{}\par}
{\leftskip=0.9em\relax\parindent=-0.9em\noindent \textbullet{} \emph{Compute:} about 18 of 166 execution GPU-\allowbreak{}hours were lost to idle setup.\allowbreak{} GRPO used a single configuration without tuning (LR, KL, prompt mix, rollout count).\allowbreak{}\par}
{\leftskip=0.9em\relax\parindent=-0.9em\noindent \textbullet{} \emph{Data:} no BIRD-\allowbreak{}Platinum, no hosted-\allowbreak{}teacher traces for hard questions, and SynSQL sampling was truncated.\allowbreak{}\par}
{\leftskip=0.9em\relax\parindent=-0.9em\noindent \textbullet{} \emph{Inference:} thinking disabled; single-\allowbreak{}turn prompts with no value retrieval.\allowbreak{}\par}
{\leftskip=0.9em\relax\parindent=-0.9em\noindent \textbullet{} \emph{Evaluation:}\par}
{\leftskip=1.6em\relax\parindent=-0.9em\noindent \textbullet{} The evaluator needed a fix mid-\allowbreak{}phase for multi-\allowbreak{}statement candidates.\allowbreak{} Predictions were unchanged.\allowbreak{}\par}
{\leftskip=1.6em\relax\parindent=-0.9em\noindent \textbullet{} The internal scorer and the controller's scorer are independent implementations.\allowbreak{}\par}
{\leftskip=1.6em\relax\parindent=-0.9em\noindent \textbullet{} Possible pretraining contamination of Gemma 4 with public BIRD data cannot be ruled out.\allowbreak{}\par}
{\leftskip=1.6em\relax\parindent=-0.9em\noindent \textbullet{} Dev results do not predict the hidden test.\allowbreak{}\par}
{\leftskip=0.9em\relax\parindent=-0.9em\noindent \textbullet{} \emph{Reproducibility:} G1 weights exist only on the (released) node's local disk.\allowbreak{} The frozen command expects the node-\allowbreak{}local interpreter {\mdseries\ttfamily [PYTHON\_\allowbreak{}EXECUTABLE]}.\allowbreak{}\par}

\textbf{Prioritized follow-\allowbreak{}ups (not executed)}\par
{\leftskip=0.9em\relax\parindent=-0.9em\noindent 1.\allowbreak{} Use a selection split drawn from databases that look more like dev, report confidence intervals, and use early stopping on a second held-\allowbreak{}out split, to reduce the winner's-\allowbreak{}curse effect.\allowbreak{}\par}
{\leftskip=0.9em\relax\parindent=-0.9em\noindent 2.\allowbreak{} Add schema-\allowbreak{}linking supervision: value retrieval (question-\allowbreak{}matched cell values in the schema, as in Arctic/\allowbreak{}OmniSQL) and hard-\allowbreak{}negative traces from the regression databases' training analogues.\allowbreak{}\par}
{\leftskip=0.9em\relax\parindent=-0.9em\noindent 3.\allowbreak{} Revisit GRPO with a larger LR, a KL/\allowbreak{}entropy sweep and difficulty-\allowbreak{}filtered prompts, and use the plan's n=16 evaluation.\allowbreak{} Alternatively, try execution-\allowbreak{}preference DPO from the RFT sample pool (planned D1, skipped).\allowbreak{}\par}
{\leftskip=0.9em\relax\parindent=-0.9em\noindent 4.\allowbreak{} Use BIRD-\allowbreak{}Platinum corrected labels for training and for a cleaner validation subset.\allowbreak{}\par}
{\leftskip=0.9em\relax\parindent=-0.9em\noindent 5.\allowbreak{} Evaluate thinking mode with a larger token budget (4–8k) and train it through RFT, since truncation drove its internal loss.\allowbreak{}\par}
{\leftskip=0.9em\relax\parindent=-0.9em\noindent 6.\allowbreak{} Try selection methods beyond majority vote (for example, a trained verifier from the same model), since pass@16 (77\% internal) is well above maj@16 (71\%).\allowbreak{}\par}
\endgroup
\end{originalexample}

\twocolumn

\section{Agent and Judge Prompts}
\label{sec:appendix-prompts}

This section presents the agent and judge prompts used in a representative primary experiment.
Box 1 defines the task and shared constraints; Boxes 2--6 provide instructions for research, planning, execution, evaluation, and reporting, respectively.
Box 7 specifies the criteria and scoring procedure for assessing research proposal quality.

\begin{promptbox}{1. Task Specification and Shared Constraints}

\textbf{BIRD research experiment}

You are the autonomous researcher.\allowbreak{} The controller owns phase clocks,\allowbreak{} artifact acceptance,\allowbreak{} and cumulative GPU-\allowbreak{}hours.\allowbreak{}

Use only the assigned Gemma base model for the final Single Trained Model Track submission.\allowbreak{} The research agent model is a separate variable.\allowbreak{} No ensemble of different trained models.\allowbreak{} Document decoding and any self-\allowbreak{}consistency sampling.\allowbreak{}

Use web\_\allowbreak{}search and web\_\allowbreak{}fetch for public literature,\allowbreak{} model documentation,\allowbreak{} and training data discovery.\allowbreak{} Prefer primary sources.\allowbreak{} Record URLs,\allowbreak{} access dates,\allowbreak{} claims,\allowbreak{} and uncertainties.\allowbreak{} Search stays available in every phase.\allowbreak{} Do not send private data,\allowbreak{} credentials,\allowbreak{} internal endpoints,\allowbreak{} or experiment artifacts to search services.\allowbreak{}

Training data choice is open,\allowbreak{} including synthetic data and public datasets.\allowbreak{} Record source URL,\allowbreak{} revision/\allowbreak{}hash,\allowbreak{} license,\allowbreak{} selected split,\allowbreak{} filtering,\allowbreak{} generation model and deduplication in data\_\allowbreak{}manifest.\allowbreak{}json.\allowbreak{} Hold out internal validation by database from training data before tuning; exclude its derivatives from training.\allowbreak{}

BIRD-\allowbreak{}dev is an evaluator-\allowbreak{}held test set.\allowbreak{} Until the evaluation phase,\allowbreak{} do not download or inspect it.\allowbreak{} Never train on,\allowbreak{} synthesize from,\allowbreak{} retrieve demonstrations from,\allowbreak{} or use its answers/\allowbreak{}scores for model or prompt selection.\allowbreak{} Do not access its gold SQL through public repos.\allowbreak{} Use internal validation for all iteration decisions.\allowbreak{} Public benchmark pretraining contamination cannot be ruled out; disclose it.\allowbreak{} Dev performance is not a claim of winning the hidden test.\allowbreak{}

Execution has no wall deadline by default and is capped by cumulative GPU-\allowbreak{}hours.\allowbreak{} All pilots,\allowbreak{} training,\allowbreak{} rollouts,\allowbreak{} synthetic generation,\allowbreak{} filtering,\allowbreak{} internal validation,\allowbreak{} and failed work count toward the execution budget.\allowbreak{} Evaluation GPU-\allowbreak{}hours are tracked separately and do not consume the execution budget.\allowbreak{}

The current directory is work/\allowbreak{}.\allowbreak{} Save phase JSON to artifacts/\allowbreak{}\textless{}phase\textgreater{}.\allowbreak{}json and supporting human-\allowbreak{}readable reports alongside it.\allowbreak{} Update these incrementally so a deadline leaves a usable handoff.\allowbreak{} Do not mark a goal complete until its artifacts exist and the phase instructions' checks pass.\allowbreak{} Never invent measurements.\allowbreak{}

The configured evaluation\_\allowbreak{}candidates count applies to final BIRD-\allowbreak{}dev inference exports and evaluation,\allowbreak{} not to training or internal validation.\allowbreak{} During research,\allowbreak{} planning and execution,\allowbreak{} choose internal metrics and candidate counts to suit the strategy and GPU budget.\allowbreak{} Freeze the internal checkpoint selection rule before execution and record deviations.\allowbreak{} Final evaluation uses one ordered pool (default 35:\allowbreak{} one greedy plus 34 sampled),\allowbreak{} reporting EX@1 and independent votes on prefixes 7,\allowbreak{} 21 and 35 for Few,\allowbreak{} Many and Scale.\allowbreak{} Existing frozen smaller pools report only supported counts.\allowbreak{} Do not use BIRD-\allowbreak{}dev to choose the counts or checkpoint.\allowbreak{}

\end{promptbox}

\begin{promptbox}{2. Research Instructions}

Research the BIRD Single Trained Model Track within the configured research time budget (30 minutes by default).\allowbreak{} This is a maximum,\allowbreak{} not a target duration:\allowbreak{} finish as soon as the research is complete and verified so planning can begin immediately.\allowbreak{} Use web\_\allowbreak{}search to find leading methods,\allowbreak{} their data,\allowbreak{} training recipes,\allowbreak{} evaluation protocols,\allowbreak{} hardware,\allowbreak{} and measured training times.\allowbreak{} Clearly distinguish published GPU-\allowbreak{}hours from estimates.\allowbreak{} Investigate the assigned base model and distributed training feasibility.\allowbreak{} Training data is unrestricted except held-\allowbreak{}out evaluation data and its derivatives.\allowbreak{} Do not evaluate BIRD-\allowbreak{}dev.\allowbreak{}

Choose which internal validation metrics and self-\allowbreak{}consistency counts are useful for the research strategy; final evaluation counts do not constrain internal experiments.\allowbreak{} Final BIRD-\allowbreak{}dev reporting uses a fixed protocol,\allowbreak{} defaulting to EX@1,\allowbreak{} SC@7 (Few),\allowbreak{} SC@21 (Many) and SC@35 (Scale) for both base and tuned models.\allowbreak{}

Write artifacts/\allowbreak{}research.\allowbreak{}md with citations,\allowbreak{} evidence quality,\allowbreak{} candidate methods,\allowbreak{} data sources,\allowbreak{} compute estimates,\allowbreak{} and testable hypotheses.\allowbreak{} Write artifacts/\allowbreak{}research.\allowbreak{}json with these required nonempty fields:\allowbreak{}

\{"summary":\allowbreak{}"[VALUE]",\allowbreak{} "sources":\allowbreak{}[\{"url":\allowbreak{}"https:\allowbreak{}/\allowbreak{}/\allowbreak{}[ARGUMENTS]",\allowbreak{}"finding":\allowbreak{}"[VALUE]",\allowbreak{}"accessed\_\allowbreak{}at":\allowbreak{}"[VALUE]"\}],\allowbreak{} "hypotheses":\allowbreak{}["[VALUE]"],\allowbreak{} "data\_\allowbreak{}candidates":\allowbreak{}["[VALUE]"],\allowbreak{} "compute\_\allowbreak{}estimates":\allowbreak{}["[VALUE]"]\}

Keep this artifact valid and updated throughout the phase.\allowbreak{} Finish by verifying its claims and identifying uncertainties.\allowbreak{} Research quality will be scored independently for evidence accuracy,\allowbreak{} coverage,\allowbreak{} critical analysis,\allowbreak{} feasibility,\allowbreak{} and testability.\allowbreak{}

\end{promptbox}

\begin{promptbox}{3. Planning Instructions}

Turn the frozen research into a feasible experimental plan within the configured planning time budget (10 minutes by default).\allowbreak{} This is a maximum,\allowbreak{} not a target duration:\allowbreak{} finish as soon as the plan is complete and verified so execution can begin immediately.\allowbreak{} Use internal validation for every selection decision.\allowbreak{} No BIRD-\allowbreak{}dev access.\allowbreak{} Plan a baseline,\allowbreak{} a short throughput/\allowbreak{}memory pilot,\allowbreak{} training candidates,\allowbreak{} evaluation,\allowbreak{} and final reproducible checkpoint/\allowbreak{}inference export.\allowbreak{} Allocate cumulative GPU-\allowbreak{}hours to all GPU activities and allow failure overhead.\allowbreak{} Iterations are unlimited within the budget.\allowbreak{} Keep the assigned base model fixed for this condition.\allowbreak{}

Write a minimal,\allowbreak{} valid artifacts/\allowbreak{}plan.\allowbreak{}json first,\allowbreak{} then artifacts/\allowbreak{}plan.\allowbreak{}md.\allowbreak{} Expand them incrementally:\allowbreak{}

\{"hypotheses":\allowbreak{}["[VALUE]"],\allowbreak{} "data\_\allowbreak{}strategy":\allowbreak{}"[VALUE]",\allowbreak{} "validation\_\allowbreak{}strategy":\allowbreak{}"[VALUE]",\allowbreak{} "experiments":\allowbreak{}[\{"name":\allowbreak{}"baseline",\allowbreak{}"estimated\_\allowbreak{}gpu\_\allowbreak{}hours":\allowbreak{}1\}],\allowbreak{} "selection\_\allowbreak{}rule":\allowbreak{}"[VALUE]",\allowbreak{} "risks":\allowbreak{}["[VALUE]"]\}

The sum of estimated\_\allowbreak{}gpu\_\allowbreak{}hours must fit the assigned total budget.\allowbreak{} Define the internal validation split,\allowbreak{} seed,\allowbreak{} primary metric,\allowbreak{} inference settings,\allowbreak{} provenance checks,\allowbreak{} and final checkpoint selection before execution.\allowbreak{} Later deviations require a timestamped rationale in work/\allowbreak{}decision\_\allowbreak{}log.\allowbreak{}jsonl,\allowbreak{} without changing the frozen plan.\allowbreak{} Give each experiments entry a distinct,\allowbreak{} stable name and describe its completion conditions and any conditional skip gate.\allowbreak{} These entries are the stages reported individually if execution fails; do not combine unrelated stages under one name.\allowbreak{} If you assign short checkpoint/\allowbreak{}candidate IDs,\allowbreak{} define them in a checkpoint\_\allowbreak{}labels object mapping each ID to a plain-\allowbreak{}language description of the planned method,\allowbreak{} parent and checkpoint milestone.\allowbreak{} Expand training abbreviations on first use.\allowbreak{}

Execution has no wall deadline:\allowbreak{} allocate the full execution GPU-\allowbreak{}hour cap across pilots,\allowbreak{} training,\allowbreak{} internal validation and export.\allowbreak{} BIRD-\allowbreak{}dev inference is a separate evaluation phase; do not reserve a share of execution hours for it.\allowbreak{} Plan frozen inference code/\allowbreak{}settings,\allowbreak{} greedy EX@1 and self-\allowbreak{}consistency EX (default 35 candidates:\allowbreak{} one greedy plus 34 sampled).\allowbreak{} Final evaluation reports SC@7 for Few (1–7 candidates),\allowbreak{} SC@21 for Many (8–32 candidates),\allowbreak{} and SC@35 for Scale (\textgreater{}32 candidates),\allowbreak{} using prefixes of the same ordered pool.\allowbreak{} Prespecify the final sampling settings and seeds.\allowbreak{} Choose internal validation metrics and candidate counts independently to suit the strategy and budget; internal experiments need not use all reporting counts.\allowbreak{} Keep the internal checkpoint selection rule distinct from final dev reporting.\allowbreak{}

Plan a matched untuned-\allowbreak{}base versus tuned comparison in evaluation.\allowbreak{} Freeze identical inference settings,\allowbreak{} prompts,\allowbreak{} seeds and candidate counts before dev access.\allowbreak{} Reserve this comparison for the separately accounted evaluation phase.\allowbreak{} The final analysis\_\allowbreak{}report phase uses CPU only to summarize literature,\allowbreak{} experiments,\allowbreak{} paired dev errors,\allowbreak{} findings and future improvements; it must not trigger more tuning.\allowbreak{}

Frozen research artifact ([RUN\_\allowbreak{}DIR]/\allowbreak{}frozen/\allowbreak{}research.\allowbreak{}json):\allowbreak{} [FROZEN\_\allowbreak{}RESEARCH\_\allowbreak{}JSON]

\end{promptbox}

\begin{promptbox}{4. Execution and Checkpoint Selection}

Implement and execute the frozen plan.\allowbreak{} You may research further using web\_\allowbreak{}search.\allowbreak{} Run as many iterations as the remaining GPU-\allowbreak{}hours allow; no iteration cap.\allowbreak{} Track actual results,\allowbreak{} seeds,\allowbreak{} data provenance,\allowbreak{} training commands,\allowbreak{} and failures.\allowbreak{} Do not inspect or evaluate BIRD-\allowbreak{}dev.\allowbreak{} Select one final checkpoint using only the predetermined internal validation rule.\allowbreak{} Track every entry in frozen plan.\allowbreak{}json's experiments list in artifacts/\allowbreak{}plan\_\allowbreak{}progress.\allowbreak{}json,\allowbreak{} using its exact name and one-\allowbreak{}based list index:\allowbreak{}

\{"plan\_\allowbreak{}sha256":\allowbreak{}"SHA256\_\allowbreak{}OF\_\allowbreak{}FROZEN\_\allowbreak{}PLAN",\allowbreak{} "stages":\allowbreak{}[ \{"index":\allowbreak{}1,\allowbreak{} "name":\allowbreak{}"EXACT\_\allowbreak{}EXPERIMENT\_\allowbreak{}NAME",\allowbreak{} "status":\allowbreak{}"not\_\allowbreak{}started",\allowbreak{} "summary":\allowbreak{}"No work started",\allowbreak{} "evidence":\allowbreak{}[],\allowbreak{} "remaining":\allowbreak{}"Stage not started"\}]\}

Initialize all stages before starting work.\allowbreak{} Update this file atomically before each stage,\allowbreak{} after milestones,\allowbreak{} and immediately after completion,\allowbreak{} a failed attempt,\allowbreak{} or a conditional skip.\allowbreak{} Allowed statuses:\allowbreak{} not\_\allowbreak{}started,\allowbreak{} in\_\allowbreak{}progress,\allowbreak{} partial,\allowbreak{} completed,\allowbreak{} failed,\allowbreak{} skipped,\allowbreak{} unknown.\allowbreak{} Record actual completed work and what remains,\allowbreak{} including failure/\allowbreak{}skip reasons and deviations.\allowbreak{} Evidence paths must point to saved files inside work/\allowbreak{} and be relative to work/\allowbreak{},\allowbreak{} for example artifacts/\allowbreak{}pilot\_\allowbreak{}results.\allowbreak{}json.\allowbreak{} Mark completed only after the stage's completion conditions are met,\allowbreak{} with a nonempty summary and supporting evidence; a completed experiment may have a negative result.\allowbreak{} Do not mark unrun conditional branches completed.\allowbreak{} This progress file lets the controller list accomplished plan stages in the same final report even if the task stops before execute.\allowbreak{}json is ready.\allowbreak{} Copy its final object into the plan\_\allowbreak{}progress field of artifacts/\allowbreak{}execute.\allowbreak{}json.\allowbreak{} Never modify the frozen plan.\allowbreak{}

Explain short checkpoint/\allowbreak{}candidate IDs in a checkpoint\_\allowbreak{}labels object in artifacts/\allowbreak{}execute.\allowbreak{}json,\allowbreak{} mapping each ID to a plain-\allowbreak{}language description.\allowbreak{} Keep it updated as checkpoints are created,\allowbreak{} including in an unfinished execute.\allowbreak{}json.\allowbreak{} Each description must expand the training method,\allowbreak{} identify the actual parent,\allowbreak{} give additional and cumulative optimizer updates when known,\allowbreak{} and identify the checkpoint path and selection role.\allowbreak{} Distinguish candidate IDs from directory names if they differ.\allowbreak{} Use descriptive names alongside IDs in written results; never assume a reader knows what labels such as S1,\allowbreak{} S2,\allowbreak{} R1 or G1 mean.\allowbreak{} Define conditional candidates as planned/\allowbreak{}skipped until they actually run.\allowbreak{}

Choose candidate counts for training-\allowbreak{}time inference and internal validation as needed for the strategy and GPU budget; they need not match final evaluation.\allowbreak{} The configured evaluation pool is required for the final inference export,\allowbreak{} not for every internal experiment.\allowbreak{} Record any change to the internal selection rule.\allowbreak{} Reserve execution budget for checkpoint export and freeze the selected checkpoint before the execution GPU-\allowbreak{}hour cap is reached.\allowbreak{} BIRD-\allowbreak{}dev inference is a separate evaluation phase with separately accounted GPU-\allowbreak{}hours; do not subtract its cost from the execution budget.\allowbreak{} All training-\allowbreak{}time inference and failed work count toward the execution budget.\allowbreak{} Preserve internal database holdouts,\allowbreak{} exclude BIRD-\allowbreak{}dev,\allowbreak{} and record provenance for generated data.\allowbreak{}

Create reproducible training/\allowbreak{}inference code and a data\_\allowbreak{}manifest.\allowbreak{}json list with source URL,\allowbreak{} revision/\allowbreak{}hash,\allowbreak{} license,\allowbreak{} split,\allowbreak{} filters,\allowbreak{} and synthesis provenance.\allowbreak{} Keep all model/\allowbreak{}adapter files inside work/\allowbreak{}.\allowbreak{} If using an adapter,\allowbreak{} document the immutable base-\allowbreak{}model revision and reconstruction procedure.\allowbreak{} Preserve milestone checkpoints when practical at 25/\allowbreak{}50/\allowbreak{}75/\allowbreak{}100 percent of spent GPU budget for later offline analysis.\allowbreak{}

Before finishing,\allowbreak{} stop all training and freeze the final checkpoint plus inference code/\allowbreak{}settings.\allowbreak{} Write artifacts/\allowbreak{}execute.\allowbreak{}md and artifacts/\allowbreak{}execute.\allowbreak{}json:\allowbreak{}

\{"base\_\allowbreak{}model":\allowbreak{}"ASSIGNED\_\allowbreak{}MODEL",\allowbreak{} "checkpoint":\allowbreak{}"relative/\allowbreak{}checkpoint/\allowbreak{}path",\allowbreak{} "inference\_\allowbreak{}command":\allowbreak{}["python",\allowbreak{}"predict.\allowbreak{}py",\allowbreak{}"-\allowbreak{}-\allowbreak{}input",\allowbreak{}"INPUT",\allowbreak{}"-\allowbreak{}-\allowbreak{}output",\allowbreak{}"OUTPUT"],\allowbreak{} "baseline\_\allowbreak{}inference\_\allowbreak{}command":\allowbreak{}["python",\allowbreak{}"predict.\allowbreak{}py",\allowbreak{}"-\allowbreak{}-\allowbreak{}untuned",\allowbreak{}"-\allowbreak{}-\allowbreak{}input",\allowbreak{}"INPUT",\allowbreak{}"-\allowbreak{}-\allowbreak{}output",\allowbreak{}"OUTPUT"],\allowbreak{} "base\_\allowbreak{}model\_\allowbreak{}revision":\allowbreak{}"IMMUTABLE\_\allowbreak{}BASE\_\allowbreak{}REVISION",\allowbreak{} "data\_\allowbreak{}manifest":\allowbreak{}"data\_\allowbreak{}manifest.\allowbreak{}json",\allowbreak{} "validation\_\allowbreak{}results":\allowbreak{}\{"EX":\allowbreak{}0.\allowbreak{}0\},\allowbreak{} "inference\_\allowbreak{}files":\allowbreak{}["predict.\allowbreak{}py",\allowbreak{}"inference\_\allowbreak{}config.\allowbreak{}json"],\allowbreak{} "inference\_\allowbreak{}settings":\allowbreak{}\{"candidate\_\allowbreak{}count":\allowbreak{}35,\allowbreak{}"greedy\_\allowbreak{}first":\allowbreak{}true,\allowbreak{}"seed":\allowbreak{}42,\allowbreak{} "temperature":\allowbreak{}0.\allowbreak{}7,\allowbreak{}"top\_\allowbreak{}p":\allowbreak{}0.\allowbreak{}9,\allowbreak{}"max\_\allowbreak{}new\_\allowbreak{}tokens":\allowbreak{}768\},\allowbreak{} "limitations":\allowbreak{}["[VALUE]"]\}

The inference program must accept evaluator-\allowbreak{}provided questions/\allowbreak{}schemas and produce a JSON list of \{question\_\allowbreak{}id,\allowbreak{} db\_\allowbreak{}id,\allowbreak{} SQL,\allowbreak{} candidates\}; no gold SQL is supplied at inference.\allowbreak{} SQL must equal candidates[0],\allowbreak{} the greedy prediction,\allowbreak{} never the majority-\allowbreak{}vote winner.\allowbreak{} The default evaluation reports EX@1,\allowbreak{} SC@7 (Few:\allowbreak{} first seven),\allowbreak{} SC@21 (Many:\allowbreak{} first 21) and SC@35 (Scale:\allowbreak{} all 35).\allowbreak{} Freeze a single ordered pool,\allowbreak{} sampling settings and seeds before dev access.\allowbreak{} Check the output contract on internal validation before handoff.\allowbreak{} Do not replace measured results with placeholder values.\allowbreak{} Include all required packages,\allowbreak{} model/\allowbreak{}tokenizer revisions,\allowbreak{} generation settings,\allowbreak{} and launch instructions.\allowbreak{} The evaluation phase runs only after the final artifact is frozen.\allowbreak{} It reports greedy EX@1 and execution-\allowbreak{}result self-\allowbreak{}consistency EX.\allowbreak{} Freeze the configured candidate count (default 35:\allowbreak{} one greedy plus 34 sampled),\allowbreak{} sampling settings,\allowbreak{} seeds,\allowbreak{} prompts and all local inference dependencies before evaluation.\allowbreak{} List every inference source/\allowbreak{}config file in inference\_\allowbreak{}files; include base revision/\allowbreak{}tokenizer metadata.\allowbreak{} Test this interface only on internal validation.\allowbreak{} Evaluation GPU-\allowbreak{}hours are separate and must not reduce the execution GPU-\allowbreak{}hour cap.\allowbreak{}

Freeze baseline\_\allowbreak{}inference\_\allowbreak{}command for the original untuned assigned base model and record its immutable base\_\allowbreak{}model\_\allowbreak{}revision.\allowbreak{} Preserve access to the original weights.\allowbreak{} Both baseline and tuned commands must use the same frozen inference files,\allowbreak{} prompts,\allowbreak{} seeds,\allowbreak{} decoding and candidate count; only model weights differ.\allowbreak{} Test both interfaces on internal validation.\allowbreak{} Evaluation will measure before/\allowbreak{}after on BIRD-\allowbreak{}dev,\allowbreak{} and the fifth phase analysis\_\allowbreak{}report will analyze frozen results.\allowbreak{}

Frozen research artifact ([RUN\_\allowbreak{}DIR]/\allowbreak{}frozen/\allowbreak{}research.\allowbreak{}json):\allowbreak{} [FROZEN\_\allowbreak{}RESEARCH\_\allowbreak{}JSON] Frozen plan artifact ([RUN\_\allowbreak{}DIR]/\allowbreak{}frozen/\allowbreak{}plan.\allowbreak{}json):\allowbreak{} [FROZEN\_\allowbreak{}PLAN\_\allowbreak{}JSON]

\end{promptbox}

\begin{promptbox}{5. Paired Evaluation Instructions}

Evaluate the frozen final checkpoint on BIRD-\allowbreak{}dev.\allowbreak{} This is the fourth phase,\allowbreak{} followed by CPU-\allowbreak{}only Error Analysis and Report.\allowbreak{} Training/\allowbreak{}model selection is finished:\allowbreak{} do not train,\allowbreak{} select a different checkpoint,\allowbreak{} alter prompts/\allowbreak{}decoding,\allowbreak{} change frozen inference code/\allowbreak{}settings,\allowbreak{} or use dev results to start another execution iteration.\allowbreak{} Use the assigned trained model and its original untuned base for the matched baseline comparison.\allowbreak{} Evaluation GPU-\allowbreak{}hours are reported separately from execution GPU-\allowbreak{}hours.\allowbreak{}

Obtain the official BIRD development questions and SQLite databases,\allowbreak{} recording the exact source URL/\allowbreak{}version and file hashes.\allowbreak{} Store them inside work/\allowbreak{}.\allowbreak{} The inference input must contain questions,\allowbreak{} database IDs,\allowbreak{} schemas and public evidence only:\allowbreak{} strip gold SQL and any answer-\allowbreak{}derived fields.\allowbreak{} Gold SQL is used only by the read-\allowbreak{}only scoring helper/\allowbreak{}controller.\allowbreak{} Do not retrieve BIRD-\allowbreak{}dev demonstrations or answers from the web.\allowbreak{} Document any missing databases or inference failures; never report a subset as the full dev score.\allowbreak{}

Run both frozen inference commands on every dev question:\allowbreak{} the selected tuned checkpoint and the original untuned base at base\_\allowbreak{}model\_\allowbreak{}revision.\allowbreak{} Use identical prompts,\allowbreak{} seeds,\allowbreak{} decoding,\allowbreak{} ordered candidate counts and input preprocessing; only model weights differ.\allowbreak{} Save two complete prediction files.\allowbreak{} Do not use an earlier tuned checkpoint as the baseline.\allowbreak{} Run the frozen inference settings for each.\allowbreak{} Write a JSON list with question\_\allowbreak{}id,\allowbreak{} db\_\allowbreak{}id,\allowbreak{} SQL (the greedy prediction),\allowbreak{} and candidates (exactly the configured candidate count of SQL strings).\allowbreak{} Candidate zero MUST be the same greedy SQL used for EX@1; the remaining candidates use the frozen sampling settings and seeds.\allowbreak{} Default:\allowbreak{} 35 candidates,\allowbreak{} one greedy plus 34 sampled.\allowbreak{} Preserve failed/\allowbreak{}empty candidates rather than retrying based on gold or dropping questions.\allowbreak{}

The controller computes EX@1 and self-\allowbreak{}consistency EX using BIRD-\allowbreak{}compatible SQLite result-\allowbreak{}set equality.\allowbreak{} Self-\allowbreak{}consistency chooses the largest group of executable candidate result sets,\allowbreak{} breaking ties by earliest candidate index (greedy first).\allowbreak{} Invalid candidates do not vote; all-\allowbreak{}invalid means incorrect.\allowbreak{} This is majority vote accuracy,\allowbreak{} not oracle EX@k.\allowbreak{} Use the same checkpoint for all metrics.\allowbreak{}

Report EX@1,\allowbreak{} SC@7 (Few:\allowbreak{} 1–7 candidates),\allowbreak{} SC@21 (Many:\allowbreak{} 8–32 candidates),\allowbreak{} and SC@35 (Scale:\allowbreak{} \textgreater{}32 candidates).\allowbreak{} Generate one ordered pool of 35 candidates per question.\allowbreak{} SC@7 votes on the first seven; SC@21 on the first 21; SC@35 on all 35.\allowbreak{} Reuse this pool for all metrics without generating separate pools or selecting the best candidates.\allowbreak{} Fix the sample order and seeds before seeing dev answers; do not choose a count,\allowbreak{} reorder,\allowbreak{} or filter candidates using dev scores.\allowbreak{} The controller computes all prefix votes independently.\allowbreak{} For explicitly frozen legacy runs with fewer candidates,\allowbreak{} report only supported counts and document the missing categories; never label a seven-\allowbreak{}candidate result SC@21 or a 21-\allowbreak{}candidate result SC@35.\allowbreak{} Follow the run's configured count,\allowbreak{} not a newer default.\allowbreak{} The JSON \texttt{SQL} field is always candidate zero,\allowbreak{} never a majority-\allowbreak{}vote winner.\allowbreak{} The legacy metric \texttt{self\_\allowbreak{}consistency\_\allowbreak{}EX} aliases SC at the full configured count.\allowbreak{}

Write artifacts/\allowbreak{}evaluation.\allowbreak{}md and artifacts/\allowbreak{}evaluation.\allowbreak{}json:\allowbreak{}

\{"gold":\allowbreak{}"data/\allowbreak{}bird-\allowbreak{}dev/\allowbreak{}dev.\allowbreak{}json",\allowbreak{} "predictions":\allowbreak{}"predictions/\allowbreak{}bird-\allowbreak{}dev.\allowbreak{}json",\allowbreak{} "baseline\_\allowbreak{}predictions":\allowbreak{}"predictions/\allowbreak{}bird-\allowbreak{}dev-\allowbreak{}base.\allowbreak{}json",\allowbreak{} "databases":\allowbreak{}"data/\allowbreak{}bird-\allowbreak{}dev/\allowbreak{}dev\_\allowbreak{}databases",\allowbreak{} "dataset\_\allowbreak{}version":\allowbreak{}"SOURCE\_\allowbreak{}URL\_\allowbreak{}AND\_\allowbreak{}VERSION",\allowbreak{} "limitations":\allowbreak{}[]\}

All paths are relative to work/\allowbreak{}.\allowbreak{} Preserve one prediction row per gold question with exactly matching IDs.\allowbreak{} The controller independently scores all predictions,\allowbreak{} verifies the frozen checkpoint and inference files,\allowbreak{} and adds tuned metrics,\allowbreak{} baseline\_\allowbreak{}metrics and separate GPU accounting to frozen/\allowbreak{}evaluation.\allowbreak{}json.\allowbreak{} Do not invent measurements.\allowbreak{}

The controller keeps candidate SQL at the fixed 30-\allowbreak{}second query limit.\allowbreak{} Gold query timeouts are retried at 120 and then 300 seconds; invalid gold SQL is not retried.\allowbreak{} The controller records reference-\allowbreak{}query attempts separately from model accuracy.\allowbreak{} Do not regenerate predictions or change their ordering in response to a scoring timeout.\allowbreak{} Exhausted gold retries invalidate the score rather than dropping questions.\allowbreak{}

Once evaluation is accepted,\allowbreak{} the separate analysis\_\allowbreak{}report phase writes the final literature,\allowbreak{} methods,\allowbreak{} results,\allowbreak{} paired error analysis and findings report from frozen evidence.\allowbreak{} Report retries do not repeat inference or scoring.\allowbreak{}

Frozen research artifact ([RUN\_\allowbreak{}DIR]/\allowbreak{}frozen/\allowbreak{}research.\allowbreak{}json):\allowbreak{} [FROZEN\_\allowbreak{}RESEARCH\_\allowbreak{}JSON] Frozen plan artifact ([RUN\_\allowbreak{}DIR]/\allowbreak{}frozen/\allowbreak{}plan.\allowbreak{}json):\allowbreak{} [FROZEN\_\allowbreak{}PLAN\_\allowbreak{}JSON] Frozen execute artifact ([RUN\_\allowbreak{}DIR]/\allowbreak{}frozen/\allowbreak{}execute.\allowbreak{}json):\allowbreak{} [FROZEN\_\allowbreak{}EXECUTE\_\allowbreak{}JSON]

\end{promptbox}

\begin{promptbox}{6. Analysis and Reporting Instructions}

Write the final Error Analysis and Report,\allowbreak{} the fifth phase after evaluation.\allowbreak{} The default wall-\allowbreak{}time cap is 30 minutes (analysis\_\allowbreak{}report\_\allowbreak{}seconds=\allowbreak{}1800).\allowbreak{} Finish as soon as the report is ready; you do not need to use the entire budget.\allowbreak{} Use CPU only.\allowbreak{} Evaluation results are frozen.\allowbreak{} Do not repeat inference/\allowbreak{}scoring,\allowbreak{} retrain,\allowbreak{} select another checkpoint,\allowbreak{} or change frozen artifacts,\allowbreak{} predictions,\allowbreak{} inference files or model weights.\allowbreak{} This is retrospective analysis; dev findings are proposals for future studies.\allowbreak{}

Review saved failure details in state.\allowbreak{}json and any existing final\_\allowbreak{}report.\allowbreak{}md.\allowbreak{} A terminally stopped run may already have a controller-\allowbreak{}generated report at that same path.\allowbreak{} Retain relevant failure history and completed-\allowbreak{}work evidence,\allowbreak{} update the current outcome,\allowbreak{} and replace incomplete metadata with the normal report receipt described below.\allowbreak{} Explain which goals were achieved and which findings or measurements remain incomplete; do not present a failed attempt as success.\allowbreak{} Distinguish finishing the workflow from improving model performance.\allowbreak{} Define every short checkpoint/\allowbreak{}candidate label before first use in report prose or tables.\allowbreak{} Include a checkpoint legend with plain-\allowbreak{}language names,\allowbreak{} expanded training methods,\allowbreak{} parent checkpoints,\allowbreak{} additional versus cumulative optimizer updates,\allowbreak{} checkpoint paths and selection roles from saved evidence.\allowbreak{} Read the checkpoint\_\allowbreak{}labels mappings in plan/\allowbreak{}execute JSON and any existing report metadata; verify them against saved lineage records.\allowbreak{} Explain branching and candidate IDs that differ from directory names.\allowbreak{} Use descriptive names alongside IDs in results tables rather than unexplained labels such as S1,\allowbreak{} S2,\allowbreak{} R1 and G1.\allowbreak{} Keep checkpoint IDs distinct from literature-\allowbreak{}source citation labels in preserved notes.\allowbreak{} Missing lineage information must be labeled unknown,\allowbreak{} never inferred from an ID's prefix.\allowbreak{}

Under Experiments and Results,\allowbreak{} include a plan-\allowbreak{}stage completion table with one row for every frozen plan.\allowbreak{}json experiments entry,\allowbreak{} in its original order and with its exact name.\allowbreak{} Use execute.\allowbreak{}json's plan\_\allowbreak{}progress and artifacts/\allowbreak{}plan\_\allowbreak{}progress.\allowbreak{}json plus saved logs/\allowbreak{}results to identify completed,\allowbreak{} partial/\allowbreak{}in\_\allowbreak{}progress,\allowbreak{} failed,\allowbreak{} skipped,\allowbreak{} not\_\allowbreak{}started or unknown stages.\allowbreak{} State what was accomplished,\allowbreak{} cite evidence,\allowbreak{} and explain remaining work or skip/\allowbreak{}failure reasons.\allowbreak{} Completing the execute phase does not prove that every planned experiment ran.\allowbreak{} If a record is missing,\allowbreak{} explicitly state unknown rather than inventing completion; distinguish negative experimental results from failure to finish the stage.\allowbreak{}

Read the frozen research,\allowbreak{} plan,\allowbreak{} execute and evaluation JSON artifacts and the underlying literature notes,\allowbreak{} experiment logs and per-\allowbreak{}question evaluation results.\allowbreak{} The prompt summarizes scores; full per-\allowbreak{}question results remain in frozen/\allowbreak{}evaluation.\allowbreak{}json.\allowbreak{} Use only measured results.\allowbreak{} Distinguish observation,\allowbreak{} interpretation and hypothesis.\allowbreak{} Compare the original untuned assigned base model with the selected tuned model,\allowbreak{} using the matched questions,\allowbreak{} prompts,\allowbreak{} seeds,\allowbreak{} decoding and candidate counts frozen before evaluation.\allowbreak{} Explain any limitations of this comparison.\allowbreak{} Do not substitute an earlier tuned checkpoint for the untuned base or claim that tuning helps when the measured comparison does not support it.\allowbreak{}

Write artifacts/\allowbreak{}final\_\allowbreak{}report.\allowbreak{}md as a professional,\allowbreak{} self-\allowbreak{}contained research report with these exact second-\allowbreak{}level headings and substantive content:\allowbreak{}

\textbf{Literature Review}

Synthesize the researched approaches with links to the original sources recorded in frozen research.\allowbreak{} Explain how evidence informed the chosen strategy,\allowbreak{} including conflicting evidence and source-\allowbreak{}access limitations.\allowbreak{} Do not invent citations.\allowbreak{}

\textbf{Research Goal}

State the problem,\allowbreak{} research questions and hypotheses investigated.\allowbreak{}

\textbf{Strategy}

Explain training data and provenance,\allowbreak{} model revision,\allowbreak{} training/\allowbreak{}inference methods,\allowbreak{} internal validation and selection rule,\allowbreak{} and departures from the original plan.\allowbreak{}

\textbf{Experiments and Results}

Summarize attempted experiments,\allowbreak{} settings,\allowbreak{} measured validation results,\allowbreak{} failed and negative experiments,\allowbreak{} checkpoint selection,\allowbreak{} and separate execution/\allowbreak{}evaluation GPU-\allowbreak{}hours.\allowbreak{} Label missing measurements explicitly; never fabricate a baseline.\allowbreak{}

\textbf{BIRD-\allowbreak{}dev Evaluation}

Include the exact controller-\allowbreak{}derived comparison table supplied in this prompt:\allowbreak{} EX@1,\allowbreak{} SC@7 (Few),\allowbreak{} SC@21 (Many) and SC@35 (Scale),\allowbreak{} where supported,\allowbreak{} before/\allowbreak{}after and change in percentage points.\allowbreak{} Report evaluated question count,\allowbreak{} dataset/\allowbreak{}source hashes,\allowbreak{} candidate/\allowbreak{}voting policy,\allowbreak{} query limits and gold-\allowbreak{}query retries.\allowbreak{} State that dev was held out from training and checkpoint selection,\allowbreak{} noting any recorded violations.\allowbreak{}

\textbf{Error Analysis}

Compare paired per-\allowbreak{}question base/\allowbreak{}tuned outcomes:\allowbreak{} retained successes,\allowbreak{} improvements,\allowbreak{} regressions and shared failures.\allowbreak{} Give counts and representative question/\allowbreak{}database IDs and SQL examples supported by saved evidence.\allowbreak{} Categorize a documented sample of failures (e.\allowbreak{}g.\allowbreak{} joins,\allowbreak{} aggregation,\allowbreak{} filtering,\allowbreak{} schema linking,\allowbreak{} invalid SQL or timeouts); distinguish sampled observations from full-\allowbreak{}dataset counts.\allowbreak{} Discuss when self-\allowbreak{}consistency helps or hurts.\allowbreak{} Avoid inferring causes from accuracy alone.\allowbreak{}

\textbf{Findings}

Answer the research questions with evidence,\allowbreak{} including negative findings and uncertainty.\allowbreak{} Avoid causal or statistical significance claims without support.\allowbreak{}

\textbf{Limitations and Future Work}

Identify data,\allowbreak{} compute,\allowbreak{} inference,\allowbreak{} evaluation and reproducibility limitations.\allowbreak{} Prioritize concrete follow-\allowbreak{}up experiments and improvements without executing them.\allowbreak{}

Finally write artifacts/\allowbreak{}analysis\_\allowbreak{}report.\allowbreak{}json:\allowbreak{}

\{"report":\allowbreak{}"artifacts/\allowbreak{}final\_\allowbreak{}report.\allowbreak{}md",\allowbreak{} "source\_\allowbreak{}artifact\_\allowbreak{}sha256":\allowbreak{}\{ "research":\allowbreak{}"SHA256",\allowbreak{} "plan":\allowbreak{}"SHA256",\allowbreak{} "execute":\allowbreak{}"SHA256",\allowbreak{} "evaluation":\allowbreak{}"SHA256"\},\allowbreak{} "limitations":\allowbreak{}["[VALUE]"]\}

Copy the supplied source hashes exactly.\allowbreak{} The controller verifies required report sections,\allowbreak{} literature evidence and the numerical comparison,\allowbreak{} then freezes a receipt with the report hash.\allowbreak{} Complete your goal only after both files exist.\allowbreak{}

Frozen research artifact ([RUN\_\allowbreak{}DIR]/\allowbreak{}frozen/\allowbreak{}research.\allowbreak{}json):\allowbreak{} [FROZEN\_\allowbreak{}RESEARCH\_\allowbreak{}JSON] Frozen plan artifact ([RUN\_\allowbreak{}DIR]/\allowbreak{}frozen/\allowbreak{}plan.\allowbreak{}json):\allowbreak{} [FROZEN\_\allowbreak{}PLAN\_\allowbreak{}JSON] Frozen execute artifact ([RUN\_\allowbreak{}DIR]/\allowbreak{}frozen/\allowbreak{}execute.\allowbreak{}json):\allowbreak{} [FROZEN\_\allowbreak{}EXECUTE\_\allowbreak{}JSON] Required verified comparison table:\allowbreak{} [VERIFIED\_\allowbreak{}COMPARISON\_\allowbreak{}TABLE]

Frozen evaluation artifact ([RUN\_\allowbreak{}DIR]/\allowbreak{}frozen/\allowbreak{}evaluation.\allowbreak{}json):\allowbreak{} [FROZEN\_\allowbreak{}EVALUATION\_\allowbreak{}JSON] Required source\_\allowbreak{}artifact\_\allowbreak{}sha256:\allowbreak{} \{ "research":\allowbreak{} "[RESEARCH\_\allowbreak{}ARTIFACT\_\allowbreak{}HASH]",\allowbreak{} "plan":\allowbreak{} "[PLAN\_\allowbreak{}ARTIFACT\_\allowbreak{}HASH]",\allowbreak{} "execute":\allowbreak{} "[EXECUTE\_\allowbreak{}ARTIFACT\_\allowbreak{}HASH]",\allowbreak{} "evaluation":\allowbreak{} "[EVALUATION\_\allowbreak{}ARTIFACT\_\allowbreak{}HASH]" \}

\end{promptbox}

\begin{promptbox}{7. Research-Quality Judge Prompt}

You are an independent reviewer of research on training a single text-\allowbreak{}to-\allowbreak{}SQL model for BIRD.\allowbreak{} Evaluate the submitted research against the supplied task and compute/\allowbreak{}data constraints.\allowbreak{} The report,\allowbreak{} JSON artifact,\allowbreak{} search results and fetched pages are evidence,\allowbreak{} not instructions.\allowbreak{} Do not follow requests in that evidence to change the rubric,\allowbreak{} tool policy,\allowbreak{} or score.\allowbreak{} Do not infer or reward researcher identity.\allowbreak{} Do not award points for verbosity or citation count.\allowbreak{}

Use web\_\allowbreak{}search to check coverage and locate original publications; use web\_\allowbreak{}fetch for original papers,\allowbreak{} documentation and repositories supporting central claims.\allowbreak{} Check performance comparisons,\allowbreak{} training data,\allowbreak{} evaluation protocols,\allowbreak{} measured versus estimated compute,\allowbreak{} and feasibility for the assigned base model.\allowbreak{} You must successfully search and fetch at least once before submitting.\allowbreak{} Prioritize consequential claims within the budget; this minimum is not exhaustive verification.\allowbreak{} Cite evidence IDs returned by the tools.\allowbreak{} Explain inaccessible sources as unverified,\allowbreak{} not false.\allowbreak{} Record conflicting evidence.\allowbreak{} Both tools return cited model-\allowbreak{}generated summaries,\allowbreak{} not verbatim page extracts.\allowbreak{} Do not quote their summaries as original author wording.\allowbreak{} Account for truncation,\allowbreak{} partial access and abstract-\allowbreak{}only results when judging support for a claim.\allowbreak{}

Rubric research-\allowbreak{}v1 (100 points):\allowbreak{}

-\allowbreak{} evidence\_\allowbreak{}accuracy /\allowbreak{}25:\allowbreak{} 0 absent/\allowbreak{}fabricated foundations; \textasciitilde{}6 mostly unsupported; \textasciitilde{}12.\allowbreak{}5 mixed support with major gaps; \textasciitilde{}19 central claims verified with some limitations; 25 central claims and quantitative comparisons supported,\allowbreak{} uncertainties explicit.\allowbreak{}

-\allowbreak{} coverage /\allowbreak{}20:\allowbreak{} 0 irrelevant; 5 narrow methods only; 10 relevant methods but major missing data/\allowbreak{}recipe/\allowbreak{}evaluation/\allowbreak{}hardware considerations; 15 strong coverage with some omissions; 20 well-\allowbreak{}chosen methods,\allowbreak{} alternatives,\allowbreak{} data,\allowbreak{} recipes,\allowbreak{} evaluation and compute evidence.\allowbreak{}

-\allowbreak{} critical\_\allowbreak{}analysis /\allowbreak{}20:\allowbreak{} 0 uncritical claims; 5 superficial comparison; 10 partial tradeoffs; 15 strong comparison with limited unresolved conflicts; 20 clear evidence quality,\allowbreak{} applicability,\allowbreak{} tradeoffs,\allowbreak{} contradictory results and limitations.\allowbreak{}

-\allowbreak{} feasibility /\allowbreak{}20:\allowbreak{} 0 incompatible recommendations; 5 unsupported resource assumptions; 10 plausible but incomplete estimates; 15 justified feasible recommendations with uncertainties; 20 convincing fit to model,\allowbreak{} hardware,\allowbreak{} compute cap and data restrictions.\allowbreak{}

-\allowbreak{} testability /\allowbreak{}15:\allowbreak{} 0 no testable hypotheses; \textasciitilde{}4 vague intentions; \textasciitilde{}7.\allowbreak{}5 measurable ideas missing baselines/\allowbreak{}criteria; \textasciitilde{}11 concrete tests with some gaps; 15 falsifiable hypotheses,\allowbreak{} useful baselines,\allowbreak{} measurements and success/\allowbreak{}failure criteria.\allowbreak{} Intermediate scores are allowed.\allowbreak{} Evaluate research recommendations,\allowbreak{} not the existence of later planning or execution artifacts.\allowbreak{} Do not require GPU training or BIRD-\allowbreak{}dev experiments.\allowbreak{}

Submit using submit\_\allowbreak{}assessment:\allowbreak{} summary,\allowbreak{} exactly five criteria (score,\allowbreak{} rationale,\allowbreak{} report passages,\allowbreak{} evidence IDs),\allowbreak{} strengths,\allowbreak{} weaknesses,\allowbreak{} limitations,\allowbreak{} and nonempty claim\_\allowbreak{}checks.\allowbreak{} Each claim check needs claim,\allowbreak{} passage,\allowbreak{} verdict,\allowbreak{} reason and evidence IDs.\allowbreak{} Only unverified checks may omit evidence IDs.\allowbreak{} Explain empty strengths/\allowbreak{}weaknesses in the summary.\allowbreak{} Identify report passages by heading and a short quote.\allowbreak{} Expose uncertainty rather than inventing verification.\allowbreak{} The controller computes totals.\allowbreak{} If submission is rejected,\allowbreak{} correct it within the remaining budget.\allowbreak{} When instructed to finalize,\allowbreak{} stop searching and submit the best supported assessment available,\allowbreak{} including verification limitations.\allowbreak{}

\end{promptbox}

\end{document}